\pdfoutput=1

\documentclass[10pt,twocolumn,letterpaper]{article}

\usepackage[pagenumbers]{cvpr} 

\usepackage{cuted}
\usepackage{caption}

\usepackage{colortbl}
\usepackage{multirow}
\usepackage{placeins}
\usepackage{tabularx}
\usepackage{tikz}

\definecolor{cvprblue}{rgb}{0.21,0.49,0.74}
\usepackage[breaklinks,colorlinks,allcolors=cvprblue]{hyperref}

\makeatletter
\def\cvprsect#1{\cvprsection[#1]{\texorpdfstring{\hskip -1em.~}{}#1}}
\def\cvprsubsect#1{\cvprsubsection[#1]{\texorpdfstring{\hskip -1em.~}{}#1}}
\def\cvprsubsubsect#1{\cvprsubsubsection[#1]{\texorpdfstring{\hskip -1em.~}{}#1}}
\makeatother
\def\confName{CVPR}
\def\confYear{2027}

\title{Learning What Rewards Cannot Teach: A Ball-Conditioned Motion Prior for Humanoid Racket Sports}

\author{
Kaiyan Zhang \qquad Yumin Guo \qquad Jinrui Han \qquad Kai Han\thanks{Corresponding author (\texttt{kaihanx@hku.hk}).}\\
The University of Hong Kong\\[0.3em]
{\small \textbf{Project Page:} \url{https://visual-ai.github.io/BaMP} \qquad \textbf{Code:} \url{https://github.com/Visual-AI/BaMP}}
}

\begin{document}
\addtocontents{toc}{\protect\setcounter{tocdepth}{-1}}
\maketitle
\begingroup
\preCutedStrip{\vspace{-32pt}}
\begin{strip}
    \centering
    \includegraphics[width=\textwidth]{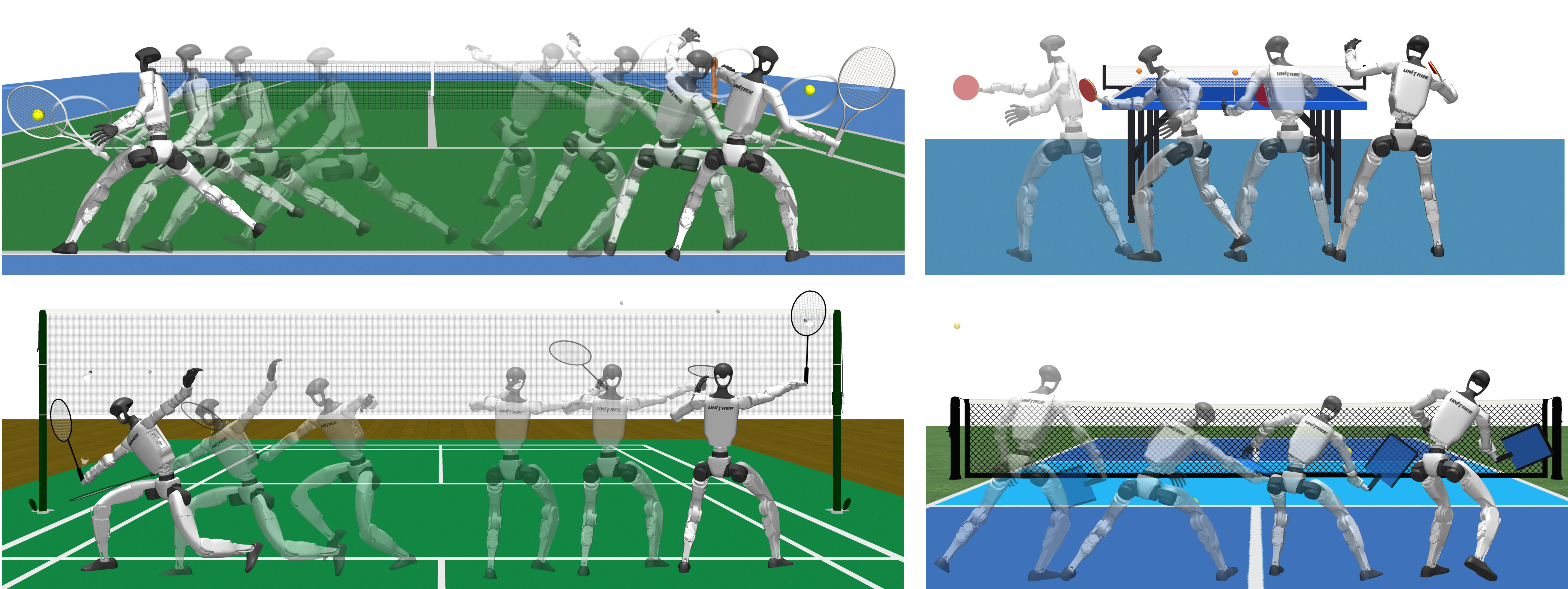}
    \captionsetup{hypcap=false}
    \captionof{figure}{BaMP generates diverse, human-like motions for tennis, table tennis, badminton, and pickleball.}
    \captionsetup{hypcap=true}
    \label{fig:teaser}
\end{strip}
\endgroup

\begin{abstract}
Humanoid robots commonly learn motor skills from human motion data and adapt them to specific tasks through reinforcement learning (RL). In racket sports, robots must decide which stroke to use, when to swing, and where to position themselves based on the incoming ball. However, a motion prior that takes only the body state as input cannot use ball information to guide motion selection. Rewards for successful returns do not fully determine stroke execution, so a policy can succeed with a limited repertoire of motions that depart from human demonstrations.
We therefore propose \textbf{Ball-Conditioned Motion Prior (BaMP)}, which learns ball-dependent stroke patterns from match videos. We reconstruct 3D ball trajectories and align them with retargeted human motion. Conditioned on both body and ball states, the prior learns to select strokes and adjust swing timing in response to the incoming ball.
When this prior guides downstream RL, a central question is which learned motion patterns persist and which are reshaped by task rewards.
We develop a theoretical account of this interaction that explains how the prior guides motion choices left underdetermined by rewards and when task optimization drives changes in these patterns.
Finally, we build a simulation benchmark covering tennis, table tennis, badminton, and pickleball, with evaluation stratified by difficulty. BaMP achieves the highest task score among the evaluated methods in all four sports and switches between forehand and backhand strokes in response to the incoming ball, without hand-crafted rules or rewards that prescribe stroke selection.
\end{abstract}
    
\section{Introduction}
\label{sec:intro}

Playing racket sports requires humanoid robots to coordinate locomotion and racket swings while maintaining balance in response to fast incoming balls. Successful returns also demand precise control of stroke timing, racket orientation, and swing speed to direct the ball toward a target region.
A common approach learns motion priors from human demonstrations and uses them to guide downstream policies trained with reinforcement learning (RL)~\cite{PULSE,ASE,CALM,LATENT}.
However, a prior conditioned only on the body state assigns the same motion distribution to different ball conditions when the body state is fixed. It cannot directly capture how the ball guides motion selection and adjustment, leaving RL to learn this relationship.

Even a rich motion repertoire does not ensure that task rewards lead to appropriate skill use.
A policy can earn high task rewards using only a narrow range of strokes.
The choice between forehand and backhand strokes in humanoid tennis illustrates this issue: ATHLETE~\cite{ATHLETE} constrains stroke choice through rules, while LATENT~\cite{LATENT} penalizes stroke style violations.
Human demonstrations, however, already record how players select and adjust their movements in response to the ball.

We propose \textbf{Ball-Conditioned Motion Prior (BaMP)}, which learns from paired motion and ball trajectories obtained from match videos.
By conditioning the motion prior on the ball state, BaMP learns how human movements vary with ball conditions and uses this relationship to guide control.
\Cref{fig:teaser} illustrates the diverse, human-like motions generated by BaMP across four racket sports.

Downstream RL does not necessarily preserve the ball-dependent motion patterns learned by the prior.
Distinct motions can yield similar task returns, while deviations from the demonstrations may yield higher returns.
This raises a central question: how do motion priors and task rewards jointly shape the robot's motion?
Our theoretical analysis shows that implicit regularization in our training objective discourages deviations from the motion induced by the prior, while maximizing task return favors adjustments that improve performance.
When alternative motions yield similar task returns, the prior favors retaining the learned patterns.
When the return gain outweighs the regularization cost of deviation, the policy adapts to the task.

We also introduce a simulation benchmark spanning tennis, table tennis, badminton, and pickleball to evaluate ball-return performance at difficulty levels approaching those of real matches.
The benchmark groups test balls by difficulty and jointly evaluates task performance, stroke usage, and motion quality.
BaMP achieves the highest task score among the evaluated methods in all four sports.
It also switches between forehand and backhand strokes in response to the incoming ball, without hand-crafted rules or rewards that prescribe stroke selection. Our contributions are as follows:
\begin{itemize}
    \item We propose BaMP, a ball-conditioned motion prior that guides stroke selection and motion adjustment during task execution.
    \item We provide a theoretical account of how motion priors and task rewards jointly shape the robot's motion. It explains how the prior guides motion choices left underdetermined by task rewards and when downstream RL preserves or reshapes the learned motion patterns.
    \item We introduce a unified simulation benchmark for humanoid control across four racket sports, with evaluation stratified by difficulty and covering task performance, stroke usage, and motion quality.
\end{itemize}

\begin{figure*}[t]
    \centering
    \includegraphics[width=0.95\textwidth]{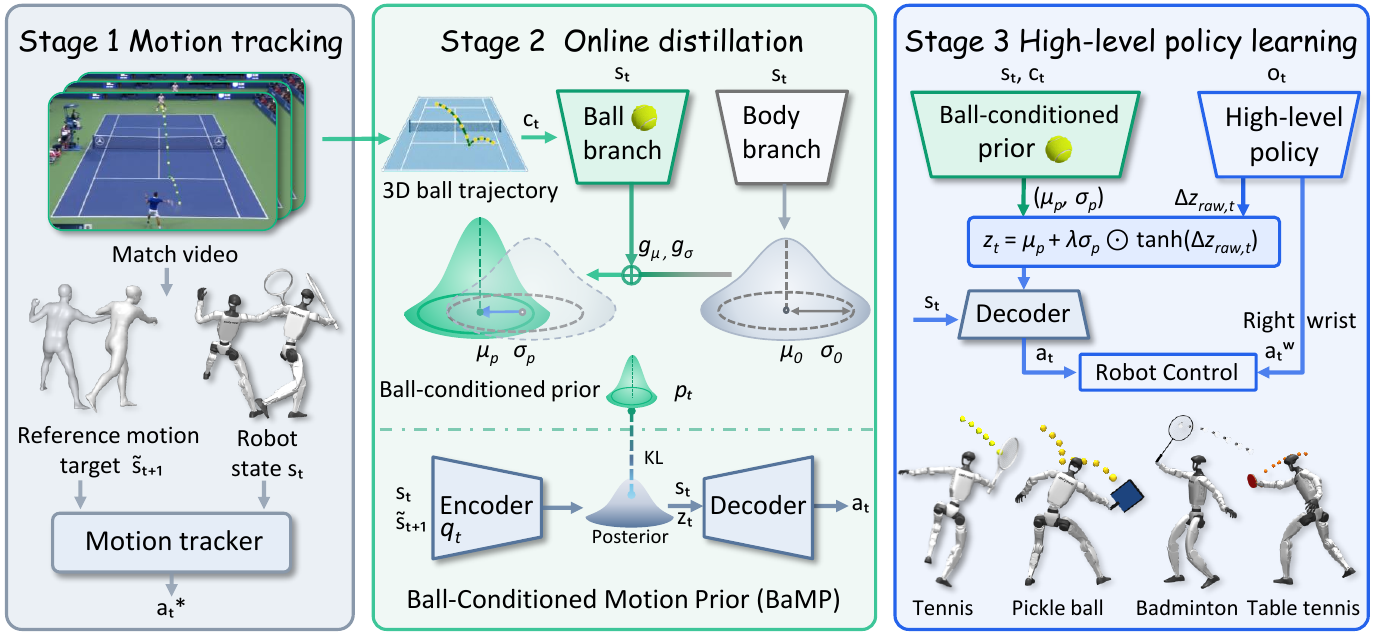}
    \caption{Overview of BaMP's three-stage training pipeline.
    We train a motion tracker on retargeted human motions, distill it into a ball-conditioned motion prior, and train a high-level policy for ball returns.}
    \label{fig:overview}
\end{figure*}

\section{Related Work}
\label{sec:related_work}

\paragraph{Humanoid Sports.} 
Recent work on humanoid sports demonstrates a wide range of athletic skills in humanoid robots and physically simulated characters, spanning soccer~\cite{Liu2021, Haarnoja2024, PhysicsFC, HumanoidGoalkeeper, Wang2026, PAiD, RoboNaldo, SkillX, SoccerBot}, basketball~\cite{SkillMimic, SkillMimic-V2, LearningToBall, HumanX}, and other sports~\cite{Won2021, RoboStriker, HUSKY, KungfuBot, KungfuBot2, SMPLOlympics}.
Methods for racket sports achieve sustained returns and rallies in tennis~\cite{Vid2Player3D, AdaPT, ATHLETE, LATENT, TaskNPoint}, badminton~\cite{I2I, HumanoidBadminton, Liu2025}, and table tennis~\cite{Wang2024, HITTER, PACE, SMASH, PingpongDuo}.
However, these methods use different experimental settings and evaluation protocols, making direct comparison difficult. 
Humanoid tennis studies typically report hit and return rates, and some also evaluate landing accuracy and motion quality~\cite{ATHLETE, LATENT, AdaPT}.
Aggregate metrics provide limited insight into the conditions under which a policy succeeds or fails.
Our benchmark evaluates ball-return performance across difficulty levels, alongside stroke usage and motion quality.

\paragraph{Latent Motion Priors.}
Existing methods learn latent motion representations from human demonstrations to provide reusable motor skills for humanoid tasks~\cite{NPMP, ASE, ControlVAE, CALM, CASE, NCP, PULSE, MaskedMimic, Omnigrasp, LATENT, SoccerBot, InterPrior, CHIP}.
Body-conditioned priors predict latent distributions from which motions can be sampled~\cite{ControlVAE, PULSE}.
A common pipeline distills a pretrained motion tracker into a latent representation~\cite{NPMP}; some methods learn the prior during distillation~\cite{PULSE, LATENT, InterPrior, CHIP}.
Omnigrasp~\cite{Omnigrasp}, LATENT~\cite{LATENT}, and SoccerBot~\cite{SoccerBot} pair body-conditioned priors with task policies for whole-body grasping, tennis, and soccer, respectively.
Recent priors also incorporate interaction context: InterPrior~\cite{InterPrior} uses human--object state history and sparse future goals in a variational prior, while CHIP~\cite{CHIP} conditions a discrete skill prior on scene, object, and task information.
We learn ball-dependent motion patterns from paired human motions and ball trajectories reconstructed from match videos.
BaMP uses the observed ball state to guide stroke selection and timing without explicit commands for either.
We further study how downstream RL preserves or reshapes these patterns to improve task performance.

\section{Method}
\label{sec:method}

\subsection{Overview and Setup}
\label{sec:overview_setup}

\paragraph{Task Definition.}
We consider a ball-return task in which a humanoid robot uses a racket to return balls over the net into the opponent's valid court area while maintaining balance.
Given its body state, ball information, and a return target, the robot controls its body to move and swing.
We train the control policy with reinforcement learning.

\paragraph{Pipeline.}
Our method, Ball-Conditioned Motion Prior (BaMP), learns and adapts ball-dependent motion through three training stages, as shown in \cref{fig:overview}.
In the first stage, we train a motion tracker to reproduce retargeted human motion from match videos.
In the second stage, we distill the tracker online to obtain a ball-conditioned motion prior, as described in \cref{sec:ball_prior}.
In the third stage, we train a high-level task policy with reinforcement learning to return balls, as detailed in \cref{sec:high_level_policy}.

\paragraph{Paired Motion--Ball Data Construction.}
We reconstruct both the player's full-body motion and the ball's 3D trajectory from match videos and align their timelines.
We estimate human poses with GVHMR~\cite{GVHMR} and retarget them to the Unitree G1 with GMR~\cite{GMR} to obtain robot reference motions.
We fit the ball's 3D trajectory using a flight model that accounts for gravity, air resistance, and the Magnus force.
To compensate for retargeting-induced racket displacement, we adjust the fitted ball trajectory to intersect the robot's racket center at contact while preserving physical feasibility.
See Appendix~\ref{sec:app-data} for details.

\paragraph{Motion Tracker.}
Following BeyondMimic~\cite{BeyondMimic}, we train a policy $\pi_T(a_t\mid s_t,\tilde{s}_{t+1})$ to track reference motions.
The body state $s_t$ includes base angular velocity, joint positions and velocities, and the previous action. The reference frame $\tilde{s}_{t+1}$ specifies the motion target at the next time step.
The tracker outputs proportional-derivative (PD) position targets $a_t$ for 26 body joints.
Wrist motions estimated from video and retargeted to the robot contain large errors.
Following LATENT~\cite{LATENT}, we therefore exclude the three joints of the racket-holding right wrist from the tracker's action space.
During training, random joint targets drive these joints so that the tracker learns to track the remaining joints under unknown wrist perturbations.

\subsection{Ball-Conditioned Motion Prior}
\label{sec:ball_prior}

\paragraph{Latent Motion Model.}
Following PULSE~\cite{PULSE}, BaMP distills the motion tracker into a student model consisting of an encoder, a decoder, and a prior.
The encoder uses the body state $s_t$ and the next reference frame $\tilde{s}_{t+1}$ to infer a distribution over the latent motion variable $z_t\in\mathbb{R}^{32}$.
We model this approximate posterior as a diagonal Gaussian $q(z_t\mid s_t,\tilde{s}_{t+1})=\mathcal{N}(z_t;\mu_q,\sigma_q^2)$, with mean $\mu_q$ and standard deviation $\sigma_q$ predicted by the encoder.
The decoder $D(z_t,s_t)$ maps a latent sampled from this posterior and the body state to body joint targets.
The prior predicts a distribution over $z_t$ without reference motion.
After distillation, we discard the encoder and retain the prior and decoder for downstream control.

\paragraph{Ball-Conditioned Motion Prior.}
Body-only motion priors~\cite{ControlVAE, PULSE, Omnigrasp, LATENT, SoccerBot} assign the same latent distribution to different ball trajectories at a given body state.
For example, from the same ready pose, different balls call for a forehand or a backhand, but a Gaussian body-only prior represents both motions with a single distribution.
Its mean may lie between the two motions, so decoded samples may resemble neither stroke.
We therefore condition BaMP's prior on the ball state and define a diagonal Gaussian distribution $p(z_t\mid s_t,c_t)$.

During distillation, we obtain $c_t=[m\,p_b,m\,v_b,m]\in\mathbb{R}^7$ from the paired ball trajectories, where $p_b$ and $v_b$ are the ball position and velocity in the robot's root frame.
The validity indicator $m$ equals one during the incoming-ball segment and zero otherwise, setting the entire condition to zero outside this segment.

A ball branch predicts corrections $g_\mu(s_t,c_t)$ and $g_\sigma(s_t,c_t)$ to the mean and log standard deviation, respectively.
A body branch provides the base mean $\mu_0(s_t)$ and standard deviation $\sigma_0(s_t)$.
We gate the ball branch with $m$ and combine the two branches as
\begin{equation}
\begin{aligned}
    \mu_p(s_t,c_t)
    &=\mu_0(s_t)+m\,g_\mu(s_t,c_t),\\
    \log\sigma_p(s_t,c_t)
    &=\log\sigma_0(s_t)+m\,g_\sigma(s_t,c_t).
    \end{aligned}
    \label{eq:ball_prior}
\end{equation}
When $m=0$, the prior relies on the body branch alone for follow-through and recovery.

\paragraph{Online Distillation.}
We jointly train the encoder, decoder, and ball-conditioned prior using online DAgger~\cite{DAgger}.
The student samples $z_t$ from the encoder's posterior $q(z_t\mid s_t,\tilde{s}_{t+1})$ and uses the decoder's output $D(z_t,s_t)$ to drive the environment.
The teacher tracker provides action labels $a_t^\ast=\pi_T(s_t,\tilde{s}_{t+1})$ at the same states visited by the student.
We minimize
\begin{equation}
    \mathcal{L}=\mathbb{E}_{d_{\mathrm{stu}}}\big[
    \lVert D(z_t,s_t)-a_t^\ast\rVert^2
    +\beta\,\mathrm{KL}(q_t\Vert p_t)\big],
    \label{eq:distillation}
\end{equation}
where $q_t=q(\cdot\mid s_t,\tilde{s}_{t+1})$, $p_t=p(\cdot\mid s_t,c_t)$, $d_{\mathrm{stu}}$ is the distribution of paired samples collected during student rollouts, and $\beta$ is the KL weight.
The reconstruction term trains the encoder and decoder to imitate the tracker; the KL term aligns the posterior and prior, providing the ball branch's only supervision.

\subsection{High-Level Policy Learning}
\label{sec:high_level_policy}

We freeze the distilled prior and decoder and train a high-level policy $\pi_\theta$ with PPO~\cite{PPO} to return balls.
Ball launch conditions sampled from match observations generate simulated trajectories with similar speed and landing-position distributions.

\paragraph{Policy.}
The high-level policy $\pi_\theta$ takes an observation $o_t$ containing the body state, ball information, and return target, and outputs a raw residual $\Delta z_{\mathrm{raw},t}$.
We apply a bounded transformation to obtain the latent action:
\begin{equation}
    \begin{aligned}
    z_t &= \mu_p+\lambda\,\sigma_p\odot\tanh(\Delta z_{\mathrm{raw},t}),\\
    \Delta z_{\mathrm{raw},t}
    &= \mu_\pi(o_t)+\sigma_\pi\odot\varepsilon,
    \quad\varepsilon\sim\mathcal{N}(0,I).
    \end{aligned}
    \label{eq:latent_action}
\end{equation}
Here, $\mu_p$ and $\sigma_p$ are the prior mean and standard deviation, $\mu_\pi(o_t)$ is the actor's raw residual mean, and $\sigma_\pi$ is a state-independent exploration standard deviation.
We set $\lambda=2$, and $\odot$ denotes elementwise multiplication.
The frozen decoder maps $z_t$ and $s_t$ to body joint targets, while the high-level policy $\pi_\theta$ directly controls the racket-holding wrist.
The reward encourages valid returns without directly constraining or distinguishing forehand and backhand strokes.
Appendix~\ref{sec:app-training-setup} provides the training details.

\subsection{What the Prior Learns and What RL Retains}
\label{sec:retention}

\begin{table*}[t]
    \centering
    \caption{How prior learning and reward constraints govern the retention of ball-dependent motion patterns.}
    \label{tab:retention_regimes}
    \renewcommand{\arraystretch}{1.2}
    \newcommand{\retentioncell}[2]{\parbox[t]{#1\textwidth}{\raggedright #2}}
    \newcommand{\retentionlabel}[2]{\parbox[t]{#1\textwidth}{\centering #2}}
    \begin{tabular}{@{}ccc@{}}
        \toprule
        \retentionlabel{0.23}{Ball-dependent motion}
        & \retentionlabel{0.34}{Underdetermined by reward}
        & \retentionlabel{0.38}{Strongly constrained by reward} \\
        \midrule
        \retentionlabel{0.23}{Well learned by the prior}
        & \retentioncell{0.34}{\textbf{Prior preferences persist:} learned preferences guide forehand--backhand selection.}
        & \retentioncell{0.38}{\textbf{Prior initializes, reward determines:} near $f_p$ early, near $f_r$ at convergence (swing timing).} \\
        \addlinespace
        \retentionlabel{0.23}{Poorly learned by the prior}
        & \retentioncell{0.34}{\textbf{Neither determines:} remains near $f_{p,0}$.}
        & \retentioncell{0.38}{\textbf{Reward determines:} converges near $f_r$ (interception position).} \\
        \bottomrule
    \end{tabular}
\end{table*}

Human demonstrations encode responses to the ball, while task rewards evaluate their outcomes.
Different motions can achieve similar returns, leaving some human preferences unspecified.
We examine which ball-dependent patterns distillation captures and when they persist during RL.

\paragraph{Problem Setup.}
We consider a ball-conditioned prior $p_c$ and a body-only motion prior $p_0$.
Let $\hat{\pi}_c$ and $\hat{\pi}_0$ denote the respective policies trained under identical settings.
Assuming convergence, we compare their generated motions under the same initial body state $s$ and ball condition $c$.
We describe each stroke by a trajectory-derived quantity $f$, either continuous (swing timing or interception position) or categorical (forehand or backhand).
Appendices~\ref{sec:app-retention} and~\ref{sec:app-behavior} provide the derivations and measurement details, respectively.

\paragraph{What Distillation Captures.}
Through the KL term in \cref{eq:distillation}, the prior learns how reference motions vary with the ball beyond what the body state already reveals.
For a fixed encoder, its optimal mean is the conditional expectation $\mu_p^\star=\mathbb{E}[\mu_q\mid s_t,c_t]$.
We focus on this mean: the prior standard deviation sets the range of RL corrections but does not affect motion generated with zero residuals.
The encoder does not observe $c_t$, and earlier responses to the ball are already encoded in $s_t$.
Thus, each step can capture only the variation in the next reference state $\tilde{s}_{t+1}$ that still depends on $c_t$ after fixing $s_t$.
This variation is pronounced at abrupt transitions, such as stroke selection and swing onset.
Anticipatory movement toward an interception position instead requires accumulating small changes over many steps.
We therefore expect the former decisions to be easier to distill.

\paragraph{How RL Uses the Prior.}
During RL, task improvement competes with regularization toward the prior, determining whether learned responses persist.
PPO trains $\pi_\theta$ by maximizing
\begin{equation}
    J(\theta)=L^{\mathrm{CLIP}}(\theta)
    +\alpha_0\,\mathbb{E}_t\mathcal{H}[\tanh(\Delta z_{\mathrm{raw},t})],
    \label{eq:ppo_entropy}
\end{equation}
where $L^{\mathrm{CLIP}}$ is the clipped policy objective and $\alpha_0$ weights the entropy bonus.
This objective has no explicit prior KL penalty, but entropy after the $\tanh$ transformation pulls the residual mean toward zero.
As $\mu_\pi$ moves away from zero, more samples enter the flat regions of $\tanh$, compressing the transformed distribution.
For a fixed observation and exploration standard deviation $\sigma_\pi>0$, the per-dimension gradient is
\[
    \partial_{\mu_\pi}\mathcal{H}[\tanh(\Delta z_{\mathrm{raw}})]
    =-2\,\mathbb{E}[\tanh(\mu_\pi+\sigma_\pi\varepsilon)].
\]
Entropy therefore peaks at $\mu_\pi=0$ and decreases strictly with $|\mu_\pi|$, regularizing $z_t$ toward $\mu_p$.
For small residual means, a second-order expansion around zero gives a local quadratic penalty.
This penalty motivates the following KL-regularized surrogate:
\begin{equation}
    \tilde{J}_o(\pi)=\mathbb{E}_{\pi_o}[Q(o,\cdot)]
    -\alpha\,\mathrm{KL}(\pi_o\Vert\bar{p}_t).
    \label{eq:implicit_kl}
\end{equation}
Here, $\pi_o=\pi(\cdot\mid o)$ is the latent action distribution in this surrogate model, $\bar{p}_t=\bar{p}(\cdot\mid s_t,c_t)$, $Q$ is the task action value, and $\alpha$ equals $\alpha_0$ times the within-batch advantage standard deviation.
The Gaussian reference $\bar{p}$ shares the prior mean $\mu_p$ but is slightly broader.
Equation~\eqref{eq:implicit_kl} is a single-step RL objective regularized toward a behavior prior~\cite{Levine2018}.

\paragraph{Adaptation of Continuous Responses.}
A continuous quantity $f$ depends on actions throughout a stroke.
Let $f^\star$ be its value when the trained policy executes the raw residual mean at each step, and $f_p$ its value under zero residuals ($z_t=\mu_p$).
Let $Q(f)$ be the expected task return at $f$, and $f_r$ its local maximizer nearest $f_p$.
Near $f_r$, write $Q(f)\approx Q(f_r)-\tfrac{k}{2}(f-f_r)^2$, where $k\ge0$ measures reward curvature.
If $f$ depends approximately linearly on latent residuals, their effective scale in the space of $f$ is $\sigma^2$, giving a prior penalty of strength $\alpha/\sigma^2$ for $\alpha>0$.
The stationary point of this local quadratic objective is
\begin{equation}
    f^\star\approx w f_p+(1-w)f_r,\qquad
    w=\frac{\alpha}{\alpha+k\sigma^2}.
    \label{eq:continuous_tradeoff}
\end{equation}
Thus, stronger reward curvature relative to prior regularization reduces the prior weight $w$.
For distillable but reward-constrained decisions, the learned motion may initially yield $f$ near $f_p$: before RL discovers the benefit of changing $f$, weak value sensitivity corresponds to small $k$ and large $w$.

To compare the two policies, let $f_H$ denote the corresponding quantity measured from human motion and define its conditional difference as $\Delta_H=\mathbb{E}[f_H\mid s,c]-\mathbb{E}[f_H\mid s]$.
For $\Delta_H\ne0$, define the fraction learned by the prior, $R$, through $f_{p,c}-f_{p,0}=R\Delta_H$.
If the policies have approximately the same $f_r$ and $w$, subtracting \cref{eq:continuous_tradeoff} gives
\begin{equation}
    f_c^\star-f_0^\star
    \approx w(f_{p,c}-f_{p,0})=wR\Delta_H.
    \label{eq:continuous_retention}
\end{equation}
Equation~\eqref{eq:continuous_retention} separates incomplete capture during distillation ($R$) from subsequent adjustment during RL ($w$).

\paragraph{Retention of Categorical Preferences.}
For a finite set of choices, RL changes their probabilities rather than moving $f$ toward a single $f_r$.
Assume expected return depends only on the selected category.
At the step determining forehand versus backhand, the optimum of the surrogate in \cref{eq:implicit_kl} over all distributions is $\pi^\star\propto\bar{p}\,e^{Q/\alpha}$.
Integrating over the latent regions producing each stroke gives $\mathrm{logit}\,\pi^\star(\mathrm{FH})=\mathrm{logit}\,\bar{p}(\mathrm{FH})+\Delta Q/\alpha$, where FH and BH denote forehand and backhand, $\Delta Q=Q(\mathrm{FH})-Q(\mathrm{BH})$, and $\mathrm{logit}\,P=\log\frac{P}{1-P}$.
If both optima share the same $\Delta Q/\alpha$, their forehand probabilities satisfy
\begin{equation}
    \mathrm{logit}\,\pi_c^\star-\mathrm{logit}\,\pi_0^\star
    =\mathrm{logit}\,\bar{p}_c-\mathrm{logit}\,\bar{p}_0.
    \label{eq:categorical_retention}
\end{equation}
The reference log-odds difference is preserved exactly.
If $|\Delta Q|/\alpha$ is too large, however, both probabilities saturate near zero or one, and their difference vanishes.
Away from saturation, ball-dependent stroke choices can therefore persist without an explicit reward for choosing forehand or backhand.

\begin{table*}[t]
  \centering
  \caption{Main comparison across four racket sports.
    Bold marks the best result within each sport, excluding PPO (gray, trained without human motion data);
    for Share (rounded to integers), the best split is closest to 50:50.
    --- denotes an unused racket face;
    N/A denotes unavailable or undefined jitter.
    }
  \label{tab:main}
  \definecolor{sportlightgreen}{HTML}{EAF4E8}
  \definecolor{sportlightblue}{HTML}{E8F1FB}
  \newcommand{\sportcell}[2]{%
    \multicolumn{1}{@{}>{\columncolor{#1}[0pt][0pt]}c@{}}{\kern3pt#2\kern3pt}%
  }
  \newcommand{\sportlabel}[3]{%
    \multirow{-#1}{*}{\itshape\shortstack{%
      \shortstack{#2}\\[2pt]
      #3}}%
  }
  \newlength{\tabmaintierw}\settowidth{\tabmaintierw}{Med.}
  \scalebox{0.9}{%
  \begin{tabular}{@{}c l@{\hspace{8pt}}cc ccc@{\hspace{12pt}}c@{\hspace{6pt}}c cc@{\hspace{0.6em}}cc@{}}
    \toprule
    & & \multicolumn{5}{@{}c@{\hspace{12pt}}}{Task performance}
    & \multicolumn{4}{c@{\hspace{0.6em}}}{Forehand / backhand}
    & \multicolumn{2}{c}{Motion quality} \\
    \cmidrule(lr){3-7}\cmidrule(lr){8-11}\cmidrule(lr){12-13}
    & & Task & Return & \multicolumn{3}{c@{\hspace{12pt}}}{Return rate by}
    & \multicolumn{2}{@{}c}{Share} & \multicolumn{2}{c@{\hspace{0.6em}}}{Success}
    & \multicolumn{2}{r@{}}{Upper-body} \\
    & & score & rate & \multicolumn{3}{c@{\hspace{12pt}}}{difficulty (\%)\,$\uparrow$}
    & \multicolumn{2}{@{}c}{(\%)} & \multicolumn{2}{c@{\hspace{0.6em}}}{(\%)\,$\uparrow$}
    & Falls\,$\downarrow$ & jitter\,$\downarrow$ \\
    \cmidrule(lr){5-7}\cmidrule(l{0pt}r{\tabcolsep}){8-9}\cmidrule(l{\tabcolsep}r{\tabcolsep}){10-11}
    Sport & Method & (\%)\,$\uparrow$ & (\%)\,$\uparrow$
    & \makebox[\tabmaintierw]{Easy} & \makebox[\tabmaintierw]{Med.}
    & \makebox[\tabmaintierw]{Hard}
    & FH & BH & FH & BH & (/100\,s) & ($10^{-2}{}^\circ$) \\
    \midrule
    \sportcell{sportlightgreen}{} & \textcolor{gray}{PPO}~\cite{PPO} & \textcolor{gray}{32.0} & \textcolor{gray}{60.1} & \textcolor{gray}{80.2} & \textcolor{gray}{67.3} & \textcolor{gray}{32.9}
      & \textcolor{gray}{100} & \textcolor{gray}{0} & \textcolor{gray}{89.9} & \textcolor{gray}{---} & \textcolor{gray}{18.27} & \textcolor{gray}{12.7} \\
    \sportcell{sportlightgreen}{} & AMP~\cite{AMP} & 18.3 & 41.7 & 62.0 & 45.5 & 17.5
      & 100 & 0 & 70.3 & --- & 25.4 & 12.7 \\
    \sportcell{sportlightgreen}{} & Vid2Player3D~\cite{Vid2Player3D} & 35.8 & 39.6 & 66.4 & 42.7 & 9.7
      & 0 & 100 & --- & 79.7 & 0.74 & 11.8 \\
    \sportcell{sportlightgreen}{} & PULSE~\cite{PULSE} & 45.8 & 48.7 & 70.7 & 51.9 & 23.6
      & 100 & 0 & 94.5 & --- & 0.33 & 9.7 \\
    \sportcell{sportlightgreen}{} & ATHLETE~\cite{ATHLETE} & 0.0 & 0.0 & 0.0 & 0.0 & 0.0
      & 25 & 75 & 0.0 & 0.0 & 46.2 & 19.9 \\
    \sportcell{sportlightgreen}{} & BaMP w/o ball & 47.9 & 51.3 & 82.0 & 55.9 & 16.0
      & 100 & 0 & 90.0 & --- & 0.24 & 6.6 \\
    \sportcell{sportlightgreen}{\sportlabel{7}{Tennis}{%
      \includegraphics[trim=40bp 40bp 55bp 35bp,clip,width=10pt,height=10pt,keepaspectratio]{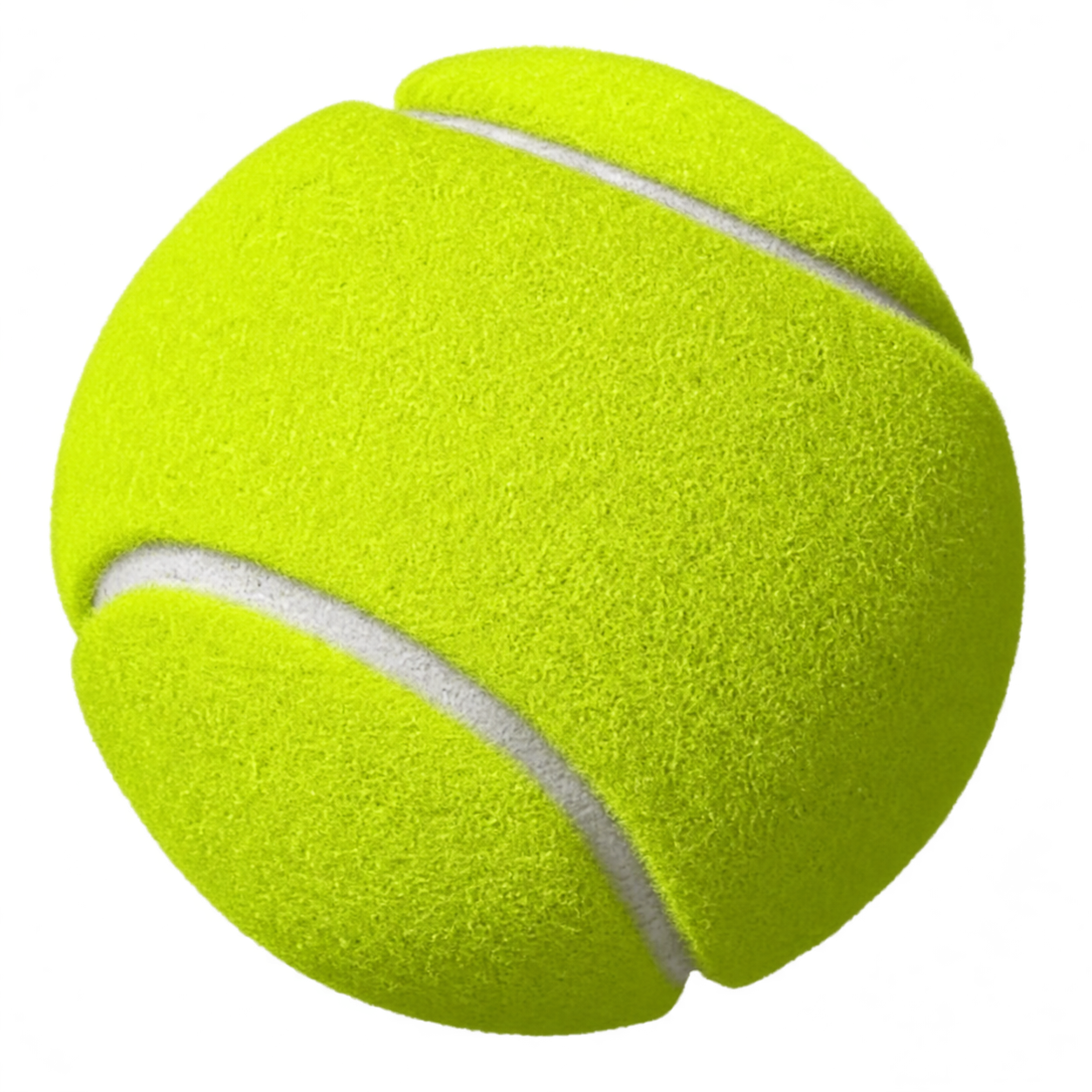}}} & \textbf{BaMP} & \textbf{61.8} & \textbf{64.5} & \textbf{88.8} & \textbf{80.5} & \textbf{24.1}
      & \textbf{45} & \textbf{55} & \textbf{96.8} & \textbf{93.2} & \textbf{0.09} & \textbf{6.5} \\
    \midrule
    \sportcell{sportlightblue}{} & \textcolor{gray}{PPO}~\cite{PPO} & \textcolor{gray}{56.2} & \textcolor{gray}{59.0} & \textcolor{gray}{84.9} & \textcolor{gray}{64.1} & \textcolor{gray}{28.0}
      & \textcolor{gray}{100} & \textcolor{gray}{0} & \textcolor{gray}{85.5} & \textcolor{gray}{---} & \textcolor{gray}{2.1} & \textcolor{gray}{25.6} \\
    \sportcell{sportlightblue}{} & AMP~\cite{AMP} & 57.6 & 60.0 & 86.4 & 65.9 & 27.6
      & 100 & 0 & 88.7 & --- & 1.7 & 20.6 \\
    \sportcell{sportlightblue}{} & PULSE~\cite{PULSE} & 27.2 & 27.4 & 47.1 & 26.7 & 8.2
      & 68 & 32 & 71.7 & 0.0 & 0.02 & \textbf{6.3} \\
    \sportcell{sportlightblue}{} & HITTER~\cite{HITTER} & 0.0 & 0.1 & 0.4 & 0.0 & 0.0
      & 74 & 26 & 14.3 & 0.0 & 16.5 & N/A \\
    \sportcell{sportlightblue}{} & PACE~\cite{PACE} & 62.7 & 62.7 & 93.3 & 66.8 & 28.1
      & 100 & 0 & 81.7 & --- & \textbf{0.00} & 28.9 \\
    \sportcell{sportlightblue}{} & BaMP w/o ball & 51.3 & 53.7 & 91.7 & 55.9 & 13.7
      & 100 & 0 & 72.9 & --- & 0.17 & 19.1 \\
    \sportcell{sportlightblue}{\sportlabel{7}{Table\\Tennis}{%
      \includegraphics[trim=280bp 240bp 245bp 210bp,clip,width=10pt,height=10pt,keepaspectratio]{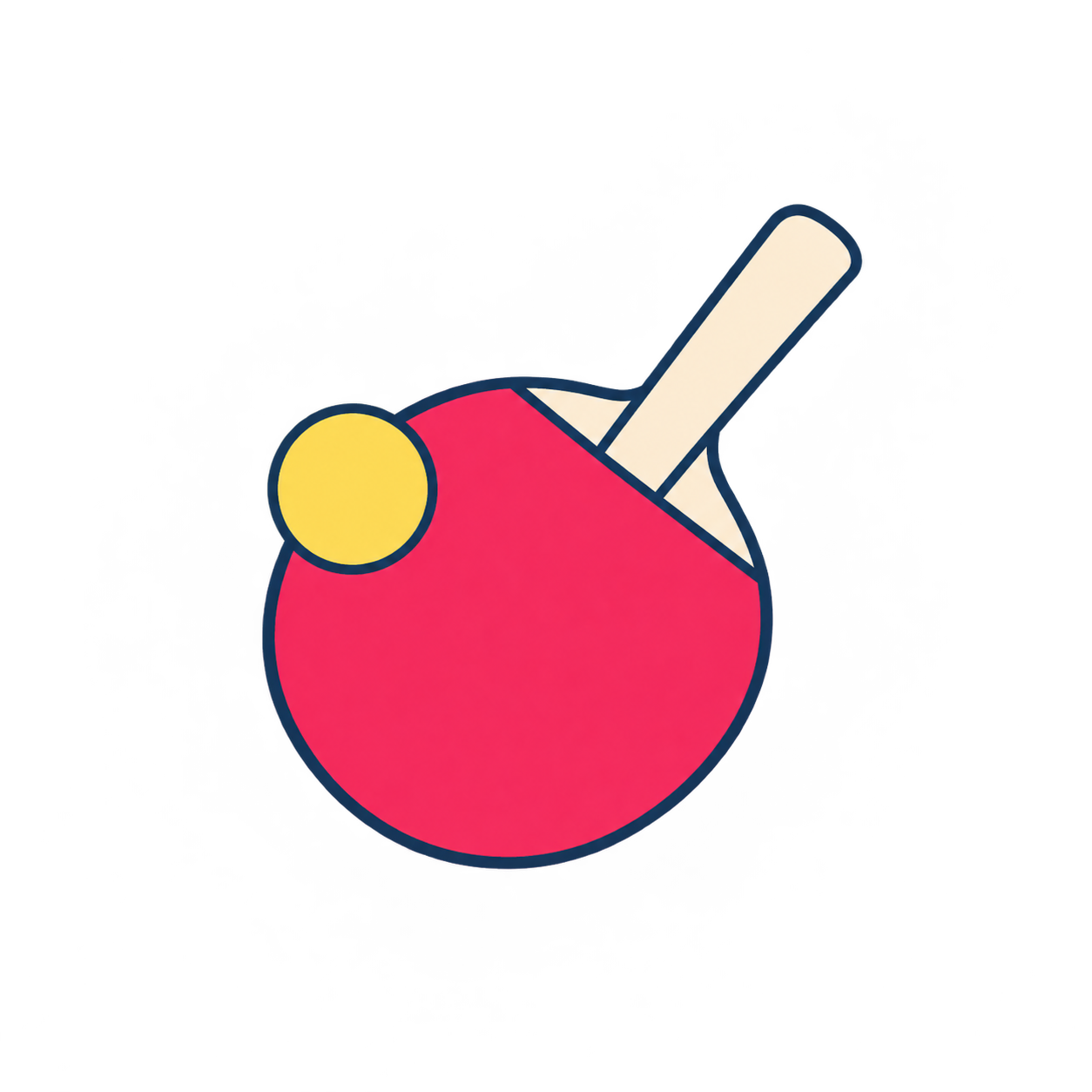}}} & \textbf{BaMP} & \textbf{64.2} & \textbf{64.9} & \textbf{96.2} & \textbf{67.3} & \textbf{31.2}
      & \textbf{54} & \textbf{46} & \textbf{95.2} & \textbf{95.2} & \textbf{0.00} & 9.6 \\
    \midrule
    \sportcell{sportlightgreen}{} & \textcolor{gray}{PPO}~\cite{PPO} & \textcolor{gray}{43.9} & \textcolor{gray}{44.5} & \textcolor{gray}{85.0} & \textcolor{gray}{34.3} & \textcolor{gray}{14.3}
      & \textcolor{gray}{0} & \textcolor{gray}{100} & \textcolor{gray}{0.0} & \textcolor{gray}{92.1} & \textcolor{gray}{0.24} & \textcolor{gray}{22.0} \\
    \sportcell{sportlightgreen}{} & AMP~\cite{AMP} & 48.0 & 48.7 & 86.6 & 37.5 & 22.1
      & 0 & 100 & 0.0 & 91.5 & 0.26 & 21.0 \\
    \sportcell{sportlightgreen}{} & PULSE~\cite{PULSE} & 28.4 & 28.6 & 61.3 & 17.8 & 6.6
      & 0 & 100 & --- & 76.0 & \textbf{0.04} & \textbf{10.0} \\
    \sportcell{sportlightgreen}{} & BaMP w/o ball & 49.8 & 50.2 & 86.1 & 47.0 & 17.6
      & 0 & 100 & 0.0 & 91.5 & 0.21 & 13.0 \\
    \sportcell{sportlightgreen}{\sportlabel{5}{Badminton}{%
      \includegraphics[trim=60bp 60bp 80bp 90bp,clip,width=10pt,height=10pt,keepaspectratio]{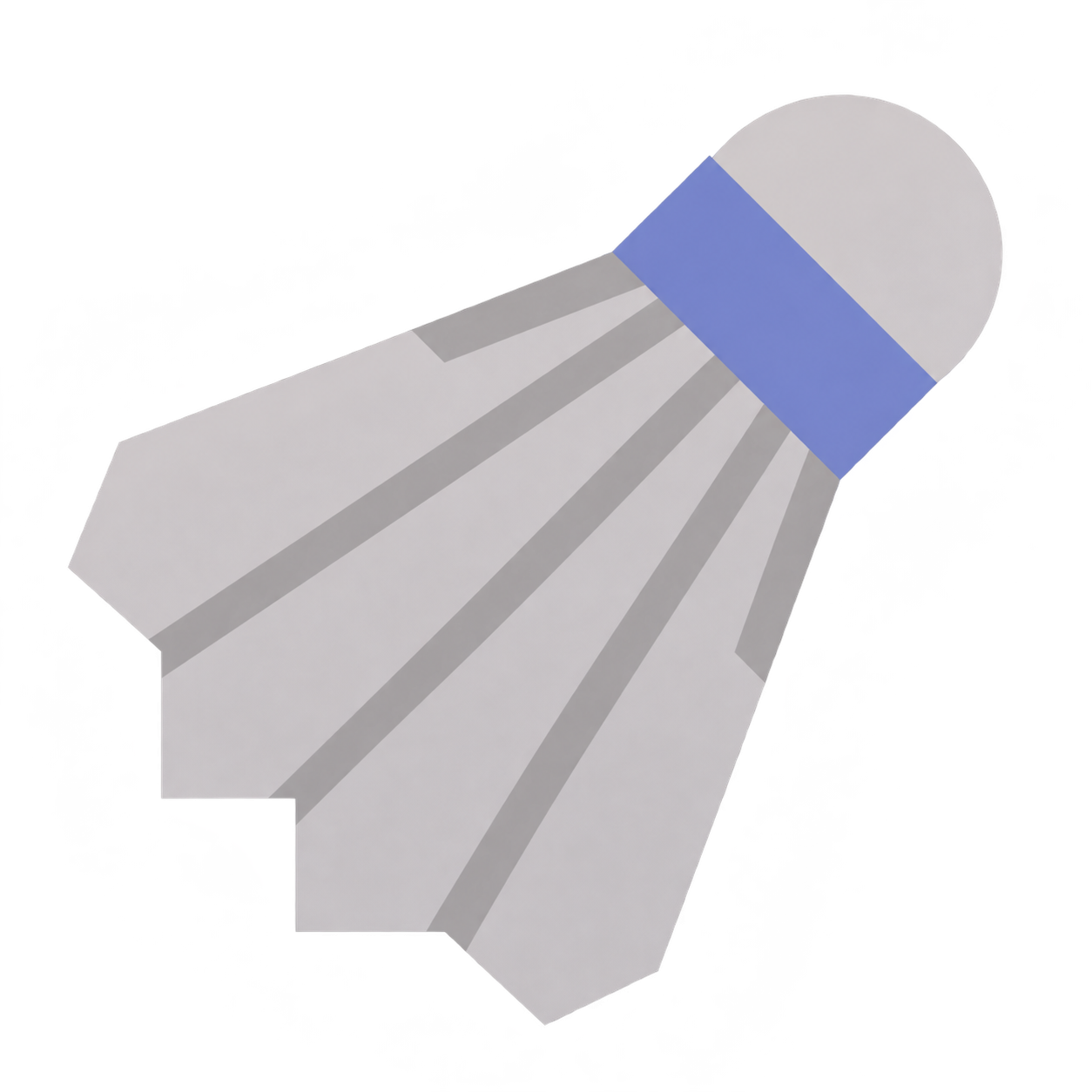}}} & \textbf{BaMP} & \textbf{67.4} & \textbf{68.3} & \textbf{87.6} & \textbf{70.2} & \textbf{47.2}
      & \textbf{44} & \textbf{56} & \textbf{86.0} & \textbf{91.9} & 0.26 & 12.0 \\
    \midrule
    \sportcell{sportlightblue}{} & \textcolor{gray}{PPO}~\cite{PPO} & \textcolor{gray}{28.9} & \textcolor{gray}{51.3} & \textcolor{gray}{87.1} & \textcolor{gray}{57.1} & \textcolor{gray}{9.9}
      & \textcolor{gray}{46} & \textcolor{gray}{54} & \textcolor{gray}{77.6} & \textcolor{gray}{86.5} & \textcolor{gray}{16.6} & \textcolor{gray}{18.2} \\
    \sportcell{sportlightblue}{} & AMP~\cite{AMP} & 39.4 & 57.7 & 84.4 & 66.3 & 22.5
      & 47 & 53 & 80.9 & 84.9 & 10.8 & 13.0 \\
    \sportcell{sportlightblue}{} & PULSE~\cite{PULSE} & 45.6 & 46.9 & 77.6 & 48.9 & 14.2
      & 0 & 100 & 0.0 & 78.1 & \textbf{0.26} & \textbf{10.5} \\
    \sportcell{sportlightblue}{} & BaMP w/o ball & 55.7 & 58.2 & 84.7 & 64.8 & 25.1
      & 54 & 46 & 89.2 & 84.4 & 0.75 & 12.0 \\
    \sportcell{sportlightblue}{\sportlabel{5}{Pickleball}{%
      \includegraphics[trim=95bp 10bp 90bp 20bp,clip,width=10pt,height=10pt,keepaspectratio]{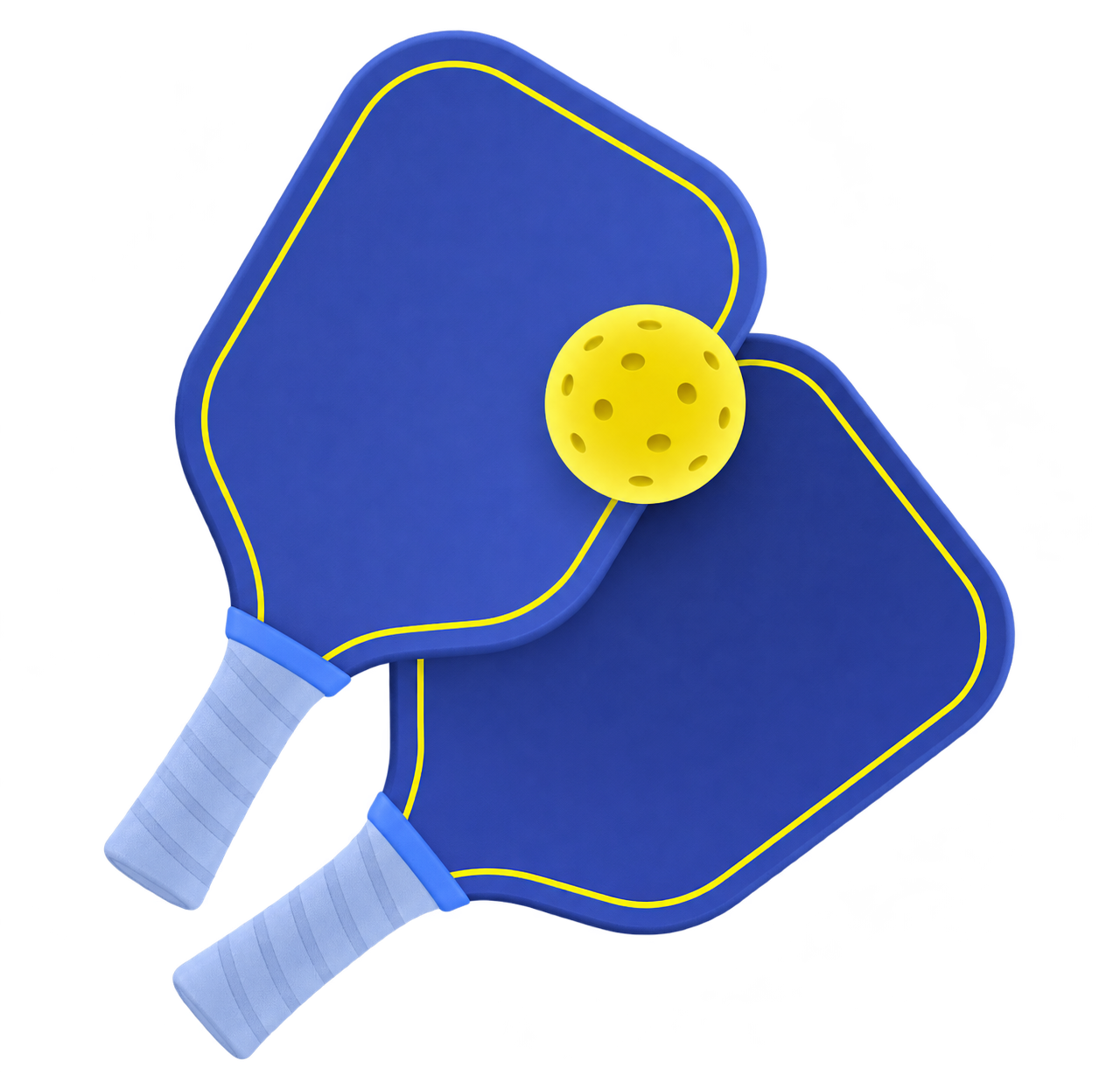}}} & \textbf{BaMP} & \textbf{65.1} & \textbf{67.8} & \textbf{95.0} & \textbf{78.5} & \textbf{29.9}
      & \textbf{49} & \textbf{51} & \textbf{94.4} & \textbf{89.6} & 0.78 & 12.3 \\
    \bottomrule
  \end{tabular}%
  }
\end{table*}

\paragraph{What Rewards Cannot Teach.}
Retention requires both capture during distillation and room for the learned preferences under task optimization.
For continuous responses, retention requires large $R$ and a prior weight $w$ close to one.
For categorical choices, the reference probabilities must depend on the ball condition and remain unsaturated after the task-value shift.
\textbf{A ball-conditioned prior can preserve human response preferences that task rewards alone do not specify.}
When task rewards strongly favor particular responses, RL can instead reshape learned patterns or acquire responses that the prior captures poorly.
Table~\ref{tab:retention_regimes} summarizes these combinations.
This suggests using demonstrations to supply preferences left underdetermined by task rewards, while allowing RL to adjust responses that affect success.

\section{Experiments}
\label{sec:experiments}

\subsection{Data and Setup}
\label{sec:data_setup}

\paragraph{Data.}
Our tennis motions come from public match broadcasts in F3Set~\cite{F3Set}, E2E-Spot-Tennis~\cite{E2E-Spot}, and TenniSet~\cite{TenniSet}.
Following the pipeline in \cref{sec:overview_setup}, we obtain 4,025 robot motion clips totaling approximately 172.5 minutes, including 2,521 strokes paired with ball trajectories.
In addition, the table tennis data comprise 3,334 robot motion clips totaling approximately 187.7 minutes, with 933 strokes paired with ball trajectories; badminton comprises 796 clips totaling approximately 103.2 minutes, with 884 paired strokes; and pickleball comprises 122 clips totaling approximately 14.1 minutes, with 54 paired strokes.
Appendix~\ref{sec:app-data} provides additional data details.

\paragraph{Evaluation Protocol.}
We train and evaluate in mjlab~\cite{mjlab} using the Unitree G1 at 50\,Hz.
We build a G1 environment for each of the four racket sports, with balls delivered at match pace.
We describe the tennis protocol below; the other sports follow the same evaluation framework with sport-specific ball trajectories.
All methods use the same fixed test set of 4,000 balls, evenly split between the forehand and backhand sides.
Each trajectory is generated by a physics model from a real ball trajectory in a match, with perturbations to its launch point, speed, and landing point; the generation seed differs from training.
Each episode contains up to four consecutive balls, with no reset of the robot state between balls.
A fall, an out-of-bounds event, or a timeout ends the episode early.

\paragraph{Metrics.}
A return is successful if the robot hits the ball over the net and its first landing is inside the opponent's singles court.
\emph{Task score} is the total number of successful returns divided by four times the number of evaluation episodes, reported as a percentage.
Episodes that end early or yield no successful returns remain in the denominator, so the score measures completion of four-ball sequences.
We divide test balls into \emph{Easy}, \emph{Medium}, and \emph{Hard} using required movement speed, with table tennis trajectories additionally stratified across coupled ball speed and incidence angle bands.
\emph{Return rate} is the unweighted mean of the return rates in these three groups.
\emph{FH} and \emph{BH} report the proportions of strokes made with the forehand and backhand racket faces, together with their respective success rates; this classification is independent of the side from which the ball approaches.
\emph{Falls} counts episodes terminated by a fall per 100\,s of simulation.
\emph{Upper-body jitter} measures motion smoothness as the root mean square of high-frequency components in waist and arm joint angles before contact.

\paragraph{Baselines.}
We compare BaMP with representative baselines shared across sports and methods developed for individual sports.
We evaluate PPO~\cite{PPO}, AMP~\cite{AMP}, and PULSE~\cite{PULSE} across all four sports.
AMP uses human motions through a discriminator-based style reward.
PULSE adds latent residuals directly to the prior mean, whereas we bound the residuals with $\tanh$ and scale them by the prior standard deviation.
For tennis, we compare with Vid2Player3D~\cite{Vid2Player3D}, which generates reference motions with an MVAE and executes them through a motion tracker.
We evaluate the publicly released ATHLETE~\cite{ATHLETE} checkpoint without finetuning to measure its transfer to our task.
We seek to reproduce AdaPT~\cite{AdaPT} and LATENT~\cite{LATENT} for quantitative comparison, but the available public resources are insufficient for full reproduction.
For table tennis, we compare with HITTER~\cite{HITTER} and PACE~\cite{PACE}.
HITTER combines model-based stroke planning with RL-based whole-body control, while PACE uses end-to-end RL augmented by physics-based prediction.
We also evaluate a body-only motion prior, denoted BaMP w/o ball in \cref{tab:main}, by removing the prior's ball input while keeping all other training settings unchanged.
Appendix~\ref{sec:app-training} provides our model and training details; Appendix~\ref{sec:app-evaluation} describes the evaluation protocols and baseline implementations.

\subsection{Benchmark Results}

As shown in \cref{tab:main}, BaMP achieves the highest task score among the evaluated methods across all four sports.
In tennis, it also achieves the lowest fall frequency, at 0.09 falls per 100\,s, and the lowest upper-body jitter.
Compared with BaMP w/o ball, ball conditioning increases the task score by 13.9, 12.9, 17.6, and 9.4 percentage points in tennis, table tennis, badminton, and pickleball, respectively.
BaMP w/o ball relies almost exclusively on a single racket face in tennis, table tennis, and badminton, whereas BaMP uses both faces across all four sports: forehands account for 44--54\% of strokes, and both stroke types achieve success rates of at least 86.0\%.
In \cref{sec:prior_ball_behavior}, we examine which ball-dependent responses the prior learns during distillation and how downstream RL reshapes them.

\subsection{What the Prior Learns and What RL Retains}
\label{sec:prior_ball_behavior}

To test the analysis in Sec.~\ref{sec:retention}, we examine stroke selection, swing timing, and interception position before and after RL.

\paragraph{Evaluation Setup.}
We compare the BaMP and body-only priors from Stage~2 and their final policies from Stage~3.
Each prior is evaluated alone by decoding its latent mean with the current body state at every step.
Reward and training settings are matched within each comparison.
See Appendix~\ref{sec:app-behavior} for experimental details.

\begin{figure}[tp]
    \centering
    \newcommand{\priorballaxis}[6]{%
        \par\nointerlineskip
        \begin{tikzpicture}[x=#1,y=1pt,line width=0.4pt,
            every node/.style={font=\scriptsize,inner sep=0pt}]
            \useasboundingbox (0,-#6) rectangle (1,2);
            \begin{scope}[overlay]
                \draw (#2,0) -- (#3,0);
                \foreach \pos/\value in {#4} {
                    \draw (\pos,0) -- (\pos,-3);
                    \node[anchor=north] at (\pos,-5) {\value};
                }
                \foreach \pos/\value in {#5} {
                    \node[anchor=north] at (\pos,-15) {\value};
                }
            \end{scope}
        \end{tikzpicture}\par
    }
    \begin{subfigure}{\linewidth}
        \centering
        \includegraphics[width=\linewidth,trim=0 50.244bp 0 0,clip]{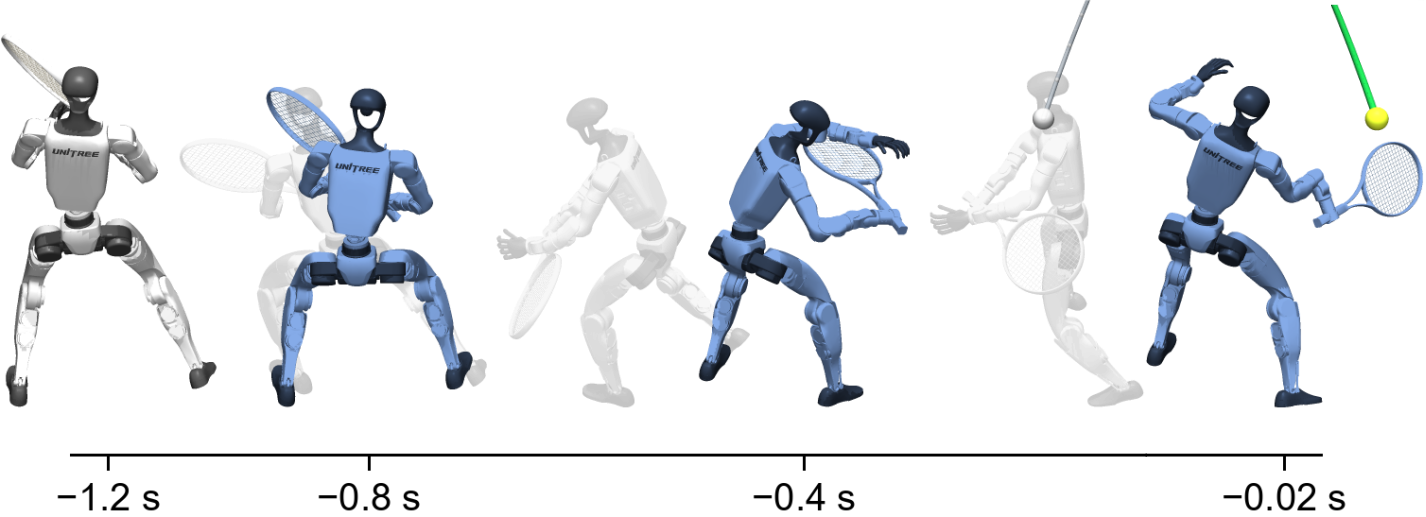}
        \priorballaxis{\linewidth}{0.04909}{0.92707}
            {0.07574/$-1.2$ s,0.25877/$-0.8$ s,0.56381/$-0.4$ s,0.90042/$-0.02$ s}{}{14}
        \caption{Forehand--backhand selection under original (white) and mirrored (blue) ball trajectories from the same initial body state.}
        \label{fig:prior_ball_behavior_a}
    \end{subfigure}
    \par\medskip
    \begin{subfigure}{\linewidth}
        \centering
        \includegraphics[width=\linewidth,trim=0 90.739bp 0 0,clip]{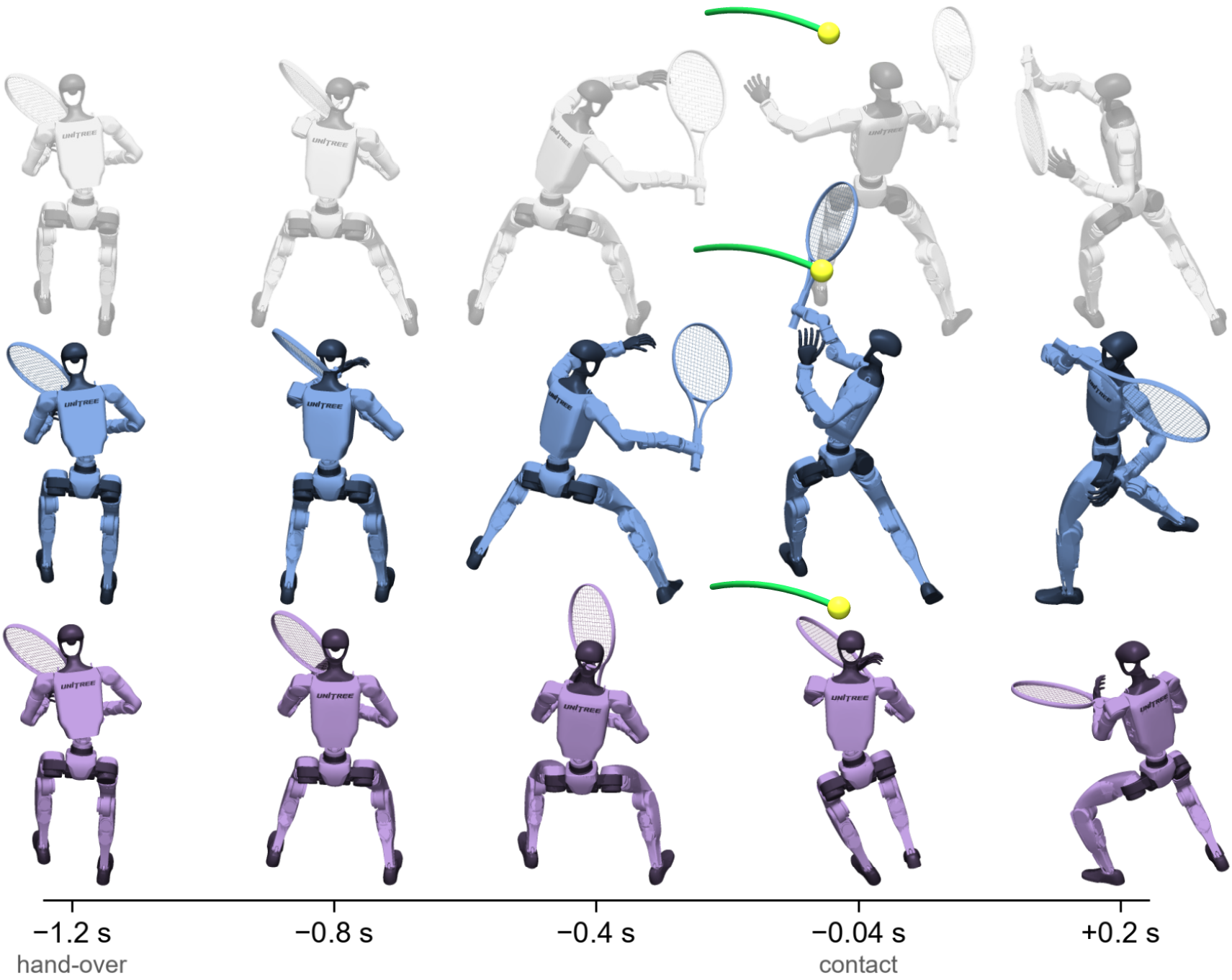}
        \priorballaxis{\linewidth}{0.03507}{0.93279}
            {0.05845/$-1.2$ s,0.27119/$-0.8$ s,0.48364/$-0.4$ s,0.69696/$-0.04$ s,0.90941/$+0.2$ s}
            {0.05845/prior takes control,0.69696/contact}{24}
        \caption{Comparison of forehand motions. From top to bottom: tracker (white), BaMP prior (blue), and body-only motion prior (purple).}
        \label{fig:prior_ball_behavior_b}
    \end{subfigure}
    \par\medskip
    \begin{subfigure}{\linewidth}
        \centering
        \includegraphics[width=0.8\linewidth,trim=0 87.739bp 0 0,clip]{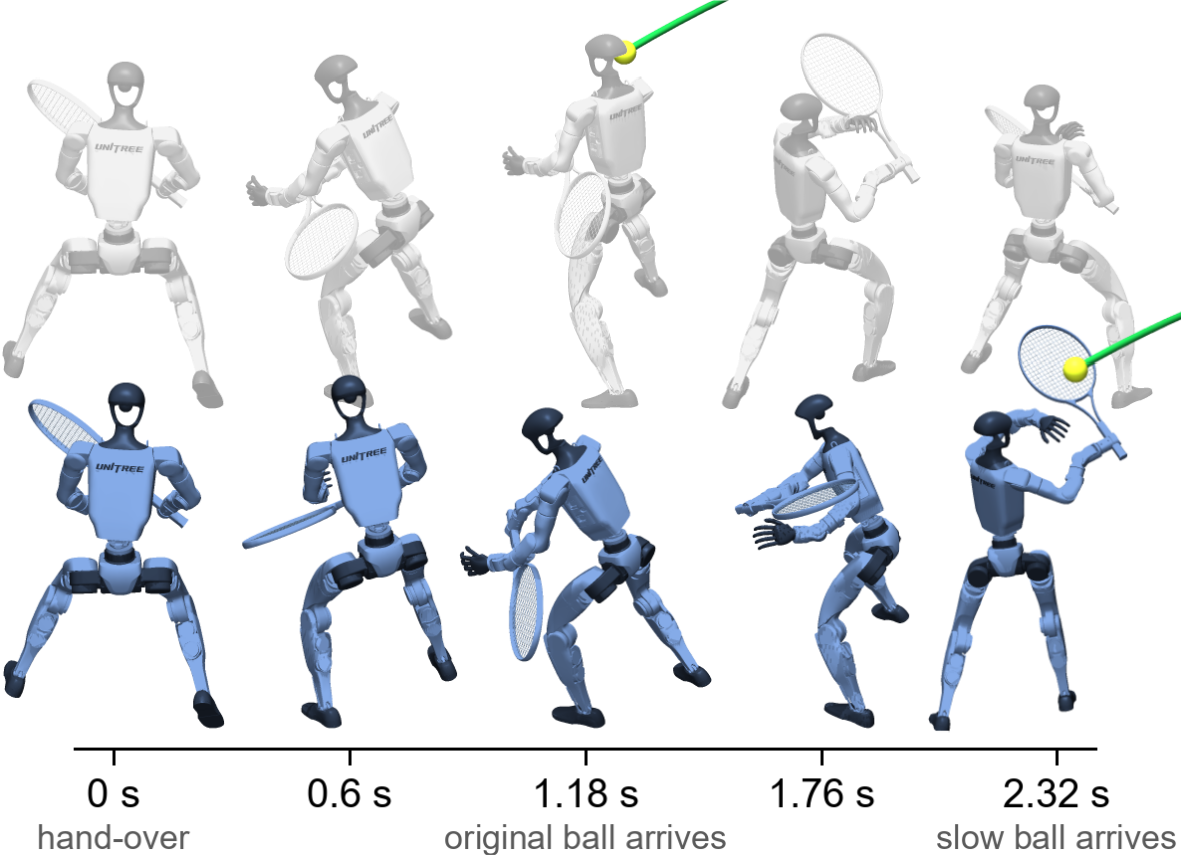}
        \priorballaxis{0.8\linewidth}{0.06266}{0.92803}
            {0.09610/0 s,0.29594/0.6 s,0.49577/1.18 s,0.69560/1.76 s,0.89458/2.32 s}
            {0.09610/prior takes control,0.49577/original ball arrives,0.89458/slow ball arrives}{24}
        \caption{Swing timing under original (top, white) and half-speed (bottom, blue) ball trajectories from the same initial body state. Time is measured from the start of prior control.}
        \label{fig:prior_ball_behavior_c}
    \end{subfigure}
    \caption{Qualitative evaluation of the distilled motion priors.
    The BaMP prior (a) changes stroke type when the ball trajectory is mirrored,
    (b) more closely preserves the tracker's forehand form than the body-only prior,
    and (c) delays its swing when the ball slows down.}
    \label{fig:prior_ball_behavior}
\end{figure}

\paragraph{Stroke Selection and Form.}
Before downstream RL, we evaluate whether the motions generated by each prior match the forehand or backhand labels of the reference strokes.
We first track each reference motion and save the body state $s_0$ at 1.0\,s before contact, then let both priors generate subsequent motions from the same $s_0$.
Across approximately 1,300 reference strokes, balanced classification accuracy against the reference forehand--backhand labels is 98.7\% for the tracker, 95.5\% for the BaMP prior, and 71.6\% for the body-only prior.  With ball conditioning, the prior more often selects the same stroke type as the reference motion.

To isolate the effect of ball input on stroke selection, we execute the BaMP prior from the same $s_0$ with either the original or a left--right mirrored trajectory.
Under mirrored ball trajectories, the prior's stroke choice differs from the reference label at a class-balanced rate of 61.9\%.
This proportion is 69.9\% when prior control starts 1.2\,s before contact, and falls to 43.0\% and 3.9\% when it starts 0.6\,s and 0.2\,s before contact, respectively.
These results show that ball input can influence stroke selection, with its influence varying with the start of prior control.
Figure~\ref{fig:prior_ball_behavior}\subref{fig:prior_ball_behavior_a} shows an example in which the BaMP prior takes control 1.2\,s before reference contact and selects different stroke types under the original and mirrored ball trajectories.

Using racket-holding wrist trajectories, peak wrist speed, and pelvis displacement from tracked reference motions, we define forehand, backhand, and intermediate regions in the feature space.
The intermediate region contains 72\% of body-only prior outputs, compared with 11\% for BaMP and 5\% for the tracker.
In \cref{fig:prior_ball_behavior}\subref{fig:prior_ball_behavior_b}, BaMP (blue) more closely follows the tracker's arm extension and torso rotation, whereas the body-only prior (purple) shows a smaller swing.

These prior tests and the final-policy results in \cref{tab:main} indicate that the BaMP prior's learned stroke-selection tendency persists after RL, consistent with Eq.~\eqref{eq:categorical_retention}.

\paragraph{Swing Timing.}
We replay each ball trajectory supplied to the BaMP prior at its original speed, $0.75\times$ speed, and $0.5\times$ speed to measure how swing timing changes with ball arrival time.
We define swing time as the time of peak racket speed.
All speed conditions start from the same body state generated by the tracker at 1.0\,s before contact.
We retain the 924 strokes that complete the observation window without falling under all speed conditions.
The two slower trajectories arrive 0.33\,s and 1.00\,s later, while the median swing delays are 0.24\,s and 0.72\,s, approximately 70\% of the corresponding ball delays.
Figure~\ref{fig:prior_ball_behavior}\subref{fig:prior_ball_behavior_c} shows an example in which the BaMP prior takes control approximately 1.2\,s before the original ball arrival and delays its swing when the ball trajectory is replayed at half speed.

To examine how swing timing changes after RL, we evaluate both priors and their respective trained policies on the same set of balls with different arrival times, and fit swing time as a function of ball arrival time.
We use 741 matched trials evaluating the first ball of each episode, which both final policies hit with the forehand racket face.
The fitted slope is approximately 0.5 for the BaMP prior; the body-only motion prior produces no swing on these balls.
After RL training, the slope is approximately 0.86 for both final policies.
RL thus increases the BaMP policy's adjustment to ball arrival time, bringing it close to that of the policy trained with the body-only prior, consistent with the analysis in Sec.~\ref{sec:retention} that task reward guides swing-timing adjustment.

\paragraph{Interception Position.}
We examine whether the robot adjusts its lateral position to meet balls arriving at different locations.
On the same 741 test cases, both priors show little positional adjustment, whereas both final policies move to follow the changing ball interception locations after RL.
These results, detailed in Appendix~\ref{sec:app-behavior}, suggest that this response is learned mainly during task training.

These results reveal distinct outcomes of task adaptation: stroke-selection preferences remain evident, timing responses become similar across the two policies, and interception-position responses emerge primarily during RL.
Together, they show that different aspects of motion need not be inherited from demonstrations to the same extent.

\section{Conclusion}
\label{sec:conclusion}

BaMP learns ball-dependent motion patterns from paired human motion and ball trajectories reconstructed from match videos and uses them to guide humanoid racket-sport control.
Because downstream RL can reshape these patterns, we develop a theoretical account of how the prior and task rewards jointly determine which patterns persist and which change.
To evaluate BaMP across sports and difficulty levels, we introduce a unified benchmark for four racket sports, covering task performance, stroke usage, and motion quality.
BaMP achieves the highest task score among the evaluated methods in all four sports, while complementary experiments support our account of how the prior guides choices left underdetermined by rewards.

{
    \small
    \bibliographystyle{ieeenat_fullname}
    \bibliography{main}
}

\clearpage
\onecolumn
\renewcommand{\topfraction}{0.8}
\renewcommand{\bottomfraction}{0.6}
\renewcommand{\textfraction}{0.15}
\renewcommand{\floatpagefraction}{0.75}
\begin{center}
  {\Large \textbf{\thetitle}\par}
  \vspace{0.5em}
  {\large Supplementary Material\par}
  \vspace{1.0em}
\end{center}

{\hypersetup{linktoc=page}\tableofcontents}

\vspace{1em}
\noindent
This supplementary material is organized as follows. Appendix~\ref{sec:app-data} summarizes our four-sport datasets and the pipeline for reconstructing, aligning, and validating 3D ball trajectories with robot reference motions. Appendix~\ref{sec:app-training} details the model architectures, training settings, and tennis task rewards across the three training stages. In Appendix~\ref{sec:app-retention}, we analyze what ball responses the prior can learn from demonstrations and when reinforcement learning retains them. Appendix~\ref{sec:app-evaluation} describes the simulation environments, test sets, evaluation protocols, and baseline setups. Appendix~\ref{sec:app-results} presents extended benchmark analyses, covering collapse behavior, prior latent-space structure, training convergence, qualitative comparisons, and multi-seed robustness. Finally, Appendix~\ref{sec:app-behavior} provides the measurement protocols and supplementary results for the tennis behavioral experiments.

\clearpage
\appendix
\addtocontents{toc}{\protect\setcounter{tocdepth}{2}}
\counterwithin{figure}{section}
\counterwithin{table}{section}
\counterwithin{equation}{section}
\renewcommand{\thefigure}{\thesection\arabic{figure}}
\renewcommand{\thetable}{\thesection\arabic{table}}
\renewcommand{\theequation}{\thesection.\arabic{equation}}
\renewcommand{\theHfigure}{app.\thesection.\arabic{figure}}
\renewcommand{\theHtable}{app.\thesection.\arabic{table}}
\renewcommand{\theHequation}{app.\thesection.\arabic{equation}}
\section{Data Construction}
\label{sec:app-data}

This appendix summarizes our four-sport training data and details how we construct paired robot motion and 3D ball trajectory examples, using tennis as a running example. \Cref{sec:app-data-overview} provides the dataset summary and overall processing pipeline. \Cref{sec:app-tennis-motion} describes motion extraction and retargeting to the Unitree G1, and \cref{sec:app-ball-reconstruction} covers 3D ball trajectory reconstruction from broadcast video. \Cref{sec:app-ball-alignment} details temporal--spatial alignment and physical quality control, and \cref{sec:app-synthetic-rallies} validates bounce localization accuracy on synthetic rallies.

\subsection{Dataset Overview and Processing Pipeline}
\label{sec:app-data-overview}

Our training data cover tennis, table tennis, badminton, and pickleball. \Cref{tab:app-data-sources} lists the sources, the number and duration of robot reference motion clips, and the number of strokes paired with ball trajectories. A continuous motion clip can contain several strokes, so we count clips and paired strokes separately. For training, we use only the incoming trajectory from the opponent's stroke to the player's return.

\begin{table}[!htb]
  \centering
  \caption{Robot reference motions and strokes paired with ball trajectories.}
  \label{tab:app-data-sources}
  \begin{tabularx}{\textwidth}{@{}l >{\raggedright\arraybackslash}X c c c@{}}
    \toprule
    Sport & Sources & Motion clips & Duration (min) & Paired strokes \\
    \midrule
    Tennis & F3Set~\cite{F3Set}, E2E-Spot-Tennis~\cite{E2E-Spot}, TenniSet~\cite{TenniSet} & 4,025 & 172.5 & 2,521 \\
    \addlinespace
    Table tennis & T3Set~\cite{T3Set}, LATTE-MV~\cite{LATTE-MV}, OpenTTGames~\cite{OpenTTGames} with Extended OpenTT Games annotations~\cite{ExtendedOpenTTGames}, TTHQ~\cite{TTHQ} & 3,334 & 187.7 & 933 \\
    \addlinespace
    Badminton & FineBadminton-20K~\cite{FineBadminton-20K} & 796 & 103.2 & 884 \\
    \addlinespace
    Pickleball & Pickleball-Shot-Classifier~\cite{Pickleball-Shot-Classifier}, Ed Ju training videos~\cite{EdJuPickleball}, self-collected YouTube videos & 122 & 14.1 & 54 \\
    \bottomrule
  \end{tabularx}
\end{table}

\begin{figure}[!htb]
  \centering
  \includegraphics[width=\textwidth]{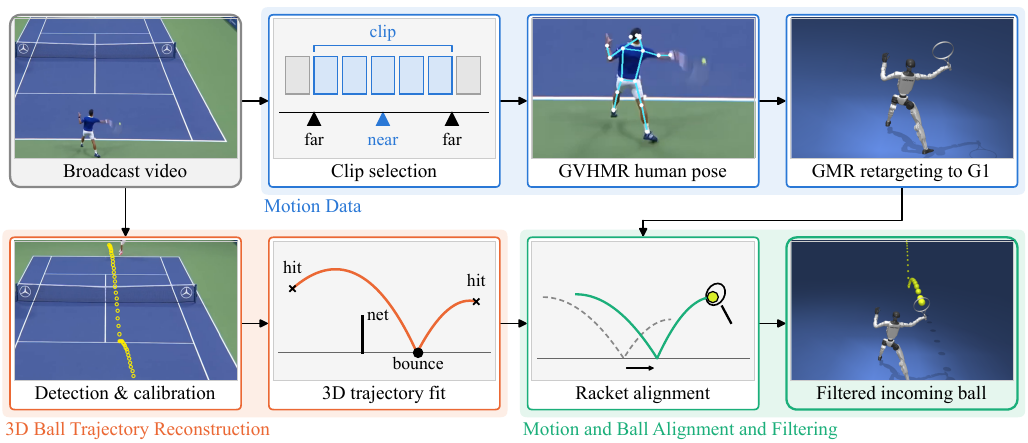}
  \caption{From a tennis broadcast to a paired training example. We retarget the player's motion to the G1 (blue) and fit a 3D trajectory to 2D ball detections using a calibrated camera (orange). Using the G1 racket center, we select the contact depth and align the trajectory. After the physical checks, we retain the trajectory segment up to the return for training (green).}
  \label{fig:app-data-pipeline}
\end{figure}

Using tennis as an example, \cref{fig:app-data-pipeline} illustrates our end-to-end processing pipeline from broadcast footage to a paired training example. Given a broadcast clip and annotated stroke times, we estimate the player's motion and retarget it to the Unitree G1, while reconstructing the 3D ball trajectory from 2D detections using a calibrated camera. We then resolve contact depth and align the trajectory to the G1 racket center, apply physical consistency checks, and output the aligned incoming trajectory paired with the robot reference motion up to the return.

\subsection{Tennis Motion Data}
\label{sec:app-tennis-motion}

\paragraph{Clip selection.}
We use annotated stroke times to extract a complete return, from the opponent's stroke through the near-side player's return to the opponent's next stroke. This window captures preparation, the swing, and movement after contact. We select near-side players because they appear larger in the image and are less often occluded. We select right-handed players so that forehands and backhands correspond to the same racket side as on the robot. We retain clips with a nearly stationary camera for the fixed-camera calibration used in ball reconstruction.

\paragraph{Pose estimation and retargeting.}
We estimate human motion with GVHMR~\cite{GVHMR} and retarget it to the Unitree G1 with GMR~\cite{GMR}. We scale the human root translation by the ratio of robot height to player height. We correct vertical offsets that make the player appear to float above the court while preserving jumps. Using each video's native frame rate, we resample the resulting motion at 50\,Hz.

\paragraph{Motion statistics.}
\Cref{tab:app-data-sources} summarizes the clip count and total duration for tennis. Because each tennis clip spans a single return window, the 4,025 clips correspond to 4,025 candidate strokes from 39 professional matches involving at least 40 players (2,007 forehands and 2,018 backhands, nearly a 1:1 split).

\subsection{3D Ball Trajectory Reconstruction}
\label{sec:app-ball-reconstruction}

We reconstruct the ball's 3D trajectory from the same broadcast footage by fitting a flight model to the detected 2D ball positions. The model accounts for gravity, aerodynamic drag, and the Magnus force.

\paragraph{Detection and calibration.}
We use TrackNetV3~\cite{TrackNetV3} to detect the ball in each frame. We initialize the camera calibration with manually annotated court corners and use the court lines and known court dimensions to relate image coordinates to metric court coordinates.

\begin{figure}[!htb]
  \centering
  \includegraphics[width=0.78\textwidth,trim=151bp 84bp 240bp 107bp,clip]{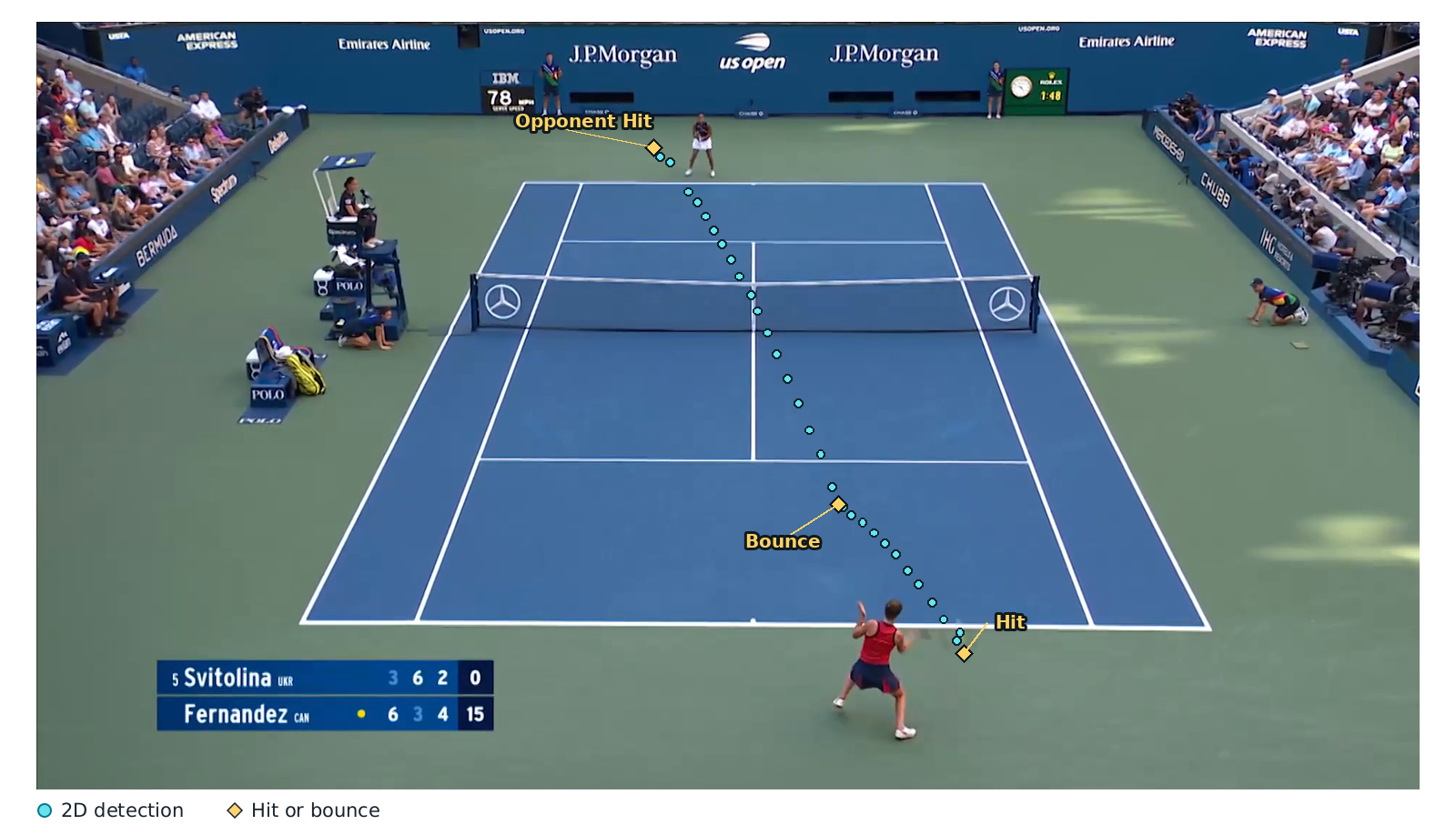}
  \par\smallskip
  {\small
    \setlength{\unitlength}{1pt}%
    \setlength{\fboxsep}{0pt}%
    \setlength{\fboxrule}{0.5pt}%
    \begin{picture}(8,6)(0,-1)
      \put(4,2){\textcolor[HTML]{15505A}{\circle*{6}}}
      \put(4,2){\textcolor[HTML]{67E3EE}{\circle*{4.5}}}
    \end{picture}\,2D detection\qquad
    \raisebox{0.5pt}{\rotatebox[origin=c]{45}{%
      \fcolorbox[HTML]{745419}{FFD364}{\rule{0pt}{4pt}\hspace{4pt}}}}\,Hit or bounce\par
  }
  \caption{Ball detection and event segmentation. Cyan circles mark 2D ball detections. Yellow diamonds mark the opponent's stroke, the bounce, and the player's return.}
  \label{fig:app-detection}
\end{figure}

\paragraph{Event segmentation.}
Strokes and bounces cause abrupt changes in ball velocity. We locate these events using annotated stroke times and changes in direction along the 2D track. Consecutive strokes delimit each trajectory interval. \Cref{fig:app-detection} shows an interval from the opponent's stroke to the player's return, with a bounce in between. Our model joins two flight segments at a single bounce, so we retain only intervals with exactly one bounce. The paired data therefore primarily cover groundstrokes.

\paragraph{Flight model.}
During free flight, ball position $\mathbf{p}$ and velocity $\mathbf{v}$ obey
\begin{equation}
  \begin{aligned}
    \dot{\mathbf{p}} &= \mathbf{v},\\
    \dot{\mathbf{v}} &= \mathbf{g} - k_D \lVert\mathbf{v}\rVert\mathbf{v}
                         + k_M(\boldsymbol{\omega}\times\mathbf{v}).
  \end{aligned}
  \label{eq:app-flight}
\end{equation}
Gravity $\mathbf{g}$ acts downward with magnitude $9.81\,\mathrm{m/s^2}$. The quadratic drag term uses $k_D=0.0202\,\mathrm{m^{-1}}$, corresponding to a drag coefficient of $C_D=0.55$. The Magnus term uses $k_M=7.6\times10^{-4}$. Ball angular velocity $\boldsymbol{\omega}$ is constant within each flight segment.

\begin{figure}[!htb]
  \centering
  \includegraphics[width=\textwidth]{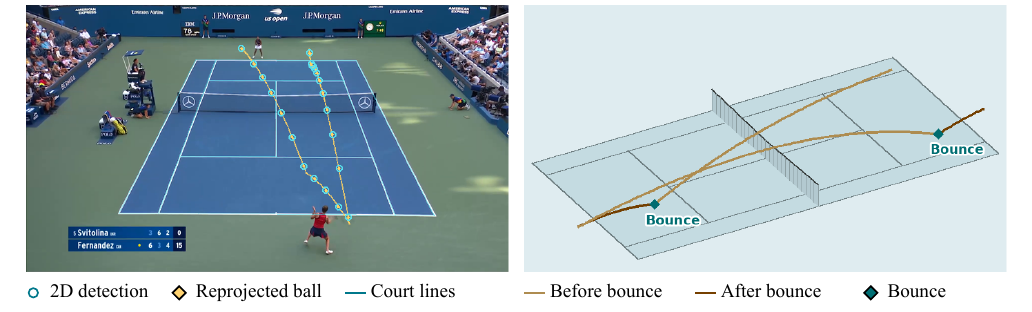}
  \caption{Fitting the 3D ball trajectory. The broadcast view compares the reprojected fit with 2D detections (left). The court view shows the two flight segments meeting at the bounce (right).}
  \label{fig:app-reconstruction}
\end{figure}

\paragraph{Trajectory fitting.}
We integrate \cref{eq:app-flight} numerically to obtain a 3D trajectory parameterized by the bounce position and time, and by the velocities and spins immediately before and after the bounce. We fit these parameters and the stroke times by minimizing the reprojection error against the 2D detections, subject to constraints on ball height and positional continuity between adjacent intervals at each stroke. The two segments share a position at the bounce, where velocity and spin can change. \Cref{fig:app-reconstruction} shows the fit in the image and on the 3D court. We fit trajectories for 3,593 of 4,025 strokes. Most exclusions arose from intervals without exactly one bounce, such as volleys, or from too few 2D detections.

\subsection{Motion and Ball Alignment and Filtering}
\label{sec:app-ball-alignment}

\paragraph{Ball--racket contact.}
Pairing the ball trajectory with the retargeted motion requires a common contact point. A monocular view leaves contact depth ambiguous along the camera ray. GVHMR estimates body pose, while retargeting sets the grip and wrist orientation. These choices and the difference in body proportions between the player and the G1 can displace the robot's racket center from the player's. We preserve the court scale and solve for a trajectory that reaches the G1 racket center at contact under the same flight model.

\paragraph{Temporal and spatial registration.}
We first synchronize the motion and ball tracks using their shared video timeline. We use foot contacts with the ground to locate and scale the human motion on the court, then register it to the robot's root trajectory. This establishes the mapping between court and robot coordinates.

\begin{figure}[!htb]
  \centering
  \includegraphics[width=0.58\textwidth]{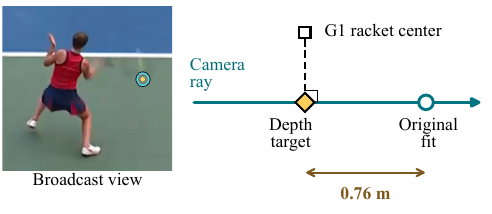}
  \caption{Choosing the contact depth. The original fit and the depth target project to the same pixel in the broadcast frame (left). Projecting the G1 racket center onto the camera ray gives the depth target (diamond), 0.76\,m from the original fit (circle).}
  \label{fig:app-contact-depth}
\end{figure}

\paragraph{Alignment to the racket center.}
Using the court--robot registration above, we map the G1 racket center at contact back into the camera frame. The observed ball position at contact defines a camera ray on which all points project to the same pixel. As shown in \cref{fig:app-contact-depth}, we choose the point on this ray closest to the G1 racket center as the target contact depth and refit the trajectory under the 2D reprojection objective.

\begin{figure}[!htb]
  \centering
  {\small
    \begin{tabular*}{0.76\textwidth}{@{}c@{\extracolsep{\fill}}c@{}}
      \textbf{Before alignment} & \textbf{After alignment} \\
      \includegraphics[viewport=15 119 180 228,clip,width=0.37\textwidth]{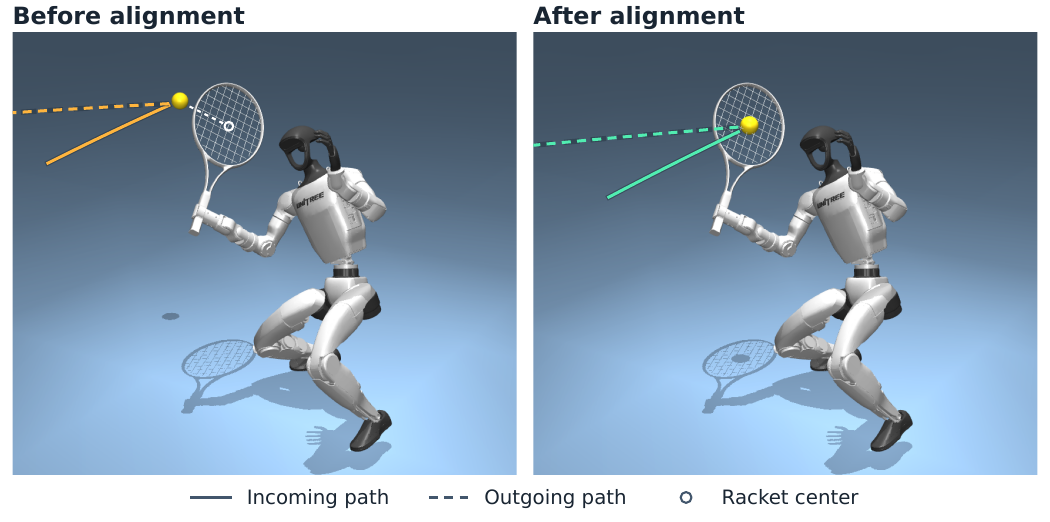} &
      \includegraphics[viewport=265.08 119 430.08 228,clip,width=0.37\textwidth]{suppl/fig/04-alignment.pdf}
    \end{tabular*}\par\smallskip
    \setlength{\unitlength}{1pt}%
    \begin{picture}(13,5)\put(0,2.5){\line(1,0){13}}\end{picture}\,Incoming path\quad
    \begin{picture}(13,5)\multiput(0,2.5)(5,0){3}{\line(1,0){3}}\end{picture}\,Outgoing path\quad
    \begin{picture}(6,6)\put(3,3){\circle{4}}\end{picture}\,Racket center\par
  }
  \caption{The same stroke at contact before and after alignment. After depth fitting, the ball is still 42\,cm from the racket center (open circle, left). After adjusting the bounce velocities, the incoming (solid) and outgoing (dashed) trajectories meet at the racket center (right).}
  \label{fig:app-racket-alignment}
\end{figure}

Because the refit trajectory remains constrained by 2D pixel reprojection, a residual offset from the racket center can persist (42\,cm in \cref{fig:app-racket-alignment}). Next, we map the refit pre- and post-stroke intervals from court coordinates into the robot frame using the vertical-axis rotation and horizontal translation established above, preserving metric scale, gravity, and bounce height. To close the residual contact gap, we fix each bounce position, bounce time, and spin, adjust only the velocities at the bounces, and re-integrate \cref{eq:app-flight} for the two segments adjacent to contact, from the incoming bounce to the racket and from the racket to the outgoing bounce. \Cref{fig:app-racket-alignment} shows how both segments meet at the racket center at the stroke time after this adjustment.

\begin{figure}[!htb]
  \centering
  \includegraphics[width=0.56\textwidth]{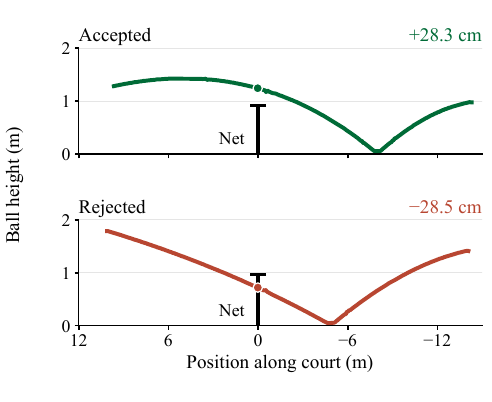}
  \caption{Filtering by net clearance. The dot marks the ball at the net. In the accepted example (top), the bottom of the ball clears the net by 28.3\,cm. In the rejected example (bottom), it passes 28.5\,cm below the top of the net.}
  \label{fig:app-net-clearance}
\end{figure}

\begin{figure}[!htb]
  \centering
  \includegraphics[width=\textwidth]{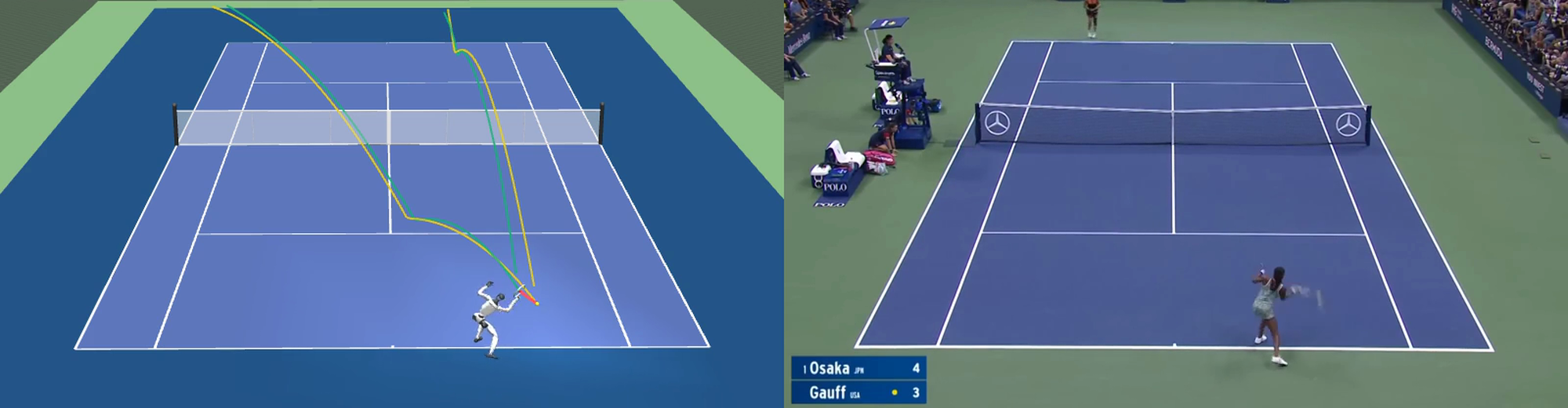}
  \caption{A paired forehand return. At contact, the G1 reference pose is shown with the trajectory reconstructed from video (yellow) and the trajectory aligned to the G1 racket center (green). The broadcast frame on the right shows the same instant.}
  \label{fig:app-paired-return}
\end{figure}

\paragraph{Quality control.}
Alongside reprojection error, we check physical quantities outside the fitting objective. These include the ratio of post-bounce to pre-bounce speed, whether the bounce lies in bounds, net clearance, incoming and outgoing speeds, contact height, and the gap between segments at contact. After alignment, we check whether acceleration agrees with the flight model and whether the ball passes below ground. We reject trajectories with clear physical errors, including a large speed increase at a bounce. \Cref{fig:app-net-clearance} illustrates a second failure case in which the ball crosses well below the top of the net. We also discard strokes that require excessive ball displacement or an excessive change in bounce velocity during alignment.

After alignment and physical quality control, 2,521 of the 3,593 fitted trajectories remain paired with robot strokes, yielding the paired tennis count in \cref{tab:app-data-sources}. For each retained tennis stroke, we mark the frames from the opponent's stroke to the player's return as available for conditioning. These frames account for 31.8\% of all tennis motion frames. Over this interval, the trajectory follows the flight model and reaches the G1 racket center at contact, while the outgoing trajectory is left as an outcome of the swing. \Cref{fig:app-paired-return} shows a resulting paired forehand return from match footage, aligning the reconstructed 3D ball trajectory to the G1 racket center at contact.

\subsection{Bounce Localization Accuracy}
\label{sec:app-synthetic-rallies}

\paragraph{Validation with synthetic rallies.}
During prior training, we pair the aligned ball positions and velocities with the concurrent G1 reference motion so the prior can learn when to swing and how to adjust the motion. Since broadcast footage lacks 3D ball ground truth, we evaluate bounce-location error on synthetic rallies.

\paragraph{Ground truth and reconstruction.}
We generate 560 synthetic tennis rallies, each with multiple strokes and bounces. We record 3D ball positions, velocities, stroke locations, and bounce locations as ground truth. Using camera calibrations from match footage, we project each trajectory into the image frame by frame and add random noise to the projected positions to simulate 2D detection errors. We then recover the 3D trajectories with the fitting procedure in \cref{sec:app-ball-reconstruction}.

\paragraph{Bounce-location accuracy.}
We simulate the rallies under two dynamics models. The first uses \cref{eq:app-flight}, matching the reconstruction model. The second uses ball dynamics from the mjlab simulator~\cite{mjlab} to test reconstruction under model mismatch. At a bounce, the ball lies on the court plane, a geometric constraint that helps localize the bounce from a single view. We measure the horizontal distance between the reconstructed and simulated bounce locations. Across the two settings, median error ranges from 2 to 9\,cm, and approximately 90\% of reconstructed bounces lie within 15\,cm of ground truth.

\FloatBarrier
\section{Training Details}
\label{sec:app-training}

Across tennis, table tennis, badminton, and pickleball, we follow the three-stage training procedure described in Sec.~\ref{sec:method} of the main paper. In \cref{sec:app-training-setup}, we give the model architectures and training settings for each stage. In \cref{sec:app-rl-rewards}, we describe how the task reward evaluates contact quality and return outcomes in tennis.

\subsection{Model Architectures and Training Settings}
\label{sec:app-training-setup}

\paragraph{Motion tracker.}
We train the motion tracker with the motion imitation task in mjlab~\cite{mjlab}. We exclude the three racket-wrist joints from the tracker's action space and drive them with random joint targets during training. The tracker thus learns to follow the reference motion for the remaining joints under wrist perturbations.

\paragraph{Online distillation.}
We train the motion prior using the online distillation procedure of PULSE~\cite{PULSE}. All Stage~2 modules use ELU-activated MLPs with hidden layer widths of 512 and 256 and a 32-dimensional latent space. Following Eq.~\eqref{eq:ball_prior} of the main paper, the BaMP prior receives the body state and the seven-dimensional ball condition $c_t=[m\,p_b,\,m\,v_b,\,m]$ (3D ball position and velocity in the robot's root frame, with $m\in\{0,1\}$ indicating a valid incoming ball), combining a body branch with a parallel, zero-initialized ball branch that predicts gated additive corrections. The prior in BaMP w/o ball uses the body branch alone.

\paragraph{High-level policy learning.}
We train the high-level policy with PPO~\cite{PPO} using $(512, 256, 128)$ MLPs for both the actor and critic. The actor observes the robot's proprioceptive state, the ball state, and the return target, and outputs a 32-dimensional latent residual along with PD targets for the three racket-wrist joints, while the critic also receives global state information.

\paragraph{Simulation and training scale.}
Across all four sports, the policy runs at 50\,Hz with a physics time step of 0.005\,s. We use four NVIDIA RTX 4090 GPUs for each training stage, with 8,192 parallel environments per GPU.

\subsection{Reward Design}
\label{sec:app-rl-rewards}

\Cref{tab:app-tennis-rewards} lists the rewards used to train the high-level tennis policy in Stage~3. The task reward evaluates contact quality and the outcome of the return, leaving the swing motion and the choice of forehand or backhand to the policy. The motion and posture terms encourage smooth control, compliance with joint limits, balance, and recovery to the ready position. They also penalize self-collisions and encourage the robot to face the net. We use the same rewards for BaMP and BaMP w/o ball.

\begin{table}[!htb]
  \centering
  \caption{Reward terms for Stage~3 of tennis training.}
  \label{tab:app-tennis-rewards}
  \setlength{\tabcolsep}{10pt}
  \begin{tabular}{@{}ll@{}}
    \toprule
    Category & Reward terms \\
    \midrule
    Return outcome & Ball contact, net crossing, and successful returns \\
    Contact quality & Racket-face alignment, swing speed, and return trajectory \\
    Ball approach & Racket approach to the ball \\
    Orientation and recovery & Facing the net and returning to the ready position \\
    Motion constraints and smoothness & Action smoothness, joint limits, and self-collision \\
    Stability and boundaries & Postural stability and boundary penalties \\
    \bottomrule
  \end{tabular}
\end{table}

\FloatBarrier
\section{Analysis of Prior Learning and RL Retention}
\label{sec:app-retention}

This appendix analyzes which ball responses a motion prior can learn from human demonstrations and when task training retains them. \Cref{sec:app-prior-comparison} introduces the comparison setup before and after reinforcement learning (RL), and \cref{sec:app-prior-distillation} analyzes what the prior learns under distillation. \Cref{sec:app-squashed-entropy} derives the implicit prior regularization induced by squashed-entropy RL. Building on this result, \cref{sec:app-continuous-retention} and \cref{sec:app-categorical-retention} characterize the retention conditions for continuous behaviors and categorical stroke choices, respectively.

\subsection{Comparing the Priors Before and After RL}
\label{sec:app-prior-comparison}

We compare the ball-conditioned prior $p_c$ in BaMP and the body-only prior $p_0$ in BaMP w/o ball. Both controllers start from the same body state $s$ and face the same ball $c$. We measure a behavior $f$ from each resulting stroke. After Stage~2, we execute each prior by decoding its latent mean and the current body state into joint targets at every step. In Stage~3, we freeze each prior and its decoder and train the corresponding high-level policies $\hat\pi_c$ and $\hat\pi_0$ with the same rewards and training settings.

At evaluation, each trained policy observes the body state, ball state, and return target in $o_t$. We execute the raw residual mean $\mu_\pi(o_t)$, which gives the decoder input
\[
    z_t=\mu_p+\lambda\,\sigma_p\odot\tanh\!\bigl(\mu_\pi(o_t)\bigr).
\]
Here $\mu_p$ and $\sigma_p$ are the current prior mean and standard deviation, $\lambda=2$, and $\odot$ denotes elementwise multiplication. A zero residual recovers the prior-mean action.

\subsection{Prior Distillation}
\label{sec:app-prior-distillation}

\paragraph{Optimal conditional mean.}
At each state visited by the student, the motion tracker provides a joint target $a_t^\ast$. The decoder predicts this target from the body state $s_t$ and a latent sample $z_t$ from the encoder posterior $q$. The distillation loss is
\[
    \mathcal L_{\mathrm{distill}}=
    \mathbb E\!\left[\|D(z_t,s_t)-a_t^\ast\|^2
    +\beta\,\mathrm{KL}(q\Vert p)\right],
\]
where the expectation is over training examples and posterior samples, and $\beta>0$. With the encoder fixed, the prior parameters enter through the KL term. For diagonal Gaussian distributions with means $\mu_q,\mu_p$ and standard deviations $\sigma_q,\sigma_p$, this term is
\begin{equation}
\mathrm{KL}(q\Vert p)=\sum_i\left[
 \log\frac{\sigma_{p,i}}{\sigma_{q,i}}
 +\frac{\sigma_{q,i}^2+(\mu_{q,i}-\mu_{p,i})^2}{2\sigma_{p,i}^2}
 -\frac12\right].
\label{eq:app-distill-kl}
\end{equation}
For a given prior input, the coefficient of the squared mean error is positive and fixed across examples. Minimizing the conditional expected loss therefore gives
\begin{equation}
\begin{aligned}
 \mu_{p,c}^\star(s_t,c_t)&=\mathbb E[\mu_q\mid s_t,c_t],\\
 \mu_{p,0}^\star(s_t)&=\mathbb E[\mu_q\mid s_t].
\end{aligned}
\label{eq:app-cond-mean}
\end{equation}

\paragraph{Ball state and the distillation target.}
The encoder computes $\mu_q$ from $s_t$ and the next reference body state $\tilde s_{t+1}$. Averaging over possible next reference states $\tilde s$ gives
\begin{equation}
 \mathbb E[\mu_q\mid s_t,c_t]
 =\int\mu_q(s_t,\tilde s)\,P(\tilde s\mid s_t,c_t)\,d\tilde s.
\label{eq:app-next-state}
\end{equation}
Thus, the ball can change the optimal prior mean to the extent that it predicts differences in the next reference motion for the same current pose. We expect these differences to be most pronounced when the player commits to a forehand or backhand or initiates the swing. Moving toward an interception position can instead require small adjustments that accumulate over many steps.

\paragraph{Response to the ball over a stroke.}
Each decoded action changes the body state seen by the prior at the next step. We therefore measure ball responses from the resulting stroke trajectory. Let $f_{p,c}(s,c)$ and $f_{p,0}(s,c)$ denote the behaviors of the two prior-mean controllers and let $f_H$ be the corresponding human measurement. Define the human response as $\Delta_H(s,c)=\mathbb E[f_H\mid s,c]-\mathbb E[f_H\mid s]$. For $\Delta_H\ne0$, the signed response ratio is
\begin{equation}
 R(s,c)=\frac{f_{p,c}(s,c)-f_{p,0}(s,c)}{\Delta_H(s,c)}.
\label{eq:app-response-ratio}
\end{equation}
A negative value indicates a response opposite to the human reference. A value above one indicates a larger response in the same direction.

\paragraph{Estimating the response ratio.}
We change the ball from $c$ to $c'$ while holding the initial body state fixed. If $R$ is approximately constant over this change and the intervention leaves the body-only response unchanged, subtracting \cref{eq:app-response-ratio} in the two conditions gives
\begin{equation}
  f_{p,c}(s,c')-f_{p,c}(s,c)
  \approx R\bigl(\mathbb E[f_H\mid s,c']-\mathbb E[f_H\mid s,c]\bigr).
  \label{eq:app-intervention}
\end{equation}
The human reference is now the expected change between the two ball conditions at the same body state. In \cref{sec:app-swing-timing}, we estimate $\hat R$ from a takeover intervention for swing timing.

\subsection{Squashed-Entropy Regularization}
\label{sec:app-squashed-entropy}

The high-level policy adjusts body motion through a 32-dimensional latent residual and directly controls the three racket-wrist joints. During training, it samples a raw residual $u_t$ (denoted $\Delta z_{\mathrm{raw},t}$ in Eq.~\eqref{eq:latent_action} of the main paper) and sends the following latent action to the decoder:
\[
\begin{aligned}
 u_t&=\mu_\pi(o_t)+\sigma_\pi\odot\varepsilon_t,\quad
       \varepsilon_t\sim\mathcal N(0,I),\\
 z_t&=\mu_p+\lambda\,\sigma_p\odot\tanh(u_t).
\end{aligned}
\]
We derive how the entropy of $\tanh(u_t)$ affects the residual mean. The action value $Q(o,z)$ includes the expected discounted task return under the policy's wrist control.

\paragraph{PPO stationarity.}
Let $\varrho$ be the new-to-old action density ratio in PPO~\cite{PPO}, $\epsilon$ the clipping range, and $\hat A=(A-\bar A)/\mathrm{sd}(A)$ the advantage normalized within a batch. With entropy coefficient $\alpha_0$, the actor objective is
\begin{equation}
  L = \mathbb E\bigl[\min\{\varrho\hat A,\,
      \mathrm{clip}(\varrho,1-\epsilon,1+\epsilon)\hat A\}\bigr]
      + \alpha_0\mathbb E[\mathcal H(\tanh u)].
  \label{eq:app-ppo}
\end{equation}
At the start of an update, $\varrho=1$ and clipping is locally inactive. Write the advantage as $Q-V$ and hold the batch normalization scale fixed. The expected score is zero, so action-independent baselines drop out. If the policy mean can vary independently at each observation, stationarity at convergence then requires
\begin{equation}
\begin{aligned}
 \nabla_{\mu_\pi}\bigl\{\mathbb E_{\pi_\theta}[Q]
   +\alpha\mathcal H[\tanh u]\bigr\}&=0,\\
 \alpha&=\alpha_0\,\mathrm{sd}(A).
\end{aligned}
\label{eq:app-stationarity}
\end{equation}
The expectation is over latent actions at the given observation. The effective coefficient $\alpha$ can vary between policies with different advantage scales.

\paragraph{Effect on the residual mean.}
Fix the observation and exploration standard deviation. In one dimension, $u=\mu_\pi+\sigma_\pi\varepsilon$ with $\varepsilon\sim\mathcal N(0,1)$. The change of variables through $\tanh$ gives
\begin{equation}
\begin{aligned}
 \mathcal H[\tanh u]&=\tfrac12\log(2\pi e\sigma_\pi^2)
                      -2\mathbb E[\log\cosh u],\\
 \partial_{\mu_\pi}\mathcal H[\tanh u]&=-2\mathbb E[\tanh u].
\end{aligned}
\label{eq:app-entropy-exact}
\end{equation}
Since the noise is symmetric and $\tanh$ is odd and strictly increasing, $\mathbb E[\tanh u]$ has the sign of $\mu_\pi$. The entropy is maximal at zero and decreases with $|\mu_\pi|$ at any residual magnitude. Before the transformation, Gaussian entropy depends only on $\sigma_\pi$.

\paragraph{Local quadratic penalty.}
Let $C_i$ be the entropy at zero mean in dimension $i$. Symmetry eliminates the odd powers in the expansion around zero:
\begin{equation}
\begin{aligned}
 \mathcal H[\tanh u_i]&=C_i-\kappa_i\mu_{\pi,i}^2
                            +O(\mu_{\pi,i}^4),\\
 \kappa_i&=\mathbb E[\operatorname{sech}^2(\sigma_{\pi,i}\varepsilon)].
\end{aligned}
\label{eq:app-entropy-local}
\end{equation}
In units of the prior standard deviation, the deterministic offset is $\delta_i=(z_i-\mu_{p,i})/\sigma_{p,i}=\lambda\tanh(\mu_{\pi,i})$. Near zero, $\delta_i\approx\lambda\mu_{\pi,i}$. Summing across dimensions gives the mean-dependent part of the local entropy objective,
\begin{equation}
 -\frac{\alpha}{2}\sum_i\frac{\delta_i^2}{\tau_i^2},
 \qquad \tau_i^2=\frac{\lambda^2}{2\kappa_i}.
\label{eq:app-entropy-penalty}
\end{equation}
We use a common $\tau$ in the scalar behavior analysis when the exploration scales are equal or sufficiently similar. Otherwise, the penalty retains its diagonal form.

\paragraph{KL representation.}
For fixed prior inputs, define a Gaussian reference $\bar p_t$ with mean $\mu_p$ and diagonal variances $\tau_i^2\sigma_{p,i}^2$. Let an auxiliary Gaussian $\tilde\pi$ have fixed covariance and mean $\mu_p+\sigma_p\odot\delta$. Its KL divergence from the reference is
\begin{equation}
 \mathrm{KL}(\tilde\pi\Vert\bar p_t)
 =\frac12\sum_i\frac{\delta_i^2}{\tau_i^2}+C,
\label{eq:app-mean-kl}
\end{equation}
where $C$ is independent of $\delta$. The mean-dependent term reproduces \cref{eq:app-entropy-penalty} when multiplied by $-\alpha$. This motivates a surrogate objective over latent action distributions $\pi_o$ at a fixed observation,
\[
 \widetilde J_o(\pi_o)=
 \mathbb E_{z\sim\pi_o}[Q(o,z)]-\alpha\,\mathrm{KL}(\pi_o\Vert\bar p_t).
\]
The correspondence in \cref{eq:app-mean-kl} concerns the mean of a fixed-covariance Gaussian. In the PPO policy, changing the raw mean also changes the shape and variance of the transformed distribution.

\paragraph{Approximation error.}
\Cref{tab:app-entropy-error} compares the quadratic penalty and its gradient with their exact values for $\lambda=2$ and $\sigma_\pi=0.75$. The gradient determines the stationary point used below. Its relative error rises from 7.4\% at $|\delta_i|=0.5$ to 28.8\% at $|\delta_i|=1.0$.

\begin{table}[!htb]
    \centering
    \setlength{\tabcolsep}{8pt}
    \caption{Relative error of the quadratic approximation to the entropy penalty and its gradient at normalized latent offset $|\delta_i|$, for $\lambda=2$ and $\sigma_\pi=0.75$.}
    \label{tab:app-entropy-error}
    \begin{tabular}{@{}lrrrrr@{}}
        \toprule
        $|\delta_i|$ & 0.25 & 0.50 & 0.75 & 1.00 & 1.50 \\
        \midrule
        Penalty (\%) & 0.9 & 3.8 & 8.5 & 15.4 & 36.7 \\
        Gradient (\%) & 1.9 & 7.4 & 16.5 & 28.8 & 61.8 \\
        \bottomrule
    \end{tabular}
\end{table}

\subsection{Retention of Continuous Behaviors}
\label{sec:app-continuous-retention}

\paragraph{From latent residuals to a stroke.}
Let $f_p$ denote the behavior under zero residuals, and let $\delta_t$ be the vector of normalized offsets at step $t$. For a behavior measured at step $T$, a first-order expansion around the prior trajectory gives
\begin{equation}
 f\approx f_p+\sum_{t\le T}v_t^\top\delta_t,
\label{eq:app-stroke-linear}
\end{equation}
where $v_t$ includes the effect of the step-$t$ residual on subsequent dynamics. Consider a task in which the rewards that depend on $f$ arrive at or after $T$. Let $Q_T(f)$ be their expected discounted value at $T$ and $\gamma$ the per-step discount factor. For approximately constant $\alpha$ and $\tau$, the part of the step-$t$ mean objective that depends on the residual is
\begin{equation}
 \gamma^{T-t}Q_T(f)-\frac{\alpha}{2\tau^2}\|\delta_t\|^2.
\label{eq:app-step-penalty}
\end{equation}
Taking the stationary point for each residual and substituting into \cref{eq:app-stroke-linear} gives
\begin{equation}
\begin{gathered}
 \delta_t=\tfrac{\tau^2}{\alpha}\gamma^{T-t}Q_T'(f)v_t,\quad
 f-f_p=\tfrac{\sigma^2}{\alpha}Q_T'(f),\\
 \sigma^2=\tau^2\sum_{t\le T}\gamma^{T-t}\|v_t\|^2 .
\end{gathered}
\label{eq:app-stroke-stationary}
\end{equation}

\paragraph{Cost of changing a behavior.}
For a specified $f$, minimize $\frac{\alpha}{2\tau^2}\sum_{t\le T}\gamma^{-(T-t)}\|\delta_t\|^2$ subject to $\sum_t v_t^\top\delta_t=f-f_p$. A Lagrange multiplier $\eta$ gives $\delta_t=(\eta\tau^2/\alpha)\gamma^{T-t}v_t$ and $\eta=\alpha(f-f_p)/\sigma^2$. The minimum cost is therefore $\alpha(f-f_p)^2/(2\sigma^2)$, yielding the effective objective
\begin{equation}
 \Phi(f)=Q_T(f)-\frac{\alpha}{2\sigma^2}(f-f_p)^2.
\label{eq:app-stroke-objective}
\end{equation}
Here $\sigma^2$ combines the residual scale, the sensitivity of the behavior to each action, and discounting. For linear responses, independent Gaussian reference perturbations with normalized variance $\tau^2$, and no discounting, it also equals the variance induced in $f$.

\paragraph{Local competition with the task reward.}
Let $f_r$ be the locally reachable maximum of $Q_T$ nearest $f_p$. Around that maximum, write $Q_T(f)\approx Q_T(f_r)-\frac{k}{2}(f-f_r)^2$, where $k\ge0$ measures reward curvature. Setting the derivative of \cref{eq:app-stroke-objective} to zero gives
\begin{equation}
\begin{aligned}
 0&=-k(f-f_r)-\frac{\alpha}{\sigma^2}(f-f_p),\\
 f^\star&\approx wf_p+(1-w)f_r,\qquad
 w=\frac{\alpha}{\alpha+k\sigma^2}.
\end{aligned}
\label{eq:app-retention-weight}
\end{equation}
Within the range of the linear response and small-residual approximations, weak reward curvature relative to the prior penalty keeps $f^\star$ near $f_p$. A larger $k\sigma^2/\alpha$ moves it toward $f_r$.

\paragraph{Comparing two priors.}
Let $f_c^\star$ and $f_0^\star$ be the behaviors measured under deterministic execution of $\hat\pi_c$ and $\hat\pi_0$. If the policies have approximately the same $f_r$ and $w$ at a given initial body and ball state, subtracting their local optima and using \cref{eq:app-response-ratio} gives
\begin{equation}
 f_c^\star-f_0^\star\approx w(f_{p,c}-f_{p,0})=wR\Delta_H.
\label{eq:app-retained-diff}
\end{equation}
Even with the same reward, the two policies can have different action values, sensitivities, and advantage scales. For example, their wrist actions can produce different racket orientations and return outcomes for the same latent action. Retaining policy-specific weights and reward maxima gives
\begin{equation}
  f_c^\star-f_0^\star \approx
  w_c(f_{p,c}-f_{p,0})
  +(w_c-w_0)(f_{p,0}-f_{r,0})
  +(1-w_c)(f_{r,c}-f_{r,0}).
  \label{eq:app-unequal-priors}
\end{equation}
The last two terms quantify differences in the weights and reward maxima. For a single policy evaluated on two balls, a change $\Delta f_r$ in the reward maximum contributes $(1-w)\Delta f_r$ even at constant $w$. Its response to the ball can thus reflect both the prior and the task.

\paragraph{Conditions for retention.}
A human response can persist through both stages when the distilled prior captures a substantial response in the same direction and RL retains that difference. Under the shared-weight assumption in \cref{eq:app-retained-diff}, $R$ measures the first effect and $w$ the second. From \cref{eq:app-retention-weight},
\begin{equation}
 w\approx1\quad\Longleftrightarrow\quad k\sigma^2\ll\alpha .
\label{eq:app-retention-condition}
\end{equation}
If $w$ is also approximately constant over the tested balls, the slope of the between-policy behavior difference with respect to the ball condition is approximately $w$ times the corresponding slope for the two priors.

\subsection{Retention of Categorical Choices}
\label{sec:app-categorical-retention}

\paragraph{Optimal distribution under the surrogate.}
At a fixed observation, abbreviate $Q(o,z)$ as $Q(z)$ and $\bar p_t$ as $\bar p$. For $\alpha>0$ and finite $Z=\mathbb E_{\bar p}[\exp(Q/\alpha)]>0$, define $\pi^\star(z)=\bar p(z)\exp(Q(z)/\alpha)/Z$. Expanding the KL divergence gives
\begin{equation}
  \mathbb E_{\pi_o}[Q]-\alpha\,\mathrm{KL}(\pi_o\Vert\bar p)
  = \alpha\log Z-\alpha\,\mathrm{KL}(\pi_o\Vert\pi^\star).
  \label{eq:app-gibbs}
\end{equation}
Nonnegativity of the KL divergence gives the maximum $\alpha\log Z$ at $\pi_o=\pi^\star$. This Gibbs distribution solves the surrogate over all latent action distributions~\cite{Todorov2009,Levine2018}.

\paragraph{Forehand and backhand probabilities.}
Suppose the latent action at a decision step determines the stroke class $y$. Let $\Omega_y$ be the region of latent actions yielding that class. The regions partition the latent space. If the action value is constant within each region, integrating the optimal density gives
\begin{equation}
 \pi^\star(y)=\frac{1}{Z}\int_{\Omega_y}\bar p(z)e^{Q(z)/\alpha}\,dz
             =\frac{\bar p(y)e^{Q(y)/\alpha}}{Z}.
\label{eq:app-class-prob}
\end{equation}
Assume positive reference probabilities for forehand (FH) and backhand (BH). Write $\operatorname{logit}P=\log[P/(1-P)]$ and $\Delta Q=Q(\mathrm{FH})-Q(\mathrm{BH})$. Taking the log odds gives
\begin{equation}
 \operatorname{logit}\pi^\star(\mathrm{FH})
 =\operatorname{logit}\bar p(\mathrm{FH})+\frac{\Delta Q}{\alpha}.
\label{eq:app-fh-logit}
\end{equation}

\paragraph{When the choice preference persists.}
Let $\bar p_c$ and $\bar p_0$ denote the reference distributions for the two priors, and $\pi_c^\star$ and $\pi_0^\star$ their respective surrogate optima. Below, each symbol denotes the forehand probability of that distribution. Applying \cref{eq:app-fh-logit} to both policies gives
\begin{equation}
  \operatorname{logit}\pi_c^\star-\operatorname{logit}\pi_0^\star
  = \operatorname{logit}\bar p_c-\operatorname{logit}\bar p_0
    +\frac{\Delta Q_c}{\alpha_c}
    -\frac{\Delta Q_0}{\alpha_0^{\mathrm{eff}}}.
  \label{eq:app-class-diff}
\end{equation}
Here $\alpha_0^{\mathrm{eff}}$ is the effective entropy coefficient for the body-only policy. The reward assigns no label to the stroke, yet reachability, contact success, movement cost, and subsequent returns can give the two strokes different values. When the value difference scaled by the effective entropy coefficient is the same for both policies, the last two terms cancel:
\begin{equation}
  \operatorname{logit}\pi_c^\star-\operatorname{logit}\pi_0^\star
  = \operatorname{logit}\bar p_c-\operatorname{logit}\bar p_0 .
  \label{eq:app-class-retained}
\end{equation}
The reference difference is preserved in forehand log odds. If the common value shift drives both forehand probabilities close to zero or close to one, the difference in probabilities approaches zero even as the log-odds difference stays fixed.

\paragraph{Summary of retention regimes.}
Together, \cref{eq:app-response-ratio,eq:app-retention-weight,eq:app-class-retained} recover the four regimes in Table~\ref{tab:retention_regimes} of the main paper.
When distillation captures a ball-dependent categorical preference and task rewards leave the choice underdetermined without saturating the probabilities in \cref{eq:app-class-retained}, the prior preference persists after RL, as in forehand--backhand selection.
When task rewards impose strong curvature $k$ on a continuous behavior, \cref{eq:app-retention-weight} lowers the prior weight $w$ and moves both policies toward the task optimum $f_r$, whether the prior captures the response well (initializing swing timing before RL refines it) or poorly (leaving interception position to be learned during RL).
Behaviors constrained by neither distillation nor task rewards remain near the body-only prior $f_{p,0}$.

\FloatBarrier
\section{Experimental Setup and Evaluation Protocols}
\label{sec:app-evaluation}

This appendix details our experimental setup and evaluation protocols across all four racket-sport tasks. \Cref{sec:app-sim} describes the robot, court, and ball simulation environments, and \cref{sec:app-trajectories} covers ball trajectory generation and test-set construction. \Cref{sec:app-episodes} and \cref{sec:app-metrics} specify the multi-ball episode protocols and evaluation metrics, respectively, and \cref{sec:app-baselines} summarizes the baseline configurations.

\subsection{Robot, Court, and Ball Simulation}
\label{sec:app-sim}

\subsubsection{Robot}
\label{sec:app-robot}

\begin{figure}[!htb]
  \centering
  \includegraphics[width=0.78\textwidth]{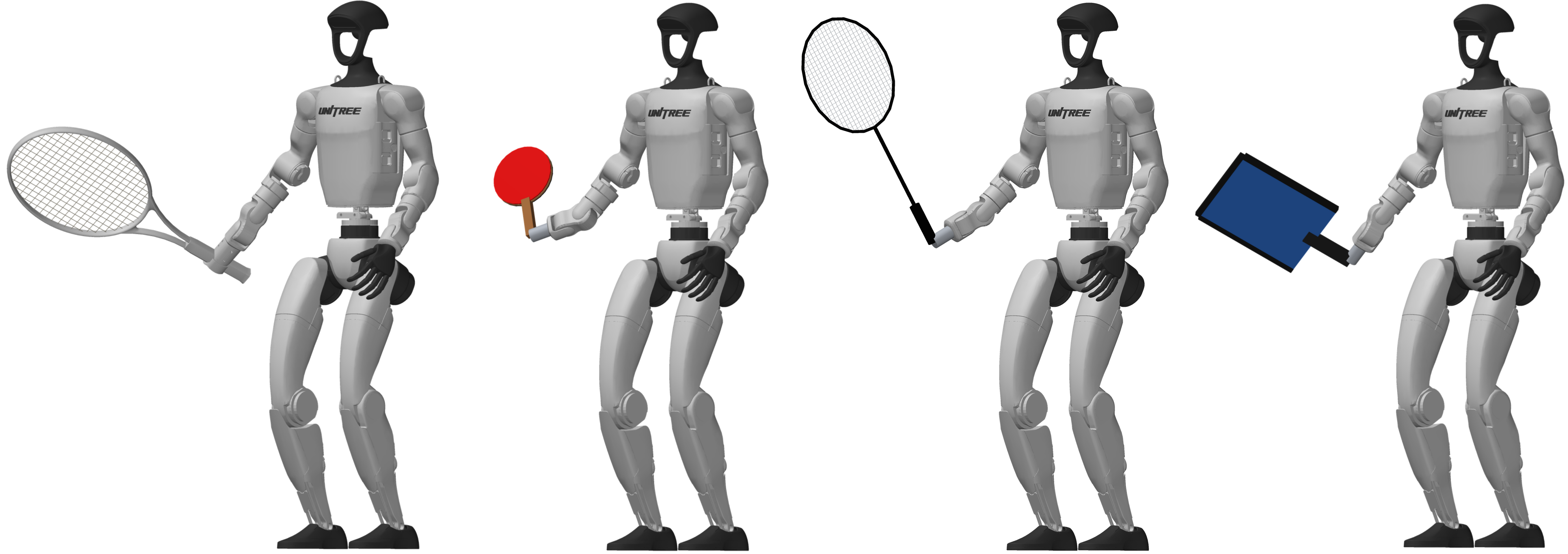}
  \caption{Simulated Unitree G1 holding the tennis racket, table tennis paddle, badminton racket, and pickleball paddle, from left to right.}
  \label{fig:app-g1-overview}
\end{figure}

All four tasks are simulated in mjlab~\cite{mjlab} using MuJoCo rigid-body dynamics with a right-handed Unitree G1 (G1), following the control frequency and time step in \cref{sec:app-training-setup}. The policy drives all 26 body joints and 3 racket-wrist joints via proportional-derivative (PD) position targets; \cref{fig:app-g1-overview} shows the racket or paddle used in each sport.

In all tasks (illustrated using tennis), joint actuators use Unitree G1 hardware parameters---reflected rotor inertia, PD stiffness and damping, and peak torque limits of 5--139\,N$\cdot$m---and the racket's mass and rotational inertia are rigidly coupled to the racket wrist. The simulation enables frictional foot--ground contact, full-body self-collision, and racket--ground and racket--body collisions (excluding the gripping hand and wrist), with contact sensors penalizing self- and racket--body impacts. During training, all joints obey 10\%-margin soft position limits and joint-velocity limits, while bounded latent residuals, action-rate penalties, racket-wrist angular velocity and acceleration damping, early fall termination, upright gating on contact rewards, and outgoing-ball overspeed penalties constrain motion safety and smoothness.

\subsubsection{Court}
\label{sec:app-court}

\begin{figure}[!htb]
  \centering
  \includegraphics[width=0.68\textwidth]{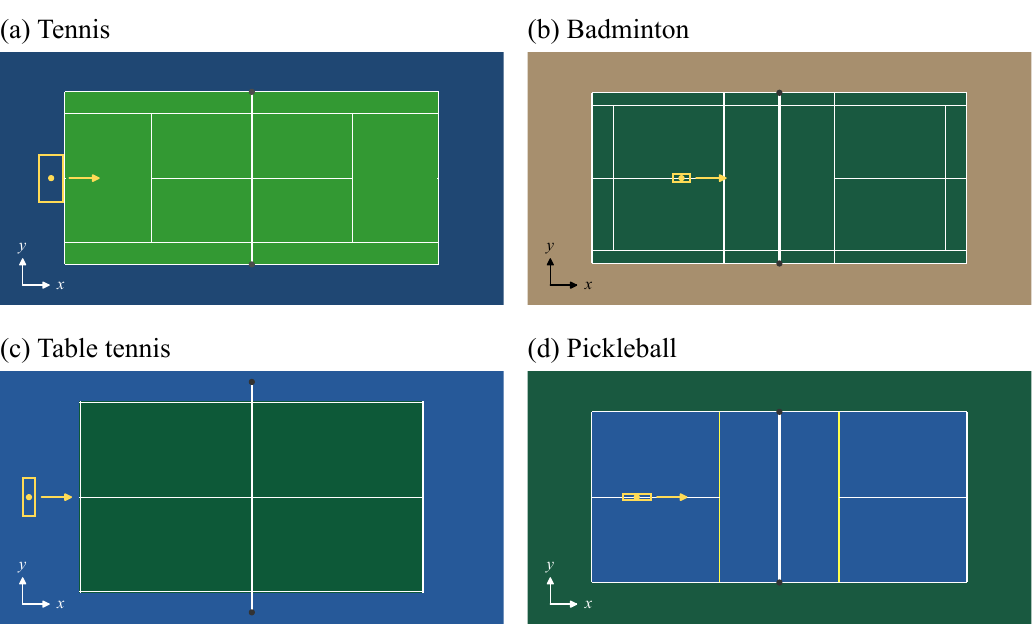}
  \caption{Simulated courts and initial robot positions for BaMP across the four tasks. Each yellow rectangle bounds the sampled initial positions, the dot marks its center, and the arrow indicates the starting heading. Panels are scaled independently.}
  \label{fig:tennis-start-region}
\end{figure}

\Cref{fig:tennis-start-region} shows the courts and start regions. We place the origin at the projection of the net center onto the ground plane, with $+x$ pointing toward the opponent, $+y$ to the robot's left when facing the net, and $+z$ upward. Each start region is centered on $y=0$ with the heading facing the net. In tennis (\cref{fig:tennis-start-region}a), the robot spawns 0.1--1.6\,m behind its baseline ($x \in [-13.5, -12.0]$\,m, $|y| \le 1.5$\,m). In badminton (\cref{fig:tennis-start-region}b), it spawns near mid-court, 3.2--3.8\,m from the net ($|y| \le 0.15$\,m), and strikes the shuttlecock before it touches the ground. In table tennis (\cref{fig:tennis-start-region}c), it spawns on the floor 0.35--0.45\,m behind the table end ($|y| \le 0.15$\,m), with nominal interception defined on the hitting plane aligned with the near table edge after a near-table bounce. In pickleball (\cref{fig:tennis-start-region}d), it spawns 1.1--2.1\,m inside its baseline ($x \in [-5.6, -4.6]$\,m, $|y| \le 0.10$\,m) and returns the ball after the bounce.

\subsubsection{Ball Simulation}
\label{sec:app-ball-sim}

Each task models gravity, aerodynamic drag (with frontal area $A = \pi R^2$ determined by the spherical radius or shuttlecock skirt radius in \cref{tab:app-ball-params}), and surface bounce dynamics; in tennis, ball spin, drag coefficient, and ground-contact parameters are randomized per ball. At every control step, the policy observes the ball's position and velocity. Upon racket contact, a collision model computes the outgoing velocity from the incoming ball velocity, racket-center velocity, and racket-face normal, and the simulator integrates the return trajectory under the same physical parameters.

\begin{table}[!htb]
  \centering
  \setlength{\tabcolsep}{8pt}
  \caption{Ball physical parameters across the four simulated tasks. Radius $R$ defines the frontal area $A=\pi R^2$ used in aerodynamic drag.}
  \label{tab:app-ball-params}
  \begin{tabular}{@{}lrrr@{}}
    \toprule
    Sport & Mass (g) & Radius $R$ (mm) & Drag $C_D$ \\
    \midrule
    Tennis & 57.7 & 33.65 & 0.48--0.60 \\
    Badminton & 5.1 & 33.5 & 0.64 \\
    Table tennis & 2.7 & 20.0 & 0.40 \\
    Pickleball & 24.3 & 37.1 & 0.60 \\
    \bottomrule
  \end{tabular}
\end{table}

\begin{figure}[!htb]
  \centering
  \includegraphics[width=0.95\textwidth]{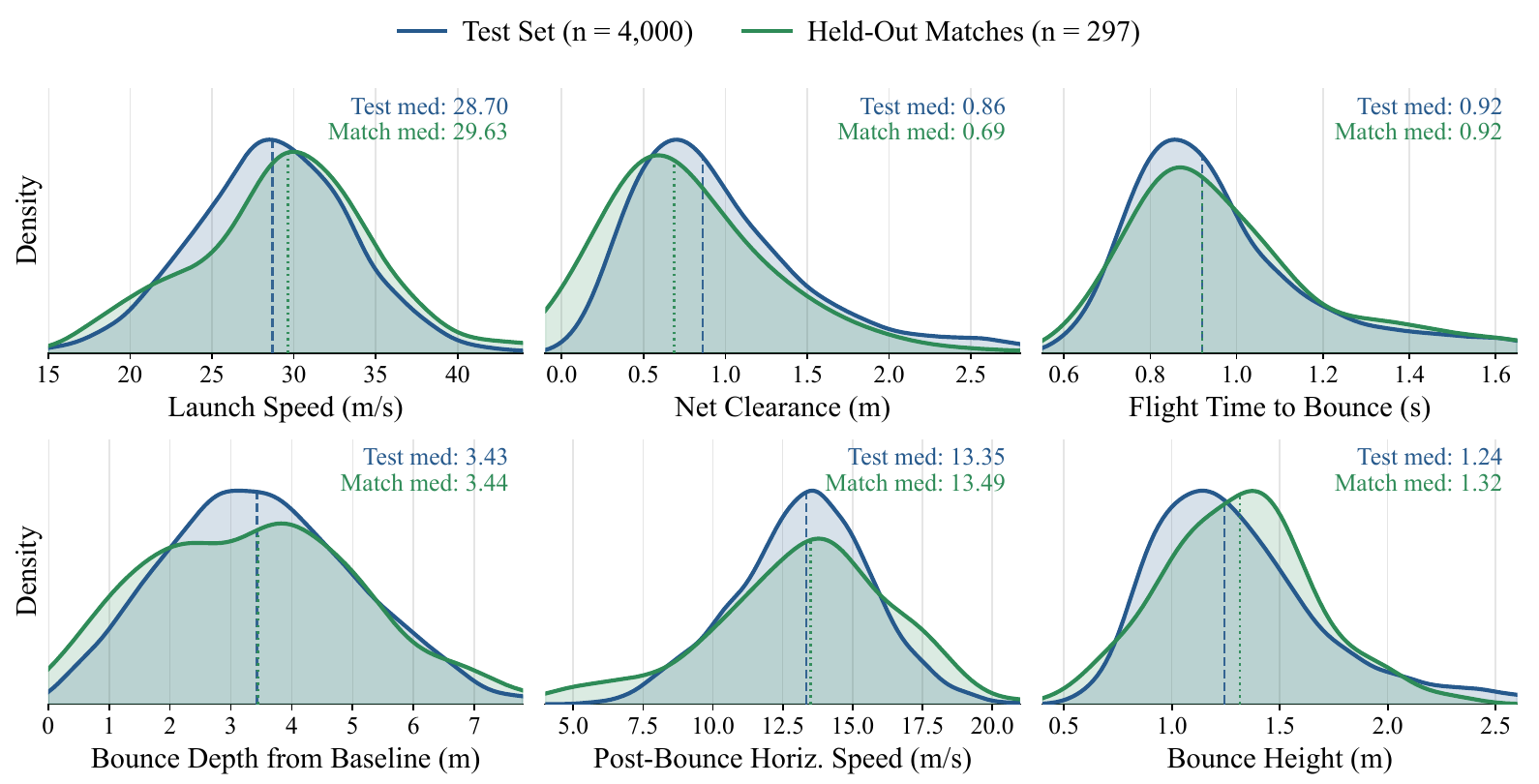}
  \caption{Kernel density comparison between the tennis test set (blue, $n=4{,}000$) and 9 held-out real matches (green, $n=297$) across six core trajectory quantities. Vertical lines and top-right annotations mark the medians.}
  \label{fig:app-tennis-dist}
\end{figure}

\subsection{Ball Trajectories and Test Sets}
\label{sec:app-trajectories}

\paragraph{Trajectory generation and validation.}
We illustrate ball-trajectory generation and validation using tennis. Across 37 matches with reconstructible opponent returns, we partition at the match level: 28 matches provide real stroke templates shared by training and evaluation under distinct random seeds, while 9 matches (297 trajectories) are held out to verify distribution realism. For each simulated ball, we sample a template containing the coupled 3D launch position, launch speed, and 2D first-bounce location from a single real opponent stroke, apply mild zero-mean-shrunk Gaussian perturbation, sample spin, drag, and ground-contact parameters, and solve under the physics model for the launch direction reaching the target bounce. We discard trajectories that fail to clear the net, bounce outside the near singles court, or lack a reachable, playable hitting point before the second bounce. \Cref{fig:app-tennis-dist} compares kernel density estimates between the 4,000-ball tennis test set and the 9 held-out matches across six core trajectory quantities, showing close agreement in both overall shape and medians.

\begin{figure}[!htb]
  \centering
  \includegraphics[width=\textwidth]{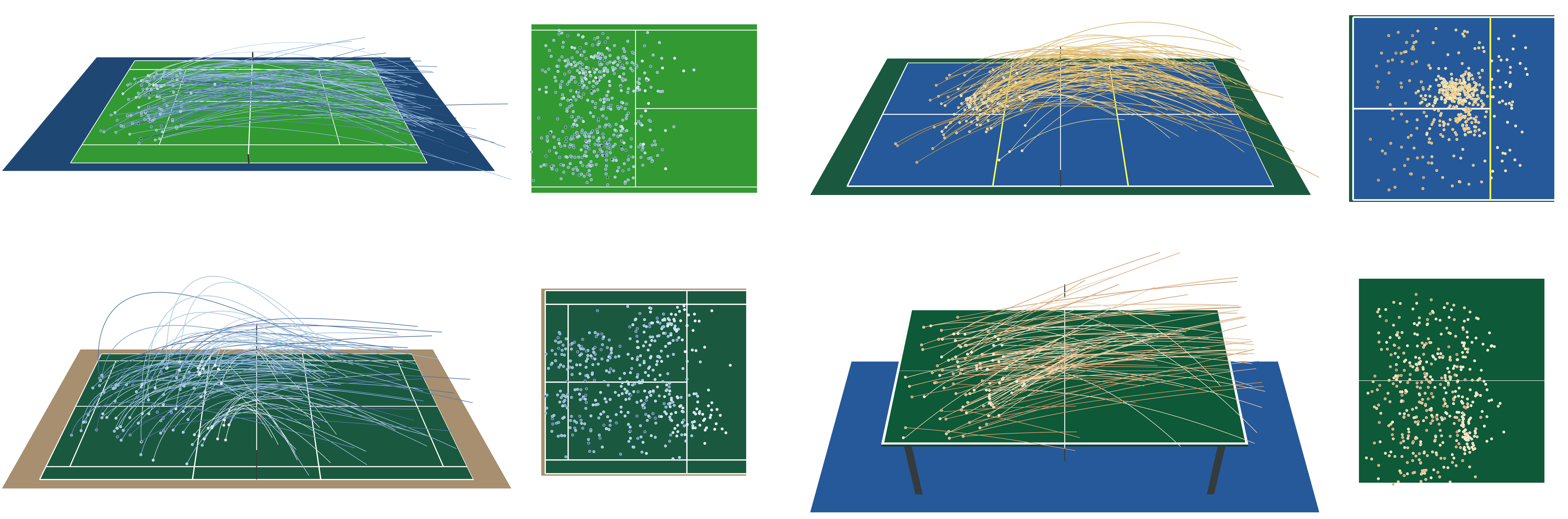}
  \caption{Sampled trajectories and first-contact distributions from the four 4,000-ball test sets (top left: tennis; top right: pickleball; bottom left: badminton; bottom right: table tennis). For tennis, 250 forehand-side and 250 backhand-side balls (500 total) are sampled from the test set: the left subpanel displays 100 3D trajectories, and the right subpanel shows all 500 first landings on the near half-court, with darker shades indicating higher launch speeds.}
  \label{fig:app-incoming-distributions}
\end{figure}

\paragraph{Test sets and difficulty.}
To evaluate forehand-side and backhand-side play evenly, each of the four benchmark test sets in Table~\ref{tab:main} of the main paper uses a frozen pool of 4,000 unique trajectories split equally between the forehand side (2,000) and the backhand side (2,000) based on each ball's nominal interception point, excluding centerline balls (within 0.15\,m of $y=0$ in tennis, badminton, and pickleball, and within 0.10\,m in table tennis). To measure difficulty independently of any policy, we preselect the most accessible playable point on each trajectory relative to the start-region center as its nominal interception point (or the hitting-plane crossing in table tennis), and compute the required average movement speed $v_{\mathrm{req}}$ from a policy-independent reference position to that point, as defined in \cref{sec:app-metrics}. \Cref{fig:app-incoming-distributions} visualizes sampled ball trajectories and near-court first-contact distributions across the four test sets.

\subsection{Evaluation Episodes}
\label{sec:app-episodes}

\paragraph{Multi-ball rallies and termination.}
To test balance recovery and preparation between strokes, each episode consists of up to 4 consecutive balls (at most 40\,s) without resetting the robot's pose between balls. In tennis, the robot spawns randomly in the start region (\cref{fig:tennis-start-region}a) facing the net and the first ball launches immediately; after contact, inter-ball intervals are drawn from the empirical match cadence of the 28 training matches (median 1.24\,s). An episode terminates immediately upon a fall (pelvis tilt $>60^\circ$ or pelvis height $<0.5$\,m), leaving the permitted playing area, or reaching the time limit (and additionally upon robot or paddle contact with the table in table tennis). Remaining balls in a terminated episode are not launched, while the episode remains in the task-score denominator.

\paragraph{Sampling, scale, and fairness.}
Serves are drawn uniformly with replacement from each sport's frozen, forehand/backhand-balanced test set. Tennis evaluation accumulates at least 1,024 completed four-ball episodes (at least 4,096 serve opportunities), with three-seed variability verified separately in \cref{sec:app-robustness}; table tennis, badminton, and pickleball follow the same four-ball structure and fall criteria with sport-specific ball cadence and difficulty-stratified test sets, aggregated over three seeds (3,072 completed episodes per sport). During both training and evaluation, the return target observation is fixed per sport rather than resampled per shot: it sits at the lateral center of the opponent's half-court midpoint for tennis (5.94\,m behind the net), table tennis (0.69\,m), and pickleball (3.35\,m), and at an elevated aiming point 0.47\,m across the net at 4.00\,m height for badminton to accommodate steep high-drag shuttlecock trajectories. Within each sport, all methods in Table~\ref{tab:main} of the main paper evaluate fixed checkpoints under identical initial poses and serve sequences, using deterministic policy mean actions (no exploration noise).

\subsection{Evaluation Metrics}
\label{sec:app-metrics}

\paragraph{Return success.}
Extending the tennis criterion in Sec.~\ref{sec:data_setup} of the main paper (over the net into the opponent's singles court), table tennis requires returning onto the opponent's table after a near-table bounce, badminton requires striking before ground contact into the opponent's singles court, and pickleball requires returning after the bounce in compliance with the non-volley zone rule. Misses, net faults, out-of-bounds landings, and returns still airborne at early episode termination count as failures, whereas falling after a successful return has landed does not invalidate it.

\paragraph{Task score and return rate.}
Across $E$ completed four-ball episodes (including early-terminated and zero-return episodes, while excluding episodes still running at evaluation stop) with $n_e \in \{0,1,2,3,4\}$ successful returns in episode $e$, \emph{Task score} is $\mathrm{TaskScore}(\%) = \frac{100}{4E}\sum_{e=1}^{E} n_e$.

\Cref{tab:app-difficulty-tiers} summarizes the \emph{Easy}, \emph{Medium}, and \emph{Hard} tiering criteria across all four sports. Tennis, badminton, and pickleball assign tiers by required average movement speed $v_{\mathrm{req}} = d/t$, where $d$ is the horizontal distance from the reference position (episode spawn in tennis; start-region center in badminton and pickleball) to the nominal interception point and $t$ is the arrival time. In table tennis, candidate trajectories are first generated across the three coupled 3D contact-speed and horizontal incidence-angle bands at the hitting plane ($5.5$--$8.5$\,m/s and $12^\circ$--$35^\circ$) and then assigned to Easy, Medium, and Hard tiers by $v_{\mathrm{req}}$ from the start-region center, yielding monotonically increasing contact-speed medians (6.49, 7.36, and 8.14\,m/s) and incidence-angle medians ($20.0^\circ$, $26.3^\circ$, and $29.5^\circ$) across tiers. For each tier $g \in \{\mathrm{Easy}, \mathrm{Medium}, \mathrm{Hard}\}$ with $N_{\mathrm{served},g}$ served balls and $N_{\mathrm{succ},g}$ successful returns, the tier return rate is $r_g(\%) = 100\,N_{\mathrm{succ},g}/N_{\mathrm{served},g}$ and overall \emph{Return rate} is their unweighted mean $\frac{1}{3}\sum_g r_g$. Tier statistics exclude rare boundary records without a valid nominal interception point (which remain in task score).

\begin{table}[!htb]
  \centering
  \caption{Difficulty tiering variables, reference positions, and threshold intervals for the frozen 4,000-ball test sets in Table~\ref{tab:main} of the main paper.}
  \label{tab:app-difficulty-tiers}
  \begin{tabularx}{\textwidth}{@{}l >{\raggedright\arraybackslash}X ccc@{}}
    \toprule
    Sport & Tiering variable (reference position) & Easy & Medium & Hard \\
    \midrule
    Tennis & $v_{\mathrm{req}}$ (episode spawn) & $<1.4$\,m/s & $[1.4, 2.6)$\,m/s & $\ge 2.6$\,m/s \\
    \addlinespace[2pt]
    Badminton & $v_{\mathrm{req}}$ (start-region center) & $<2.70$\,m/s & $[2.70, 4.05)$\,m/s & $\ge 4.05$\,m/s \\
    \addlinespace[2pt]
    Pickleball & $v_{\mathrm{req}}$ (start-region center) & $<0.826$\,m/s & $[0.826, 1.979)$\,m/s & $\ge 1.979$\,m/s \\
    \addlinespace[2pt]
    Table tennis & $v_{\mathrm{req}}$ (start-region center) over coupled speed--angle bands\textsuperscript{$\dagger$} & $<1.932$\,m/s & $[1.932, 2.542)$\,m/s & $\ge 2.542$\,m/s \\
    \bottomrule
  \end{tabularx}
  \vspace{2pt}
  {\footnotesize\raggedright
    \noindent\textsuperscript{$\dagger$}Table tennis trajectories are generated across three coupled 3D contact-speed and horizontal incidence-angle bands at the hitting plane ($[5.5,6.5)$\,m/s \& $[12,20)^\circ$, $[6.5,7.5)$\,m/s \& $[20,27.5)^\circ$, $[7.5,8.5]$\,m/s \& $[27.5,35]^\circ$) before $v_{\mathrm{req}}$ tier assignment, yielding Easy/Medium/Hard medians of 6.49/7.36/8.14\,m/s and $20.0^\circ$/$26.3^\circ$/$29.5^\circ$.\par
  }
\end{table}

\paragraph{FH / BH share and success.}
Racket face is determined from orientation at contact, independent of approach side: in tennis, a hit is labeled FH if the angle between the forehand-face normal and the vector from the contact point to the opponent half-court center is below $90^\circ$, and BH otherwise. For $f \in \{\mathrm{FH}, \mathrm{BH}\}$, given $N_{\mathrm{hit},f}$ labeled hits and $N_{\mathrm{succ},f}$ successful returns, $\mathrm{Share}_f(\%) = 100\,N_{\mathrm{hit},f}/(N_{\mathrm{hit},\mathrm{FH}} + N_{\mathrm{hit},\mathrm{BH}})$ and $\mathrm{Success}_f(\%) = 100\,N_{\mathrm{succ},f}/N_{\mathrm{hit},f}$. Both metrics exclude misses and unlabeled hits, are unweighted across tiers, and report ``---'' when $N_{\mathrm{hit},f}=0$.

\paragraph{Falls and upper-body jitter.}
\emph{Falls} counts fall-terminated episodes per 100\,s of cumulative completed-episode simulation time, $\mathrm{Falls} = 100\,N_{\mathrm{fall}}/T_{\mathrm{sim}}$. For \emph{Upper-body jitter}, we take hits with complete pre- and post-contact windows, apply a fourth-order zero-phase 10\,Hz high-pass Butterworth filter to the 14 waist and arm joint angles (in degrees, excluding the lower body and racket wrist), and retain only the pre-swing preparation and approach segment to exclude swing execution and impact transients. Valid frames are stratified into three horizontal pelvis-speed bins; we compute the RMS jointly over frames and joints within each bin and take their unweighted mean (in $10^{-2}{}^\circ$, or ``N/A'' if no valid window exists or any bin is empty).

\subsection{Baseline Details}
\label{sec:app-baselines}

All methods in Table~\ref{tab:main} of the main paper are evaluated under the same Unitree G1 environments, side-balanced test sets, and four-ball protocols (\cref{sec:app-sim,sec:app-trajectories,sec:app-episodes,sec:app-metrics}):
\begin{itemize}
  \item \textbf{BaMP w/o ball} (all four sports): removes only the ball condition from the Stage~2 motion prior while keeping downstream observations, network architectures, task rewards, and training settings identical to BaMP.
  \item \textbf{PPO~\cite{PPO}} (all four sports): pure RL without a human motion prior; directly outputs whole-body joint PD targets with a joint-action smoothness penalty.
  \item \textbf{AMP~\cite{AMP}} (all four sports): adds a motion discriminator providing a style reward that aligns RL policies with the sport-specific human reference motion distribution.
  \item \textbf{PULSE~\cite{PULSE}} (all four sports): distills a body-conditioned prior online from our G1 motion tracker; the downstream policy adds latent residuals directly to the prior mean with soft boundary regularization, whereas BaMP uses a ball-conditioned prior with $\tanh$-bounded, prior-standard-deviation-scaled residuals.
  \item \textbf{Vid2Player3D~\cite{Vid2Player3D}} (tennis): trains a high-level MVAE on our G1 motion data to generate reference motions executed by our frozen G1 motion tracker (replacing the original SMPL tracker).
  \item \textbf{ATHLETE~\cite{ATHLETE}} (tennis): evaluates the authors' publicly released default student policy zero-shot (applying only observation and court-coordinate mappings without finetuning) to measure transfer to match-pace balls.
  \item \textbf{HITTER~\cite{HITTER}} (table tennis): adopts a Unitree G1 adaptation combining model-based stroke planning with RL whole-body control.
  \item \textbf{PACE~\cite{PACE}} (table tennis): combines physics-based ball trajectory prediction with end-to-end RL whole-body control adapted to the Unitree G1 table tennis environment.
\end{itemize}

\paragraph{Excluded methods.}
Due to limited public releases, three recent related methods are not included in Table~\ref{tab:main} of the main paper: \textbf{AdaPT~\cite{AdaPT}} releases a model that tracks only serve reference motions without ball-state inputs and cannot be directly evaluated on return tasks; \textbf{LATENT~\cite{LATENT}} currently releases only motion-tracking code and a small set of human tennis motions, without online distillation or high-level policy training code; and \textbf{SMASH~\cite{SMASH}} has not yet publicly released its code, motion library, or pretrained policies.

\FloatBarrier
\section{Extended Benchmark Results}
\label{sec:app-results}

This appendix supplements the main benchmark results with extended quantitative and qualitative analyses.
\Cref{sec:app-task-score} decomposes the tennis task score into episode survival and per-ball return rate, and \cref{sec:app-motion-quality} quantifies the effects of mode and single-side collapse.
\Cref{sec:app-latent-space} inspects the distilled prior latent spaces, and \cref{sec:app-convergence} compares Stage~3 training convergence.
\Cref{sec:app-qualitative} presents qualitative stroke comparisons across methods and sports, and \cref{sec:app-robustness} reports multi-seed evaluation variability.

\subsection{Task Score Decomposition}
\label{sec:app-task-score}

Under the four-ball tennis evaluation protocol in \cref{sec:app-episodes}, each serve opportunity ends in one of three outcomes: successfully returned, served but failed, or unserved due to early episode termination.
Task score therefore reflects both episode survival (served share) and per-ball return capability (return rate).
\Cref{tab:app-e1-task-score} reports this decomposition and raw counts for the six tennis methods trained in our environment from Table~\ref{tab:main} of the main paper (excluding zero-shot ATHLETE~\cite{ATHLETE}, which records 0.0\% task score and 46.2 falls per 100\,s).

\begin{table}[!htb]
  \centering
  \caption{Task score decomposition and raw opportunity counts for the six trained tennis methods in Table~\ref{tab:main} of the main paper (excluding zero-shot ATHLETE~\cite{ATHLETE}). Each method is evaluated over 1{,}024--1{,}026 completed four-ball episodes (4{,}096--4{,}104 total opportunities). Best values in each column are in bold.}
  \label{tab:app-e1-task-score}
  \begin{tabular}{@{}lccccc@{}}
    \toprule
    Method & Task score (\%)\,$\uparrow$ & Served share (\%)\,$\uparrow$ & Return rate (\%)\,$\uparrow$ & Unserved\,$\downarrow$ & Returned\,$\uparrow$ \\
    \midrule
    PPO~\cite{PPO} & 32.0 & 57.1 & 60.1 & 1{,}760 & 1{,}315 \\
    AMP~\cite{AMP} & 18.3 & 49.7 & 41.7 & 2{,}063 & 752 \\
    Vid2Player3D~\cite{Vid2Player3D} & 35.8 & 96.4 & 39.6 & 148 & 1{,}468 \\
    PULSE~\cite{PULSE} & 45.8 & 98.2 & 48.7 & 72 & 1{,}878 \\
    BaMP w/o ball & 47.9 & 98.8 & 51.3 & 51 & 1{,}963 \\
    \textbf{BaMP} & \textbf{61.8} & \textbf{99.5} & \textbf{64.5} & \textbf{19} & \textbf{2{,}530} \\
    \bottomrule
  \end{tabular}
\end{table}

The decomposition reveals two distinct failure modes.
Without a pretrained motion controller, joint-space PPO~\cite{PPO} and AMP~\cite{AMP} lose 42.9\% and 50.3\% of four-ball opportunities to early falls; PPO maintains a 60.1\% return rate on served balls, yet unserved opportunities pull its task score down to 32.0\%.
In contrast, Vid2Player3D~\cite{Vid2Player3D}, PULSE~\cite{PULSE}, and BaMP w/o ball raise served share to 96.4\%--98.8\%, leaving their task scores bottlenecked by per-ball return rate (39.6\%--51.3\%).
BaMP achieves both high episode survival (99.5\% served share) and the highest return rate (64.5\%), preserving balance across multi-ball rallies while maintaining bilateral stroke execution.

\subsection{Mode and Single-Side Collapse}
\label{sec:app-motion-quality}

Removing ball conditioning in Stage~3 produces two coupled failure modes in tennis.
At the racket-face level, BaMP alternates between forehand (45\%) and backhand (55\%) faces according to the incoming ball, whereas BaMP w/o ball locks onto a single face across multiple sports---100\% forehand in tennis and table tennis, and nearly 100\% backhand in badminton (\emph{single-side collapse}).
At the whole-body level, however, this 100\% forehand face usage does not correspond to full forehand body mechanics: regularized toward the neutral body-only prior mean, the 26 body joints collapse toward an intermediate, net-facing posture while the unpenalized 3-DoF wrist supplies the forehand face (\emph{mode collapse}).
Below, we quantify how single-side lock-in degrades court coverage, rally carryover, and lateral movement, while neutral-pose collapse degrades whole-body swing coordination and stroke diversity in tennis.

\subsubsection{Court Coverage, Carryover, and Footwork}
\label{sec:app-coverage-carryover}

\begin{figure}[!htb]
  \centering
  \includegraphics[width=\textwidth]{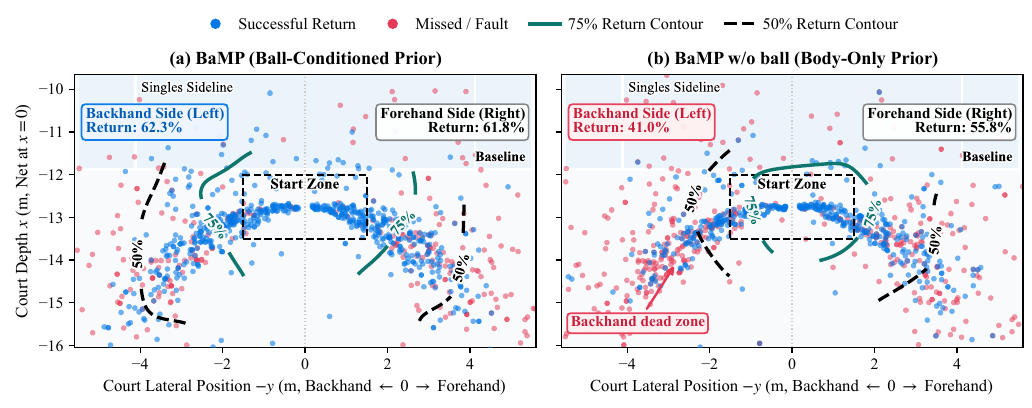}
  \caption{Spatial court coverage of BaMP~(a) and BaMP w/o ball~(b) across the tennis half-court (dashed box: start zone; blue: successful return; red: miss/fault; 1{,}000 sampled serves plotted per panel). Solid and dashed contours mark the 75\% and 50\% local return-rate boundaries over all served balls ($n=4{,}069$ and $4{,}039$); corner labels report left (backhand-side) and right (forehand-side) return rates. Without ball conditioning, single-side collapse creates a pronounced backhand dead zone.}
  \label{fig:app-e-court-coverage}
\end{figure}

\paragraph{Spatial coverage on the court.}
To test whether single-side collapse creates spatial blind spots, \cref{fig:app-e-court-coverage} maps nominal interception points, return outcomes, and 50\%/75\% local return-rate contours across the tennis half-court.
Here, backhand-side and forehand-side return rates measure the success fraction over all served balls landing in the left and right half-courts regardless of which racket face is used (counting misses as failures), so BaMP w/o ball can still register partial backhand-side returns by running around the ball to hit a forehand.
Because wider cross-court shots travel longer paths and reach hitting height farther behind the baseline, realistic interception points form a backward-curving arc toward both sidelines.
Across this distribution, BaMP exhibits symmetric bilateral coverage: backhand-side and forehand-side return rates reach 62.3\% and 61.8\%, with the 50\% contour extending symmetrically to $\pm 3.9$\,m and the 75\% core covering $\pm 2.2$\,m.
By contrast, BaMP w/o ball must run around to the left of backhand-side serves to swing with its forehand and frequently arrives too late on fast balls, leaving a large backhand dead zone: its backhand-side return rate drops to 41.0\% ($-21.3$ percentage points), its 50\% contour contracts to $-2.1$\,m, and its 75\% core retreats inside the start zone to $-1.0$\,m.
Its forehand-side return rate also falls to 55.8\% ($-6.0$ percentage points).

\begin{figure}[!htb]
  \centering
  \begin{minipage}[t]{0.48\textwidth}
    \centering
    \includegraphics[width=\linewidth,height=2.30in,keepaspectratio]{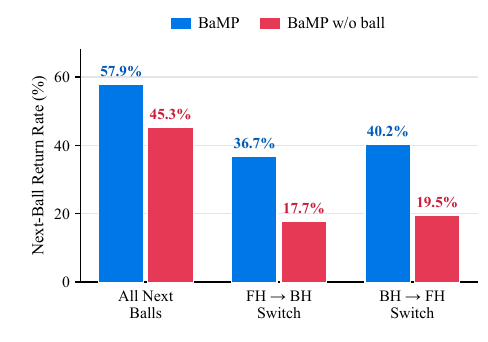}
    \caption{Next-ball return rate following a successful return in four-ball rallies without resetting robot state between serves, reported across all subsequent balls and cross-court side switches. BaMP more than doubles the return rate of BaMP w/o ball on side-to-side transitions.}
    \label{fig:app-e-rally-carryover}
  \end{minipage}\hfill
  \begin{minipage}[t]{0.48\textwidth}
    \centering
    \includegraphics[width=\linewidth,height=2.30in,keepaspectratio]{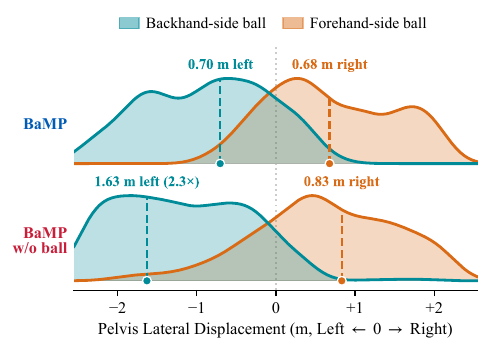}
    \caption{Distribution of pelvis lateral displacement (left/backhand side to right/forehand side) grouped by incoming ball side, with dashed lines and dots marking group medians.}
    \label{fig:app-e-form-footwork}
  \end{minipage}
\end{figure}

\paragraph{Rally carryover.}
Because four-ball episodes do not reset robot state between serves, single-side collapse also carries positioning deficits into subsequent shots.
As shown in \cref{fig:app-e-rally-carryover}, following a successful return, BaMP maintains a clear lead on the next ball overall and widens its advantage to more than $2\times$ whenever the rally switches across court sides.
Running far left to rescue a backhand-side ball with a forehand leaves BaMP w/o ball stranded off-center when the next serve arrives, preventing timely recovery to the opposite wing.
This also clarifies why multi-ball task rewards alone do not teach a backhand: a run-around forehand still earns immediate return reward on the current ball, whereas the positioning penalty materializes 75--125 control steps later and only on cross-court transitions, so discounted, high-variance multi-step gradients cannot overcome the per-step pull toward the body-only prior mean.

\paragraph{Footwork.}
Single-side lock-in also reshapes approach footwork.
Over the 1.0\,s interval preceding contact, we apply identical step detection to both robot and human motions: a step is recorded whenever a single ankle sustains horizontal speed above 0.4\,m/s for at least 60\,ms with horizontal displacement of at least 0.10\,m, and is classified by its dominant displacement direction relative to pelvis heading at landing as lateral, forward, or backward.
As reported in \cref{tab:app-e2-footwork}, BaMP w/o ball relies almost exclusively on net-facing lateral shuffles (91.7\% lateral), whereas BaMP reduces lateral steps to 50.4\% and raises turning forward steps to 47.8\%, closely tracking human footwork.
Despite receiving no reward terms specifying footwork style, BaMP retains the human blend of lateral micro-adjustments and turn-and-run strides that supports both wide court reach and sideways swing preparation.

\begin{table}[!htb]
  \centering
  \setlength{\tabcolsep}{8pt}
  \caption{Pre-contact footwork step composition in tennis. Compared with BaMP w/o ball, BaMP exhibits step proportions substantially closer to human players.}
  \label{tab:app-e2-footwork}
  \begin{tabular}{@{}lccc@{}}
    \toprule
    Method & Lateral (\%) & Forward (\%) & Backward (\%) \\
    \midrule
    Human & 38.9 & 46.3 & 14.7 \\
    BaMP w/o ball & 91.7 & 7.3 & 0.9 \\
    \textbf{BaMP} & 50.4 & 47.8 & 1.8 \\
    \bottomrule
  \end{tabular}
\end{table}

\paragraph{Lateral run-around.}
To quantify the movement overhead of single-side play by incoming ball side, \cref{fig:app-e-form-footwork} compares pelvis lateral displacement distributions for backhand-side and forehand-side serves.
BaMP moves symmetrically across both wings (median 0.70\,m left on backhand-side serves vs.\ 0.68\,m right on forehand-side serves).
Unable to switch to a backhand, BaMP w/o ball is forced into a large leftward run-around on backhand-side serves (1.63\,m median, $2.3\times$ BaMP), directly corroborating its 91.7\% lateral-step share.

\subsubsection{Whole-Body Coordination and Motion Diversity}
\label{sec:app-coordination}

\begin{figure}[!htb]
  \centering
  \includegraphics[width=\textwidth]{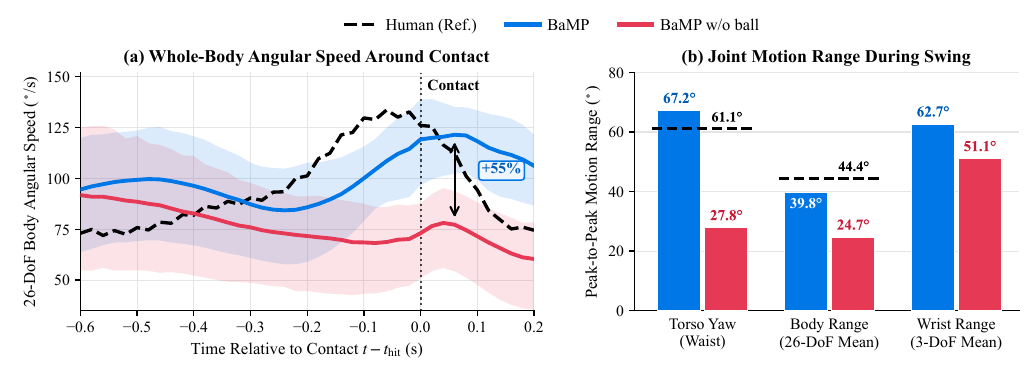}
  \caption{Whole-body swing engagement around contact ($-0.6$\,s to $+0.2$\,s) against the human reference (dashed). (a)~Mean angular speed across all 26 body joints (shaded band: interquartile range). (b)~Peak-to-peak motion range (in degrees) of torso yaw, 26-DoF body mean, and 3-DoF racket wrist mean over the same window (human dashed lines appear only on body-tracked joints, as monocular human pose reconstruction omits fine-grained wrist rotation).}
  \label{fig:app-e-coordination}
\end{figure}

\paragraph{Whole-body swing coordination.}
Beyond single-face coverage and movement losses, neutral-pose collapse also alters how the robot generates swing motion across the body.
Against human match strokes over the $[-0.6, +0.2]$\,s window around contact, \cref{fig:app-e-coordination} compares whole-body joint angular speed and peak-to-peak motion ranges.
In \cref{fig:app-e-coordination}(a), human players accelerate the whole body rapidly into contact; BaMP closely follows this acceleration profile and peaks cleanly through contact (+55\% higher post-contact peak than BaMP w/o ball), whereas BaMP w/o ball decelerates well below the human level.

Joint motion ranges in \cref{fig:app-e-coordination}(b) confirm this divergence: BaMP matches human torso yaw and whole-body engagement, whereas BaMP w/o ball contracts to roughly half the human range in both torso yaw and body mean while retaining high wrist motion.
Unable to mobilize a full-body swing, BaMP w/o ball falls back to a stiff-torso, wrist-dominated blocking style.
This behavior directly reflects the control architecture analyzed in Secs.~\ref{sec:high_level_policy}--\ref{sec:retention} of the main paper: the 26 body joints are regularized toward the neutral body-only prior mean via implicit entropy regularization, whereas the 3 directly controlled racket-wrist joints incur no prior penalty, concentrating policy adaptation in the unpenalized wrist channel.

\begin{figure}[!htb]
  \centering
  \includegraphics[width=0.86\textwidth]{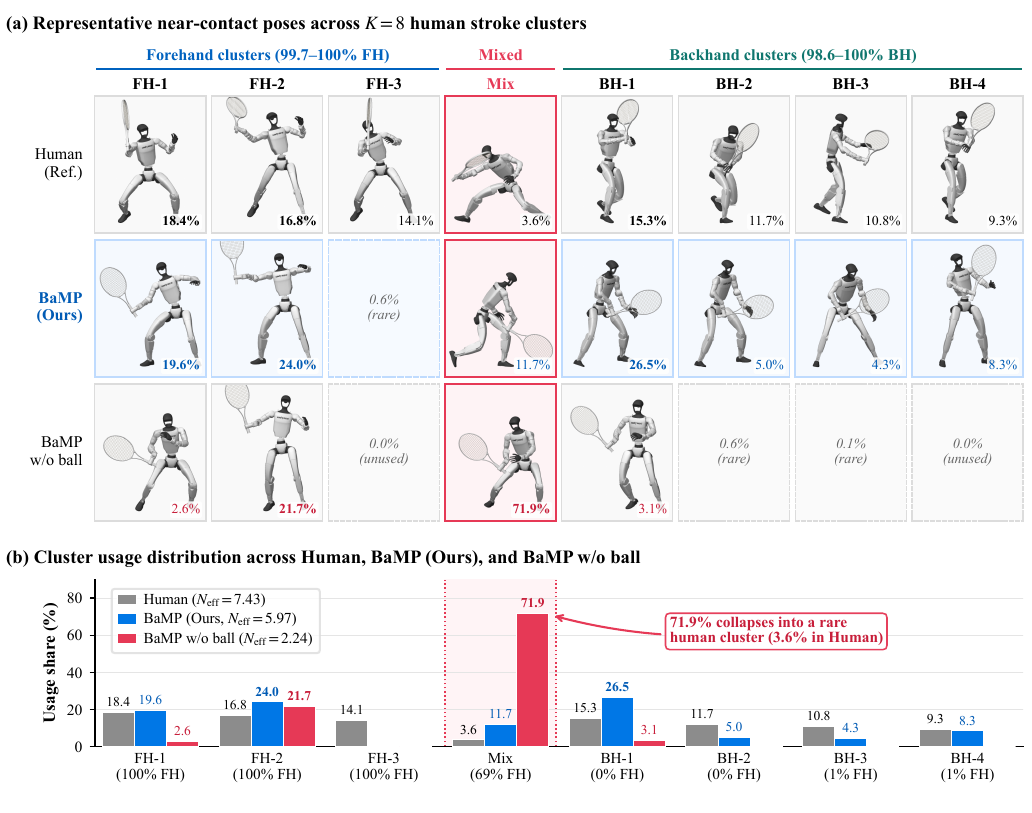}
  \caption{Stroke repertoire breakdown across $K=8$ human $k$-means clusters in tennis. (a)~Representative near-contact poses for Human, BaMP, and BaMP w/o ball across three forehand clusters (FH-1--FH-3), one mixed cluster (Mix), and four backhand clusters (BH-1--BH-4); clusters below 1.5\% usage are marked as rare/unused. (b)~Cluster usage shares and effective stroke types ($N_{\mathrm{eff}}$).}
  \label{fig:app-e1-repertoire}
\end{figure}

\paragraph{Stroke repertoire.}
To measure stroke diversity against a shared discrete reference, we extract body joint angles and pelvis pose over a 1.4\,s window centered on contact, run $K=8$ $k$-means clustering on human baseline strokes, and assign each policy stroke to its nearest human cluster center.
Letting $p_k$ denote the usage share of cluster $k$, we define the effective number of stroke types as $N_{\mathrm{eff}} = \exp\bigl(-\sum_k p_k \log p_k\bigr)$.
As shown in \cref{fig:app-e1-repertoire}(b), BaMP achieves $N_{\mathrm{eff}}=5.97$, closely approaching the human reference ($7.43$), whereas BaMP w/o ball drops to $2.24$.
Even when clustering is restricted solely to forehand strokes, BaMP retains $3.54$ effective forehand types versus $1.91$ for BaMP w/o ball, confirming that the diversity gain goes beyond simply adding backhands.

\Cref{fig:app-e1-repertoire}(a) visualizes the representative near-contact poses and cluster shares across all eight clusters: human strokes naturally partition into three forehand clusters (FH-1--FH-3), one mixed cluster (Mix), and four backhand clusters (BH-1--BH-4).
BaMP covers the two primary forehand clusters and all four backhand clusters, whereas 71.9\% of strokes from BaMP w/o ball collapse into the rare Mix cluster (only 3.6\% in Human).

\begin{figure}[!htb]
  \centering
  \includegraphics[width=0.48\textwidth]{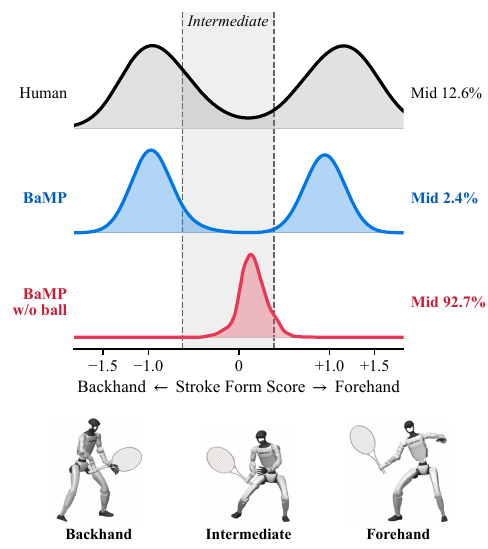}
  \caption{Whole-body stroke-form distribution along the 1D forehand--backhand axis for human reference strokes, BaMP, and BaMP w/o ball (grey band: intermediate zone; representative near-contact poses shown below).}
  \label{fig:app-e-stroke-form}
\end{figure}

\paragraph{Stroke-form retention vs.\ collapse.}
Beyond discrete clusters, we evaluate mode collapse directly in continuous motion space by projecting each stroke onto the 1D forehand--backhand axis where $-1$ and $+1$ mark the human backhand and forehand means and the transition band between them defines the intermediate zone (\cref{fig:app-e-stroke-form}).
After RL training, BaMP preserves a clean bimodal forehand--backhand distribution with only 2.4\% of strokes falling in the intermediate zone, whereas BaMP w/o ball collapses almost entirely into a single intermediate whole-body peak (92.7\% intermediate) despite striking exclusively with the forehand racket face.

\subsection{Prior Latent Space Analysis}
\label{sec:app-latent-space}

To uncover the representational origin of bilateral differentiation versus the mode and single-side collapse in \cref{sec:app-motion-quality}, we inspect the 32-D latent spaces of the Stage~2 distilled BaMP and BaMP w/o ball priors directly.
We normalize each latent dimension by its own prior standard deviation $\sigma_p$ so that distances match the residual action scale of the high-level policy in Eq.~\eqref{eq:latent_action} of the main paper, allowing direct geometric comparison on a common scale.

\begin{figure}[!htb]
  \centering
  \includegraphics[width=0.50\textwidth]{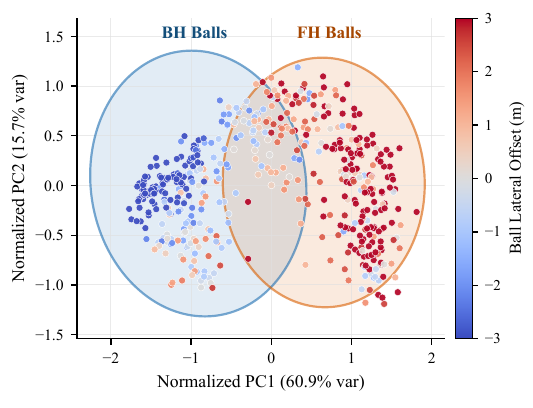}
  \caption{Conditional latent-space splitting of the Stage~2 BaMP prior at a fixed neutral ready pose $s_0$. Projecting the 32-D $\sigma_p$-normalized conditional means $\mu_p(s_0, c)$ onto the top two principal components reveals symmetric separation by incoming ball side (blue: backhand-side serves; red: forehand-side serves; shaded ellipses: $1.5\sigma$ contours).}
  \label{fig:app-e-latent-split}
\end{figure}

\paragraph{Conditional prior splitting.}
To isolate the effect of ball conditioning from body-pose differences, we fix the robot in a single neutral ready pose $s_0$, feed real incoming serves from the test pool into the BaMP prior, and project its 32-D conditional means $\mu_p(s_0, c)$ onto the top two principal components (\cref{fig:app-e-latent-split}).
The first principal component aligns directly with the incoming ball's lateral offset: as serves move from the backhand side to the forehand side, the conditional means separate cleanly into symmetric blue (backhand) and red (forehand) clusters.
Observing the ball therefore steers the BaMP prior toward the appropriate stroke region before movement begins, whereas the body-only prior receives constant input at $s_0$ and emits a single static distribution for all serves.

\begin{figure}[!htb]
  \centering
  \includegraphics[width=\textwidth]{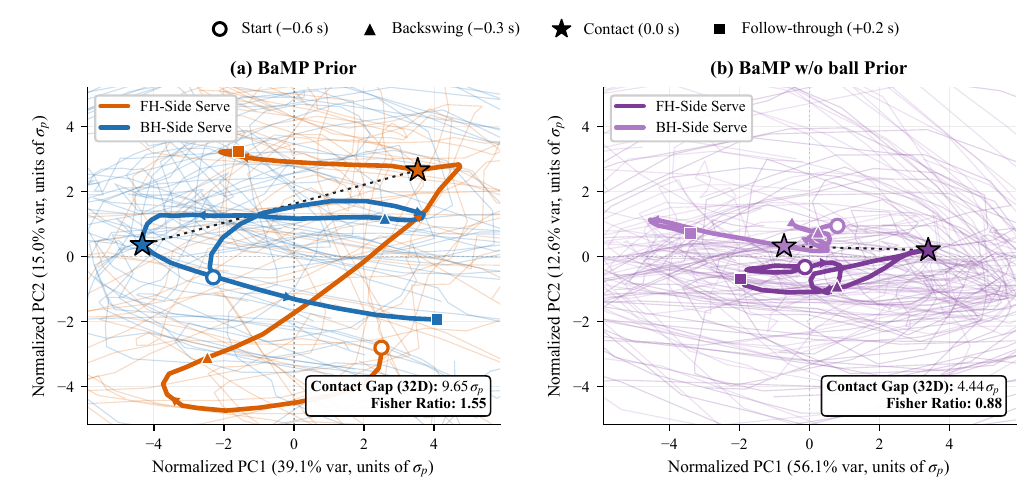}
  \caption{Closed-loop 2D stroke trajectories in the $\sigma_p$-normalized 32-D latent space from $-0.6$\,s to $+0.2$\,s around contact (thin lines: individual rollouts; thick lines: class means; corner boxes: 32-D inter-class contact gap and Fisher ratio). (a)~The BaMP prior unfolds into symmetric opposing forehand and backhand loops, whereas (b)~the body-only prior contracts into an overlapping central region.}
  \label{fig:app-e-latent-traj}
\end{figure}

\paragraph{Closed-loop 2D stroke trajectories.}
Whereas a fixed ready pose captures initial guidance, \cref{fig:app-e-latent-traj} examines how each prior separates strokes throughout full closed-loop execution by projecting 32-D trajectories from $-0.6$\,s to $+0.2$\,s around contact under the same $\sigma_p$-normalized PCA.
In \cref{fig:app-e-latent-traj}(a), forehand-side and backhand-side serves drive the BaMP prior along two symmetric opposing loops---diverging from preparation through backswing to widely separated contact stars before returning during follow-through.
In \cref{fig:app-e-latent-traj}(b), the body-only prior's trajectories shrink and entangle inside a narrow central region.

We quantify 32-D forehand--backhand separability at contact with two metrics: (i)~the $\sigma_p$-normalized inter-class mean gap, indicating how many prior standard deviations a downstream policy would need to traverse to switch modes, and (ii)~the Fisher ratio (inter-class centroid distance divided by intra-class spread radius, where values above 1 indicate clean separation and values below 1 indicate overlap).
At contact, BaMP achieves a $9.65\,\sigma_p$ gap and a Fisher ratio of 1.55, whereas BaMP w/o ball drops by more than half to $4.44\,\sigma_p$ with an overlapping Fisher ratio of 0.88.
For BaMP, the evolving conditional mean $\mu_p(s_t, c_t)$ carries the full $9.65\,\sigma_p$ cross-modal excursion---amplifying the initial ${\approx}1.8\,\sigma_p$ ready-pose split through closed-loop body-state feedback---so the bounded residual ($\lambda\,\sigma_p=2\,\sigma_p$) only handles local within-stroke refinement and preserves stroke coherence once the backswing forms.
For BaMP w/o ball, the prior mean remains trapped in the overlapping center, where bounded residuals and implicit entropy regularization impede expanding two full-body swings outward.

\paragraph{Single-side policy lock-in.}
Notably, while the Stage~2 body-only prior compresses trajectories into a neutral zone between forehands and backhands (\cref{fig:app-e-latent-traj}(b)), Stage~3 RL typically locks BaMP w/o ball into a single racket face (100\% forehand in tennis and table tennis, nearly 100\% backhand in badminton) rather than remaining balanced.
Three compounding factors explain this lock-in:
(1)~Forehands and backhands constitute opposite full-body kinematic modes separated by $9.65\,\sigma_p$ in BaMP's latent space; lacking a ball-conditioned bimodal entry at the ready pose and continuously pulled toward the neutral mean by implicit entropy regularization (Sec.~\ref{sec:retention} of the main paper and \cref{sec:app-squashed-entropy}), simultaneously discovering both full-body swings from scratch is costly.
(2)~Because the task reward evaluates only return success and ignores racket face, RL favors a low-cost shortcut: keeping the torso near the neutral prior mean while using lateral run-around and local wrist adjustments to return balls, matching the intermediate collapse and wrist compensation in \cref{sec:app-motion-quality}.
(3)~Beyond the static prior--value balance in Sec.~\ref{sec:retention} of the main paper and \cref{eq:app-class-diff} (\cref{sec:app-categorical-retention}), on-policy PPO introduces dynamic sample feedback through the proficiency-dependent value gap $\Delta Q = Q(\mathrm{FH}) - Q(\mathrm{BH})$.
Lacking a ball-varying prior log-odds term $\operatorname{logit}\bar{p}_0$, once one racket face gains early scoring reliability from racket-side geometry or exploration noise, it receives more training samples while occasional attempts with the unpracticed opposite face miss or lose balance.
This self-reinforcing loop amplifies $|\Delta Q_0|/\alpha_0^{\mathrm{eff}}$ until stroke selection saturates at 100\% forehand or 100\% backhand.
By contrast, BaMP supplies opposite-sign prior guidance $\operatorname{logit}\bar{p}_c(s, c)$ for forehand-side and backhand-side serves, keeping both faces sampled and trained to high success throughout RL.
As an instructive contrast, in pickleball---where the smaller court and slower balls permit bilateral front-of-body returns via modest wrist flips without large torso turns---the switching barrier is much lower, so $\Delta Q_0$ does not diverge and BaMP w/o ball retains a 54\%/46\% split; even there, ball-conditioned preparation and swing guidance raise BaMP's task score by 9.4 percentage points.

\subsection{Training Convergence}
\label{sec:app-convergence}

Building on the latent-space analysis in \cref{sec:app-latent-space}, we compare the Stage~3 training convergence speed of BaMP and BaMP w/o ball in tennis.
Both runs are trained from scratch for 10{,}000 iterations with identical task rewards, parallel environment counts, and random seed; the only difference is whether the frozen Stage~2 motion prior receives incoming ball observations.

\begin{figure}[!htb]
  \centering
  \includegraphics[width=0.52\textwidth]{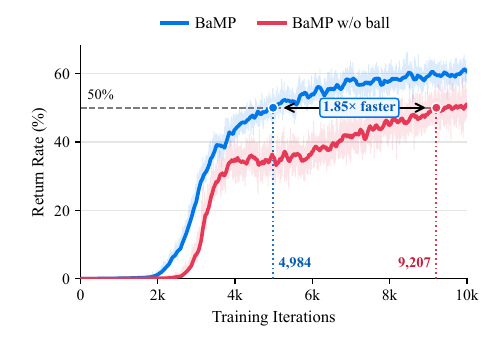}
  \caption{Return rate curves during Stage~3 tennis training for BaMP and BaMP w/o ball, with dashed lines and dots marking the first iteration reaching a 50\% return rate. BaMP converges substantially faster and sustains a higher return rate throughout late training.}
  \label{fig:app-e-convergence}
\end{figure}

\Cref{fig:app-e-convergence} plots return rate over training iterations for both policies.
Early in training, BaMP achieves effective ball contact and successful returns sooner: it first reaches a 5\% hit rate at iteration 1{,}490, 833 iterations ahead of BaMP w/o ball at iteration 2{,}323, and reaches 10\% and 30\% return rates at iterations 2{,}625 and 3{,}177, ahead of 3{,}100 and 3{,}606 for BaMP w/o ball.
The gap widens sharply in mid-to-late training: BaMP reaches a 50\% return rate in \textbf{4{,}984 iterations}, whereas BaMP w/o ball requires \textbf{9{,}207 iterations}---a reduction of \textbf{4{,}223 iterations}, or roughly \textbf{$1.85\times$ faster} convergence.
Moreover, BaMP maintains higher mean episode reward throughout training from iteration 2{,}500 onward; over the final window of iterations 9{,}500--10{,}000, BaMP achieves a mean reward of 174.5 and a return rate of 60.0\%, outperforming 153.4 and 50.3\% for BaMP w/o ball.

\subsection{Qualitative Results}
\label{sec:app-qualitative}

\begin{figure}[p]
  \centering
  \includegraphics[width=0.95\textwidth,height=0.84\textheight,keepaspectratio]{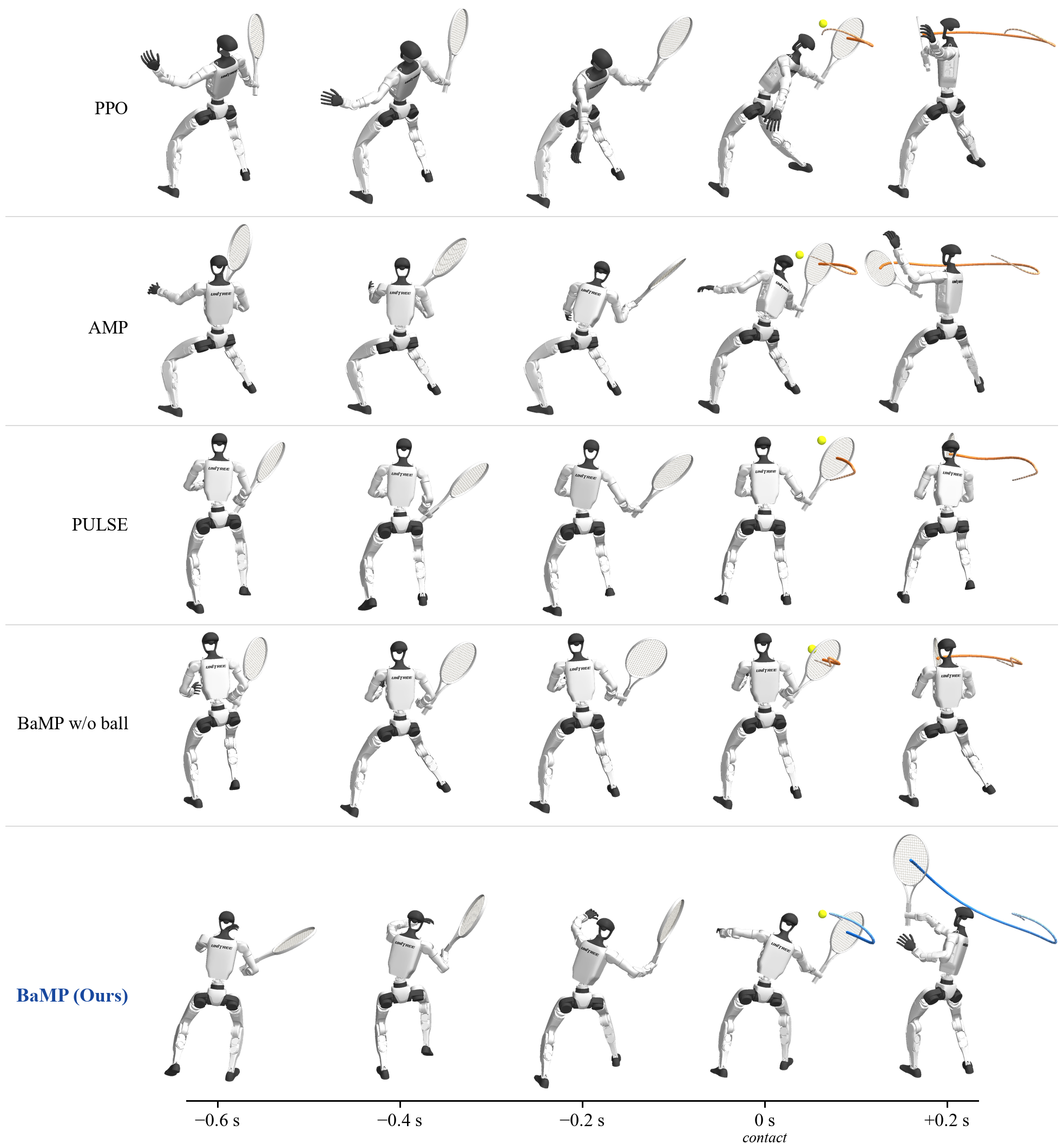}
  \vspace{-4pt}
  \caption{Cross-method stroke sequence comparison on an identical forehand-side serve ($v_0=30.7$\,m/s) where all five forehand-capable methods achieve a successful return ($0$\,s denotes contact). Pelvis-relative 3D racket-head trajectories are overlaid at $0$\,s and $+0.2$\,s (orange: baselines; blue: BaMP). BaMP executes a fuller backswing and sweeping follow-through than both body-only prior and joint-space baselines.}
  \label{fig:app-e-methods-fh}
\end{figure}

\paragraph{Cross-method stroke form comparison.}
To compare whole-body stroke quality across baselines, we evaluate the tennis checkpoints from Table~\ref{tab:main} of the main paper from identical initial root poses and serve trajectories.
\Cref{fig:app-e-methods-fh} compares PPO~\cite{PPO}, AMP~\cite{AMP}, PULSE~\cite{PULSE}, BaMP w/o ball, and BaMP from $-0.6$\,s to $+0.2$\,s around contact on a forehand-side serve ($v_0=30.7$\,m/s) where all five return with a forehand (excluding backhand-only Vid2Player3D~\cite{Vid2Player3D}).

Even when every method returns successfully, whole-body form differs markedly (\cref{fig:app-e-methods-fh}).
Joint-space PPO and AMP show excessive forward torso lean, wide splay-footed stances, and flat, abrupt follow-throughs.
Body-only priors PULSE and BaMP w/o ball keep stiff, front-facing torsos with torso rotation limited to $31^\circ$ and $16^\circ$, compact racket-head arcs of 1.66\,m and 1.53\,m, and low follow-through heights of 1.03\,m and 1.00\,m.
In contrast, BaMP executes a full sideways backswing ($108^\circ$ torso rotation), natural non-racket arm counterbalance, and a sweeping follow-through over the left shoulder (2.95\,m arc, 1.56\,m height).
Adding bounded $\tanh$ residuals without ball conditioning lowers jitter relative to unbounded PULSE (Table~\ref{tab:main}) but further restricts torso rotation ($31^\circ$ to $16^\circ$), whereas ball conditioning raises it to $108^\circ$---illustrating how implicit mean pulling (Sec.~\ref{sec:retention} of the main paper) constrains a neutral prior yet preserves full-body extension when the prior tracks the stroke.

\begin{figure}[p]
  \centering
  \includegraphics[width=0.95\textwidth,height=0.84\textheight,keepaspectratio]{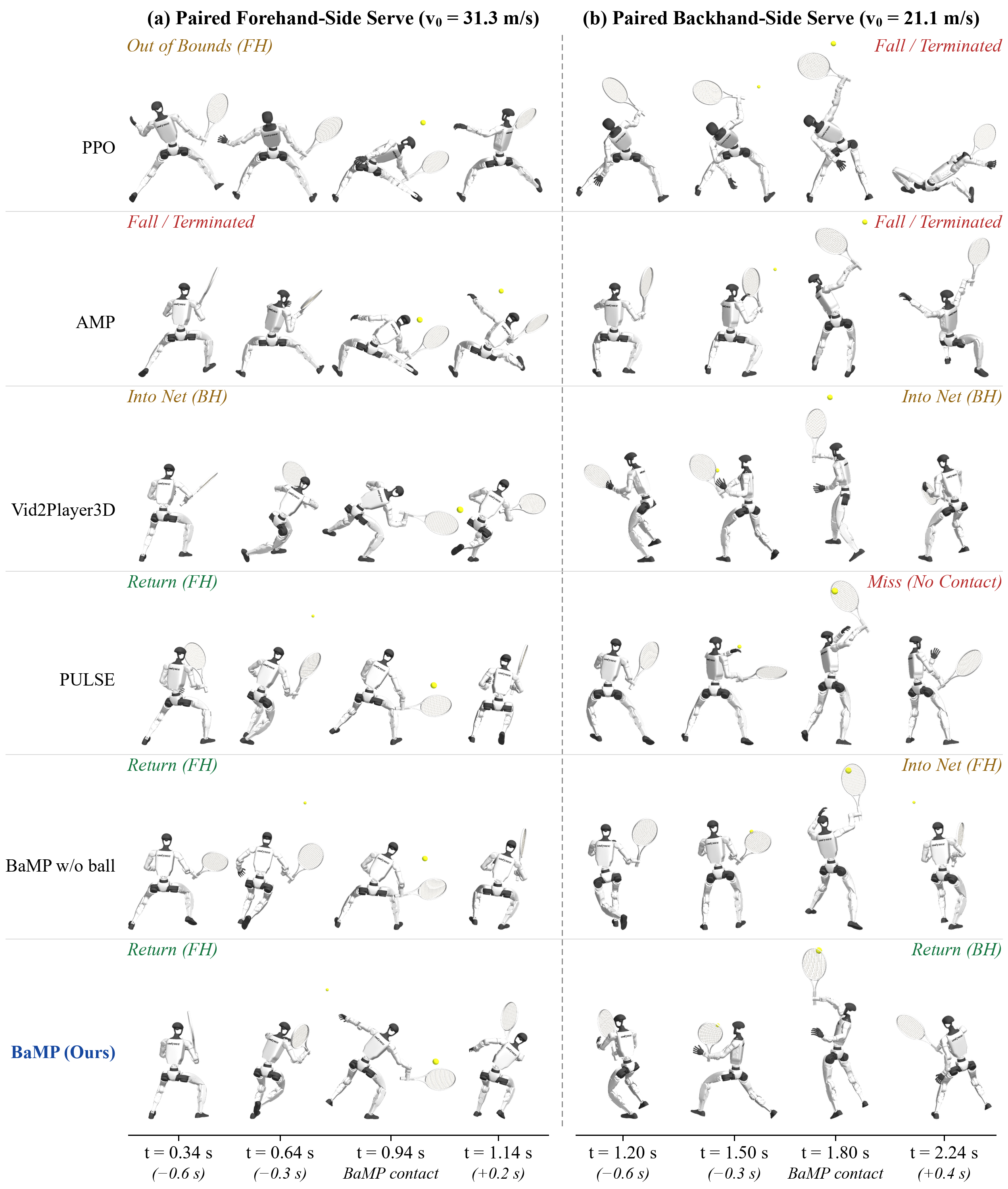}
  \vspace{-4pt}
  \caption{Synchronized paired execution of all six trained tennis policies from identical initial states on two challenging serves. (a)~High-speed forehand-side serve ($v_0=31.3$\,m/s), where BaMP returns cleanly with fuller extension and follow-through while joint-space and single-backhand baselines fault or fall. (b)~High-bounce backhand-side serve ($v_0=21.1$\,m/s), where only BaMP completes a successful backhand return while all five baselines miss, net the ball, or fall.}
  \label{fig:app-e-paired-serves}
\end{figure}

\paragraph{Challenging paired serves.}
Beyond universally returned shots, \cref{fig:app-e-paired-serves} compares all six trained tennis policies from identical initial states on two challenging serves to highlight reach, stroke selection, and failure modes:
\begin{itemize}
  \item \textbf{High-speed forehand-side serve (\cref{fig:app-e-paired-serves}(a), $v_0=31.3$\,m/s).} PPO over-extends into a split and hits out of bounds; AMP falls right after contact; Vid2Player3D forces a backhand into the net. PULSE, BaMP w/o ball, and BaMP all return with forehands, with BaMP showing fuller extension and counterbalance at $t=0.94$\,s and a cleaner follow-through at $t=1.14$\,s.
  \item \textbf{High-bounce backhand-side serve (\cref{fig:app-e-paired-serves}(b), $v_0=21.1$\,m/s).} Only BaMP returns the ball, turning into a backhand backswing ($t=1.50$\,s), making clean high contact ($t=1.80$\,s), and recovering smoothly ($t=2.24$\,s). PPO and AMP fall while reaching; PULSE arrives too late and misses; BaMP w/o ball runs around for a high forehand into the net; Vid2Player3D makes low backhand contact into the net.
\end{itemize}

\begin{figure}[!htbp]
  \centering
  \includegraphics[width=0.90\textwidth,height=0.84\textheight,keepaspectratio]{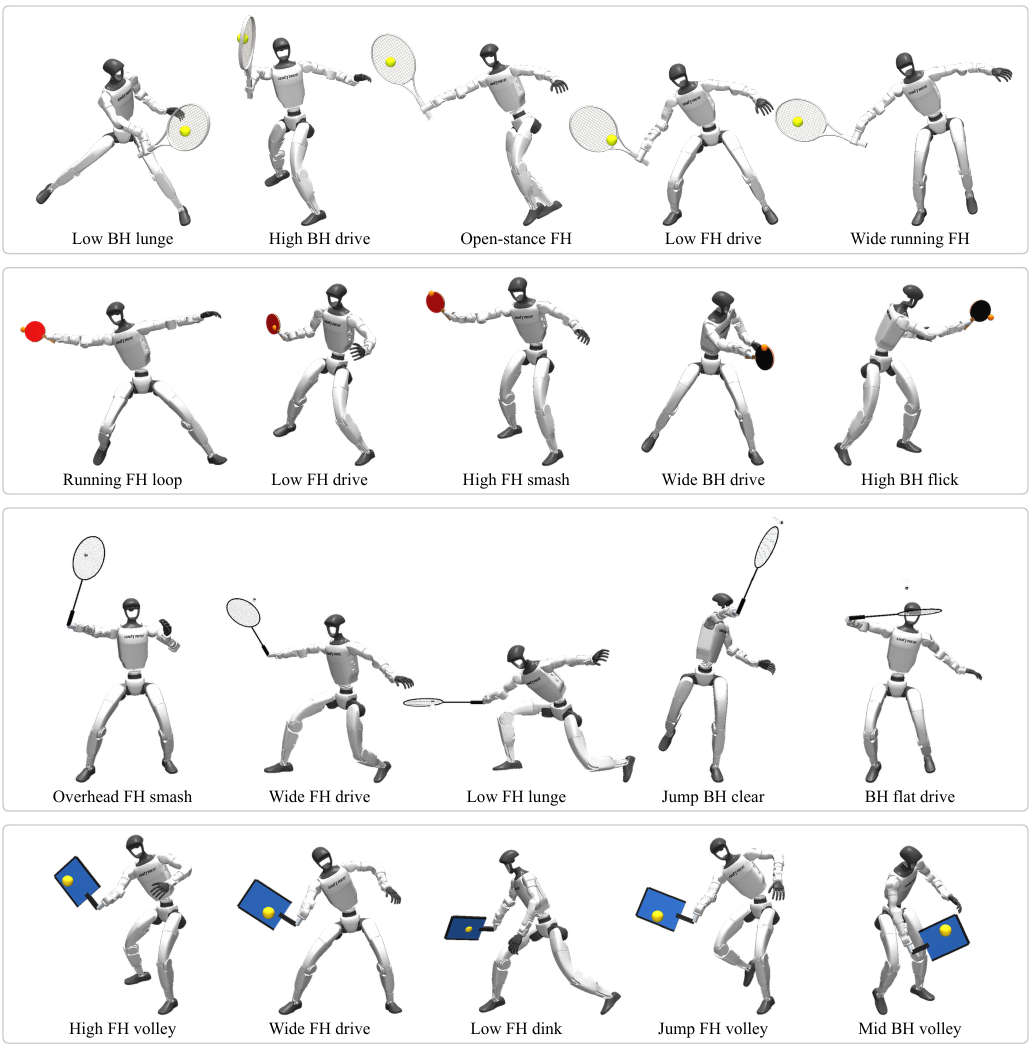}
  \caption{Multi-sport stroke gallery of BaMP showing five representative near-contact poses per sport (rows from top to bottom: tennis, table tennis, badminton, and pickleball), spanning diverse contact heights, footwork stances, and forehand/backhand strokes.}
  \label{fig:app-e-gallery}
\end{figure}

\paragraph{Multi-sport stroke gallery.}
To illustrate cross-sport generalization, \cref{fig:app-e-gallery} showcases five representative near-contact poses of BaMP per sport.
From low backhand lunges and open-stance drives in tennis, close-table drives and backhand flicks in table tennis, to overhead smashes and jumping backhand clears in badminton and high drives and low dinks in pickleball, BaMP adapts stance support, torso rotation, and non-racket arm counterbalance naturally to ball height, placement, and sport-specific dynamics.

\FloatBarrier
\subsection{Evaluation Robustness}
\label{sec:app-robustness}

\Cref{tab:app-e3-multiseed} reports the mean and sample standard deviation of the same BaMP checkpoint across three independent evaluation seeds in all four sports (the main-paper tennis entry in Table~\ref{tab:main} uses a separate draw).
Core metrics remain consistent across randomized initial poses and serve draws: task-score and return-rate standard deviations stay below 0.9 percentage points in every sport, with similarly low variance in fall rate and upper-body jitter.

\begin{table}[!htb]
  \centering
  \small
  \setlength{\tabcolsep}{4.5pt}
  \caption{Multi-seed evaluation variability of BaMP across all four sports (mean $\pm$ sample std over three seeds). Main-table entries for table tennis, badminton, and pickleball aggregate these three seeds; the tennis entry uses a separate draw.}
  \label{tab:app-e3-multiseed}
  \begin{tabular}{@{}lccccccc@{}}
    \toprule
    Sport & Task score (\%) & Return rate (\%) & Easy (\%) & Med.\ (\%) & Hard (\%) & Falls (/100\,s) & Jitter ($10^{-2}{}^\circ$) \\
    \midrule
    Tennis & $62.66 \pm 0.41$ & $65.12 \pm 0.08$ & $89.92 \pm 0.59$ & $80.24 \pm 0.47$ & $25.21 \pm 1.17$ & $0.10 \pm 0.03$ & $6.63 \pm 0.03$ \\
    Table Tennis & $64.23 \pm 0.83$ & $64.89 \pm 0.48$ & $96.17 \pm 0.31$ & $67.35 \pm 0.43$ & $31.16 \pm 0.86$ & $0.00 \pm 0.00$ & $9.60 \pm 0.19$ \\
    Badminton & $67.36 \pm 0.87$ & $68.31 \pm 0.80$ & $87.59 \pm 0.58$ & $70.17 \pm 2.90$ & $47.17 \pm 1.87$ & $0.26 \pm 0.07$ & $12.04 \pm 0.10$ \\
    Pickleball & $65.07 \pm 0.06$ & $67.75 \pm 0.21$ & $94.97 \pm 0.14$ & $78.44 \pm 0.92$ & $29.85 \pm 1.16$ & $0.78 \pm 0.02$ & $12.34 \pm 0.03$ \\
    \bottomrule
  \end{tabular}
\end{table}

\FloatBarrier
\section{Behavioral Measurements in Tennis}
\label{sec:app-behavior}

This appendix provides the measurement protocols and supplementary results for the tennis behavioral experiments in Sec.~\ref{sec:prior_ball_behavior} of the main paper.
\Cref{sec:app-stroke-selection} covers stroke selection and form, \cref{sec:app-swing-timing} details swing timing and the empirical response-ratio estimate from \cref{sec:app-prior-distillation}, and \cref{sec:app-interception-position} analyzes lateral interception position.
Across these experiments, takeover interventions use valid, fall-free paired strokes, and before-versus-after RL comparisons evaluate both distilled prior-mean controllers and deterministic trained policies on the same 741 matched first balls returned with the forehand face by both policies.

\subsection{Stroke Selection and Form}
\label{sec:app-stroke-selection}

\paragraph{Pose classification at contact.}
Using the tracker's whole-body joint pose at reference contact, we train a five-fold cross-validated linear discriminant analysis (LDA) classifier split by match, and classify the tracker and both priors on the held-out folds (1,281 strokes).

\paragraph{Mirrored ball input.}
Fixing the body state at takeover, we reflect the original ball position and velocity across the plane passing through the root and spanned by the robot's forward direction and the vertical axis at takeover, and apply the LDA classifier above to determine forehand versus backhand strokes (1,276 strokes at a 1.0\,s lead).

\paragraph{Stroke form.}
Over the window from 1.0\,s before to 0.4\,s after reference contact, we extract the racket-hand wrist trajectory relative to the pelvis, peak wrist speed, and lateral and fore--aft pelvis displacement, and fit a one-dimensional forehand--backhand score on tracker motions.
The intermediate region is defined between the 95th percentile of tracker backhand scores and the 5th percentile of tracker forehand scores, with both priors sharing the same discriminant axis and boundaries.

\paragraph{Racket face after RL.}
For each actual contact in the tennis benchmark, we record both the incoming-ball side and the racket face at contact.
Of the 1,347 backhand-side balls hit by BaMP, 1,232 use the backhand face (91.5\%); the body-only policy uses the forehand face on all 930 backhand-side balls it hits.
This contrast shows that the ball-conditioned stroke preference learned in Stage~2 persists through task RL, consistent with \cref{eq:app-class-retained}.

\subsection{Swing Timing}
\label{sec:app-swing-timing}

\paragraph{Time-scaled replay of a single trajectory.}
For replay speeds $k \in \{1, 0.75, 0.5\}$, the ball position and velocity at elapsed time $t$ after takeover are time-scaled to $p(kt)$ and $k v(kt)$ and transformed into the current body frame.
Peak racket-center speed is searched from takeover to 0.3\,s after the corresponding reference contact time for each speed, and the swing delay is computed as the median of the per-stroke peak-time difference between the slower and original-speed replays.

\paragraph{Response ratio against human demonstrations.}
To interpret the replay delay at $k=0.75$ relative to human timing adjustments under \cref{eq:app-intervention}, we estimate how much later a player in the same pose would make contact with the slower ball, as each match clip records only the contact time for the ball the player actually faced.
We train an MLP to predict the time remaining until contact from the current body and ball states. From 1,625 demonstrated strokes, we sample frames at 0.1\,s intervals between 1.6 and 0.4\,s before contact. For each stroke, we evaluate the predictor 1.0\,s before reference contact. We keep the pose fixed and evaluate the same predictor with the original ball velocity and with $0.75$ times that velocity. The difference in predictions estimates the contact delay. This speed factor keeps most of the perturbed contact times within the range covered by training.
We estimate $\hat R$ by dividing the median paired swing delay by the median predicted contact delay. \Cref{tab:app-prior-delay} shows that the prior delays its swing by about three quarters of the ball arrival delay, corresponding to 1.29 times the contact delay estimated from human demonstrations.

\begin{table}[!htb]
    \centering
    \setlength{\tabcolsep}{8pt}
    \caption{Swing timing when the ball follows its original path at $0.75$ times its speed starting 1.0\,s before reference contact. The human contact delay is estimated from demonstrations.}
    \label{tab:app-prior-delay}
    \begin{tabular}{@{}lr@{}}
        \toprule
        Measure & Value \\
        \midrule
        Ball arrival delay (s) & 0.33 \\
        BaMP swing delay (s) & 0.24 \\
        Estimated human contact delay (s) & 0.186 \\
        Response ratio $\hat R$ & 1.29 \\
        \bottomrule
    \end{tabular}
\end{table}

\paragraph{Timing slope across serves.}
On the matched first balls above, we use the nominal interception point defined in \cref{sec:app-trajectories} at heights of 0.7--1.5\,m.
We search for peak racket-center speed from 0.5\,s before to 0.6\,s after ball arrival at that point, record a valid swing time when the peak reaches 4\,m/s, and fit a linear regression of swing time on ball arrival time; \cref{tab:app-behavior-slopes} reports the resulting slopes.
Before RL, the BaMP prior already adjusts swing timing with a slope of 0.523\,s/s, whereas the body-only prior never reaches the 4\,m/s racket-speed threshold and yields no qualifying swings (``---'').
After RL, both policies converge to nearly identical timing slopes (0.865 vs.\ 0.863\,s/s), consistent with contact-timing rewards driving both policies toward the task optimum in \cref{eq:app-retention-weight}.

\subsection{Interception Position}
\label{sec:app-interception-position}

On the matched first balls, we read the robot root's lateral coordinate at the time of ball arrival at the nominal interception point.
Taking the episode's home lateral coordinate $y_h$ as the origin, we fit a linear regression of $y_{\mathrm{root}} - y_h$ on $y_{\mathrm{ball}} - y_h$.
In \cref{tab:app-behavior-slopes}, both distilled priors show near-zero lateral root tracking ($-0.010$ and $-0.003$\,m/m), whereas RL raises both trained policies to 0.950 and 0.937\,m/m.
Together with the timing slopes above, these results show that while the prior preserves categorical stroke choices, court-scale lateral interception and final swing-timing precision are shaped primarily by task optimization.

\begin{table}[!htb]
    \centering
    \caption{Swing timing and lateral interception-position slopes on the matched first balls. --- denotes no qualifying swings.}
    \label{tab:app-behavior-slopes}
    \setlength{\tabcolsep}{8pt}
    \begin{tabular}{@{}lrrrr@{}}
        \toprule
        & \multicolumn{2}{c}{Distilled prior} & \multicolumn{2}{c}{Trained policy} \\
        \cmidrule(lr){2-3}\cmidrule(lr){4-5}
        Metric & BaMP & Body-only & BaMP & Body-only \\
        \midrule
        Swing timing (s/s) & $0.523$ & --- & $0.865$ & $0.863$ \\
        Lateral position (m/m) & $-0.010$ & $-0.003$ & $0.950$ & $0.937$ \\
        \bottomrule
    \end{tabular}
\end{table}

\end{document}